\pdfoutput=1
\PassOptionsToPackage{table}{xcolor}
\documentclass[11pt,a4paper,logo,copyright,nonumbering]{paddleocr}

\usepackage[numbers,sort&compress]{natbib}
\usepackage{bm}
\usepackage{multirow,makecell,array}
\usepackage{adjustbox}
\usepackage{pdflscape}
\usepackage{subcaption}
\usepackage{xspace}
\usepackage{tocloft}
\usepackage{float}
\usepackage[section]{placeins}  %

\usepackage[capitalise,noabbrev]{cleveref}

\definecolor{paddleblue}{HTML}{2932E1}
\definecolor{paddlebg}{HTML}{E9EDFF}   %
\definecolor{groupbg}{HTML}{F4F5F7}    %
\definecolor{grouptext}{HTML}{4A4F57}
\definecolor{rulegray}{HTML}{3C4043}
\definecolor{graytext}{HTML}{5F6368}
\hypersetup{colorlinks=true,linkcolor=blue,citecolor=blue,urlcolor=blue,
            pdftitle={PaddleOCR-VL-1.8 Technical Report}}

\newcommand{\model}{PaddleOCR-\allowbreak VL-\allowbreak 1.8\xspace}
\newcommand{\vlm}{PaddleOCR-\allowbreak VL-\allowbreak 1.8-\allowbreak 0.9B\xspace}
\newcommand{\layout}{PP-\allowbreak DocLayoutV4\xspace}
\newcommand{\dro}{D$^2$RO\xspace}

\setlist{itemsep=2pt,topsep=3pt}
\renewcommand{\arraystretch}{1.12}
\arrayrulecolor{rulegray}

\newcommand{\grouprow}[2]{\rowcolor{groupbg}\multicolumn{#1}{@{\hspace{4pt}}l}{\footnotesize\itshape\color{grouptext}#2}\\}
\newcommand{\grpspec}{Specialized OCR and document-parsing models}
\newcommand{\grpgeneral}{General-purpose multimodal models}
\newcommand{\grppaddle}{PaddleOCR-VL series}
\definecolor{casegray}{HTML}{C9CDD3}

\newcommand{\tabnote}[1]{\par\vspace{3pt}{\footnotesize\color{graytext}#1\par}}

\reportnumber{001}
\renewcommand{\today}{}

\title{\centering PaddleOCR-VL-1.8: Higher Accuracy, Faster Inference and Broader Language Coverage for Document Parsing}

\author[*]{
\small
\parbox{0.96\linewidth}{\centering\small Cheng Cui$^{\dagger}$, Zhichao Liu, Yubo Zhang, Mengjie Wang, Jiyu Zhuang, Yizhan Huang, Changda Zhou, Yannian Fu, Qunyi Xie, Xiaolong Ma, Hongbin Zhang, Yi Yang, Lei Jia\par\vspace{1pt}{\footnotesize\normalfont $^{\dagger}$Project leader}}
\vspace{0.05cm}
\\
\small
\textbf{Baidu Inc.}
\\
\small
\texttt{paddleocr@baidu.com}
\vspace{0.2cm}
\\
{\small
\raggedright{
\small\hspace{11.0em}\includegraphics[height=1.0em]{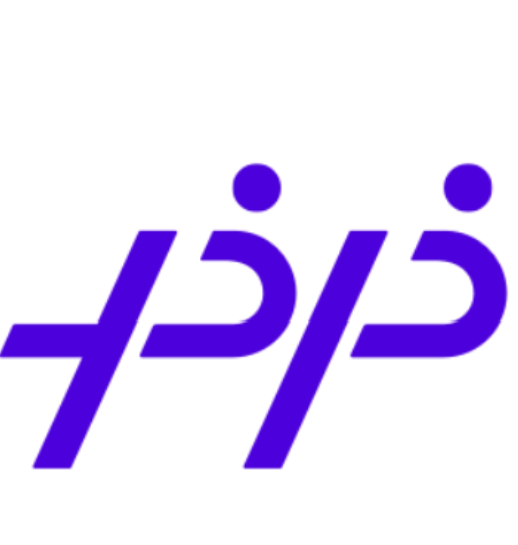} \textbf{Official Website}: \url{https://www.paddleocr.com} \\
\hspace{-1.2em}\small\hspace{6.55em}\includegraphics[height=0.9em]{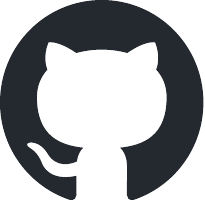} \textbf{Source Code}: \url{https://github.com/PaddlePaddle/PaddleOCR} \\
\hspace{-1.2em}\small\hspace{6.9em}\includegraphics[height=1.0em]{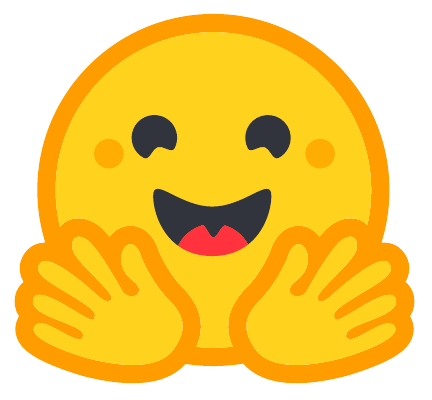} \textbf{Models}: \url{https://huggingface.co/PaddlePaddle/PaddleOCR-VL-1.8} \\
}}
}

\begin{abstract}
PaddleOCR-VL-1.8 keeps the two-stage design and the 0.9B recognition model of the PaddleOCR-VL series and targets the errors that remain: layout mistakes on photographed and deformed pages, and long-tail content the recognizer rarely sees. Its new layout model, PP-DocLayoutV4, predicts quadrilateral boxes, estimates page geometry for rectification and orders elements by jointly modeling successor and precedence relations. The recognition data are rebuilt around rare characters, ethnic-minority scripts, complex tables and formulas through decontaminated mining, consensus labeling, targeted synthesis and error-driven iteration. PaddleOCR-VL-1.8 scores 97.44 on OmniDocBench v1.6, 94.67 on Real5-OmniDocBench, 91.02 on the 17-language MDPBench and 91.18 on Wild-OmniDocBench, the highest among the specialized OCR models and general-purpose multimodal models we evaluate. It also ranks first on in-house tests of tables, ancient books, rare characters, text lines and text detection, reaches 0.868 ($1-$CER) on CMLOCRBench, eight Chinese ethnic-minority languages (strongest baseline 0.703), and parses 4.34 pages per second on a single A100 GPU, the fastest among the systems we time.
\end{abstract}

\begin{document}

\newgeometry{top=1.8cm,bottom=1.8cm,headsep=0.1cm}
\maketitle
\setlength{\intextsep}{6pt}
\begin{figure}[H]
\centering
\makebox[\textwidth][c]{\includegraphics[width=1.06\textwidth,height=0.30\textheight,keepaspectratio]{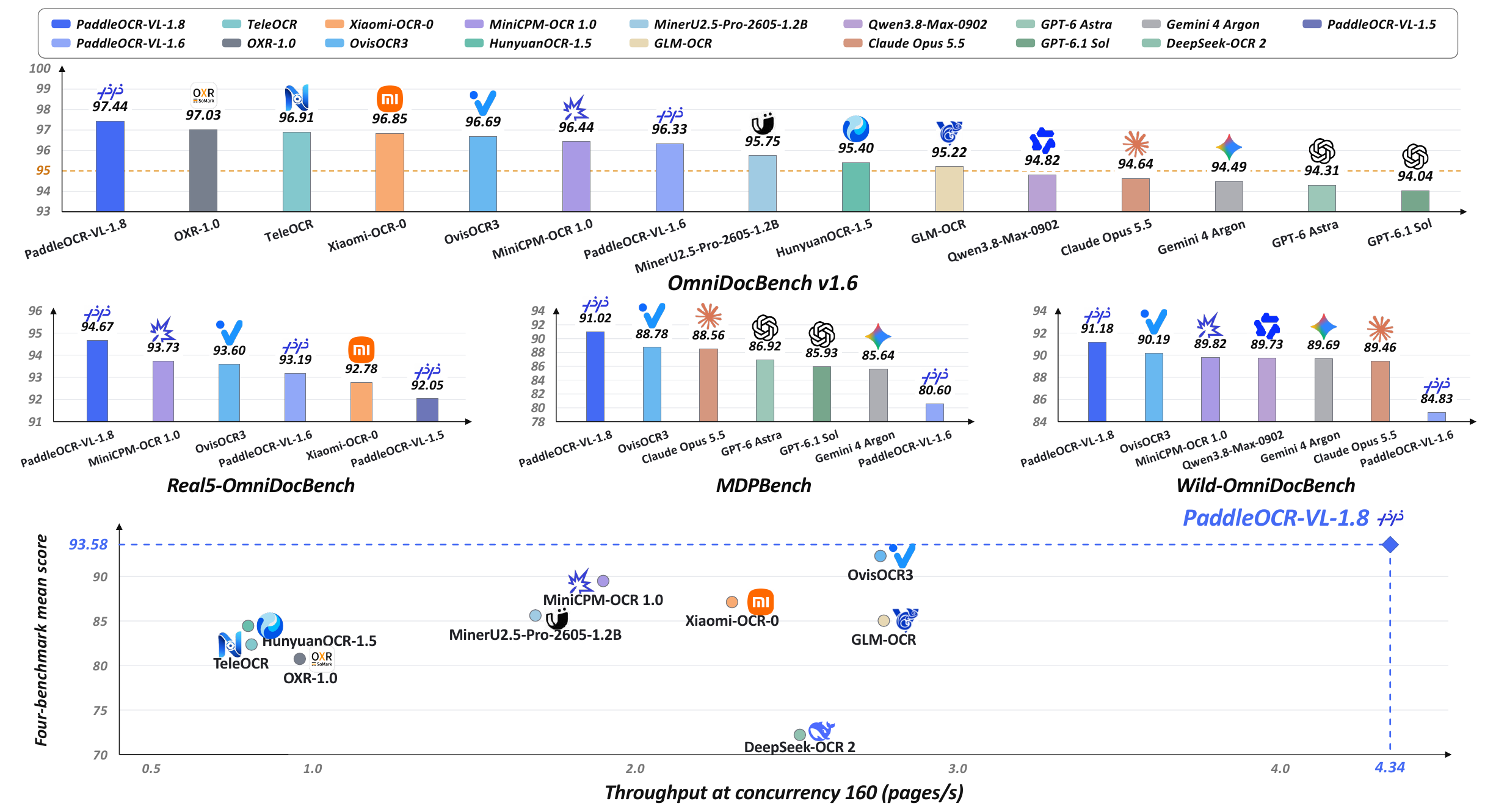}}
\caption{Performance of PaddleOCR-VL-1.8 on four document parsing benchmarks (top, middle) and accuracy versus throughput (bottom).}
\label{fig:teaser}
\end{figure}
\clearpage
\restoregeometry

\tableofcontents
\newpage

\section{Introduction}
\label{sec:intro}

A large share of written knowledge still lives in PDFs, scans and phone photos of paper. Before a language model can search, cite or reason over that material, a parser has to turn each page into structured text: recognize the characters, but also recover layout regions, reading order, formulas, tables, charts and seals, and emit them as Markdown or JSON for retrieval-augmented generation (RAG)~\cite{rag}, knowledge bases and agents. The quality of that conversion now bounds the quality of everything built on top of it, which is why document parsing has grown from narrowly defined OCR into a multimodal problem that couples visual perception, structure reconstruction and semantic fidelity.

The PaddleOCR-VL series has approached this problem with small models. PaddleOCR-VL~\cite{paddleocrvl} showed that a 0.9B vision-language model can outperform much larger models on multilingual document parsing. PaddleOCR-VL-1.5~\cite{paddleocrvl15} replaced the layout engine with PP-DocLayoutV3 (published as RT-DocLayout~\cite{rtdoclayout}), which handles multi-point localization and reading order on deformed pages; it also added seal recognition and text spotting, and introduced Real5-OmniDocBench~\cite{real5} to measure robustness under scanning, warping, screen photography, illumination change and skew. PaddleOCR-VL-1.6~\cite{paddleocrvl16} traced the remaining errors to \emph{under-optimized regions}---samples near unstable decision boundaries, in sparsely covered parts of the data, or with unreliable labels---and addressed them with targeted mining, multi-expert consensus labeling and a CPT--SFT--RL post-training recipe, reaching 96.33 on OmniDocBench v1.6.

The field has moved quickly since April 2026, and three trends stand out. \emph{Data engineering has become the main lever for accuracy.} MinerU2.5-Pro~\cite{mineru25pro} leaves its 1.2B architecture untouched and grows the training set from under 10M to 65.5M samples, with cross-model consistency checks and a Judge-and-Refine labeling pipeline. The 0.8B Xiaomi-OCR-0~\cite{xiaomiocr0} assembles about 170M OCR samples through expert consensus, render-based verification and targeted synthesis. Infinity-Parser2~\cite{infinityparser2} relies on a synthesis engine built around controllable rendering, and HunyuanOCR-1.5~\cite{hunyuanocr15} on an agent-driven data construction system it calls Agentic Data Flow. \emph{Reinforcement learning and distillation are now standard in post-training.} Xiaomi-OCR-0 uses mixed-task reinforcement learning; OvisOCR3~\cite{ovisocr3} first distills five domain-specific teachers on-policy and then applies mixed-task reinforcement learning with domain-specific rewards; PolyOCR-Venus~\cite{polyocr} sends each sample either to verifier-based GRPO or to on-policy distillation, depending on how reliable the teacher is. \emph{Attention is shifting from born-digital pages to photographs and many languages.} TeleOCR~\cite{teleocr} adds deformation-aware learning so that the model itself perceives page geometry, motivated by the cascading errors that distortion causes in layout-based pipelines, and MonkeyOCRv2~\cite{monkeyocrv2} pre-trains on 113M images in 17 languages. Meanwhile, Unlimited-OCR-2~\cite{unlimitedocr2} targets documents with hundreds of pages, and HunyuanOCR-1.5 speeds up inference with speculative decoding.

Benchmarks have followed the same direction. OmniDocBench is now at v1.6~\cite{omnidocbench,omnidocbench16}. Real5-OmniDocBench~\cite{real5} and Wild-OmniDocBench~\cite{wildomnidocbench} test robustness under controlled physical degradation and in-the-wild capture; MDPBench~\cite{mdpbench} spans 17 languages, several scripts and photographed conditions; PureDocBench~\cite{puredocbench} pairs each page with a clean, a digitally degraded and a real-captured version; and CHAOS-Bench~\cite{hunyuanocr15} plants character-level edits in real pages to test whether a model transcribes what is printed or what it expects. Their findings agree. On clean digital pages the leading systems are now close together, but accuracy still falls on photographs, on non-Latin scripts and on low-resource languages: on MDPBench, open-source models drop by 17.8\% on average on photographed documents and by 14.0\% on non-Latin scripts, and on PureDocBench scores fall by 11.61 points from clean to real-captured pages.

For compact parsers, then, the hard part is no longer average accuracy on conventional documents. Three problems remain: (1)~staying accurate when photographic capture, geometric deformation and multilingual content occur together; (2)~long-tail content (rare characters, ethnic-minority scripts, and tables with merged cells, nesting or page-spanning layouts) that is scarce in training data and rarely measured; and (3)~in a two-stage parser, coordinate and reading-order errors made during layout analysis flow straight into recognition and structure reconstruction, capping end-to-end accuracy.

\model keeps the compact design of the series and attacks these problems from three directions: the layout model, the recognition data and the system around them. Our contributions are:
\begin{itemize}
  \item \textbf{A new layout model, \layout.} Compared with PP-DocLayoutV3, \layout regresses quadrilateral boundaries directly, models page geometry with a deformation head that estimates roll, shear and perspective, and predicts reading order with \dro, which separates local successor relations from global precedence relations. These changes stop cascaded errors at the stage where they originate (\cref{sec:method}).
  \item \textbf{Targeted long-tail recognition.} We rebuild the recognition data around rare characters, minority-language text, complex tables and formulas, using mining with decontamination, task-specific consensus labeling and label repair, targeted synthesis, and block-level diagnostics that feed each data round into the next (\cref{sec:data}). As a result, $1-$CER on rare characters rises from 47.92 to 98.91, and on CMLOCRBench, covering eight Chinese ethnic-minority languages, the model reaches 0.868 versus 0.703 for the strongest baseline (\cref{sec:eval}).
  \item \textbf{A faster pipeline and document-level reconstruction.} An asynchronous serving pipeline with batched visual encoding brings end-to-end throughput to 4.34 pages/s on a single A100 GPU, $1.34$--$1.57\times$ the next-fastest system we time, and a lightweight post-processing module rebuilds heading hierarchies, continued tables and broken paragraphs across pages (\cref{sec:system}).
  \item \textbf{State-of-the-art accuracy.} \model scores 97.44, 94.67, 91.02 and 91.18 on OmniDocBench v1.6, Real5-OmniDocBench, MDPBench and Wild-OmniDocBench, the highest among the specialized OCR models and general-purpose multimodal models we evaluate, including Gemini 4 Argon, GPT-6 Astra, Claude Opus 5.5 and Qwen3.8-Max-0902. It also ranks first on in-house tests of tables, ancient books, rare characters, text lines, text detection and ethnic-minority languages, and is the most faithful specialized OCR model on CHAOS-Bench (\cref{sec:eval}).
\end{itemize}

\Cref{sec:method} describes the framework and \layout, and \cref{sec:data} the recognition data and training. \Cref{sec:eval} reports results on public benchmarks and in-house capability tests, \cref{sec:system} covers inference efficiency and document-level post-processing, and \cref{sec:conclusion} concludes.

\section{PaddleOCR-VL-1.8}
\label{sec:method}

\begin{figure*}[t]
  \centering
  \includegraphics[width=\linewidth]{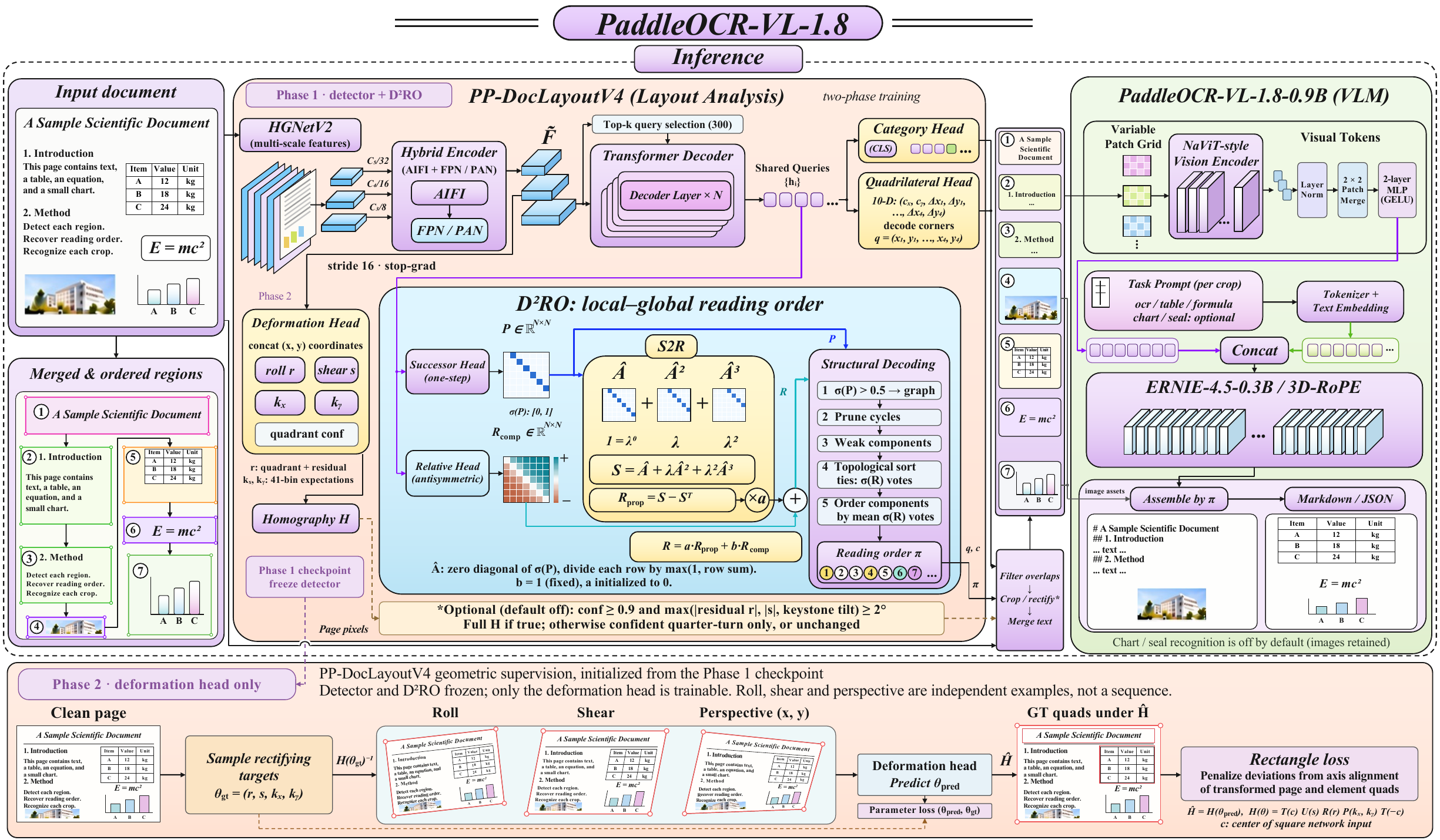}
  \caption{\textbf{Architecture of \model.} \layout (center) predicts element categories, quadrilaterals and reading order in one forward pass; its deformation head, trained afterwards with the rest of the model frozen (bottom), estimates page-level roll, shear and perspective. Regions are filtered for overlaps, cropped (and optionally rectified) and passed with a task prompt to \vlm (right), whose outputs are assembled in reading order into Markdown or JSON. Chart and seal recognition are off by default and the corresponding regions are kept as images.}
  \label{fig:arch}
\end{figure*}

\subsection{Overall Framework}
\label{sec:framework}

\model keeps the two-stage ``layout analysis + region recognition'' framework of the PaddleOCR-VL series (\cref{fig:arch}). In a single forward pass, \layout predicts element categories, quadrilateral boxes and scores for two kinds of ordering relations: which element directly follows which, and which precedes which across the page. A structural decoder turns these scores into a reading order $\pi$ over the detected elements, and the deformation head additionally outputs page-level rectification parameters. Each region is then cropped by its quadrilateral (and rectified, if enabled; \cref{sec:deform}) and passed with a task prompt to \vlm for text, table or formula recognition. Chart and seal recognition are off by default, and those regions are kept as images. The recognized content and image assets are finally assembled in reading order into Markdown or JSON.

We keep this split on purpose: a small, fast layout model decides \emph{where} each element is, \emph{what} it is and \emph{which comes first}, so the vision-language model only has to read the content of one region at a time; this avoids much of the repetition, omission and hallucination that whole-page generation tends to produce on long documents and complex layouts. The architectural change from PaddleOCR-VL-1.6 to 1.8 is confined to the layout stage, where \layout replaces PP-DocLayoutV3 with more accurate coordinates, more accurate reading order and explicit geometric modeling of deformed pages.

\paragraph{\vlm.} The recognition model keeps the network architecture of PaddleOCR-VL-1.5/1.6~\cite{paddleocrvl15,paddleocrvl16}; only its weights are updated. The vision side is a NaViT-style~\cite{navit} dynamic-resolution encoder (initialized from Keye-VL in the original PaddleOCR-VL~\cite{paddleocrvl}) that encodes region images of different sizes and aspect ratios on a variable patch grid, avoiding the glyph distortion caused by resizing. Visual tokens are merged in $2\times2$ patch groups and projected into the embedding space of the language model by a two-layer MLP with GELU activation. The language side is ERNIE-4.5-0.3B~\cite{ernie45}, with 3D-RoPE encoding the positions of visual and text tokens. The model selects a prompt according to the region type and the enabled recognition tasks and generates output in the corresponding format: tables in OTSL~\cite{otsl} and formulas in \LaTeX. Text spotting can be invoked independently through a dedicated prompt. All recognition gains in 1.8 come from new data and training (\cref{sec:data}).

\subsection{PP-DocLayoutV4}
\label{sec:layout}

\layout is a purely visual, query-based, end-to-end layout model. Like PP-DocLayoutV3~\cite{rtdoclayout}, it is built on the RT-DETR~\cite{rtdetr} framework and performs element localization, classification and reading-order prediction in a single forward pass. An HGNetV2 backbone extracts multi-scale features, a hybrid encoder (AIFI + FPN/PAN) performs intra-scale interaction and cross-scale fusion, and a Transformer decoder decodes the fused features into a set of shared element queries $\{\bm{h}_i\}$. Each query serves three predictions: a category head outputs the element class, a quadrilateral head outputs the element's four corners, and the reading-order module \dro infers the page order from pairwise relations between queries. In addition, a deformation head reads encoder features and predicts page-level geometric deformation parameters.

Compared with PP-DocLayoutV3, \layout changes three things:
\begin{enumerate}
  \item the mask branch is removed and element localization changes from multi-point polygons to quadrilaterals (\cref{sec:quad});
  \item a deformation head is added to predict page-level roll, shear and perspective, used to rectify region images before recognition (\cref{sec:deform});
  \item reading order is extended from a single global precedence relation to dual-relation modeling of local successor relations and global precedence relations (\cref{sec:d2ro}).
\end{enumerate}

They are detailed in \cref{sec:quad,sec:deform,sec:d2ro}, respectively, and the training procedure in \cref{sec:layout-train}.

\subsubsection{Quadrilateral Representation}
\label{sec:quad}

PP-DocLayoutV3 obtains multi-point (polygon) element contours through a mask branch. In \layout we remove the mask branch and directly regress a quadrilateral (an arbitrary four-sided polygon) for each element. This choice rests on two observations. First, under the main degradations---scanning, skew, perspective and screen photography---the boundary of a layout region is well approximated by a quadrilateral, so four points suffice for the vast majority of cases. Second, contours derived from masks are error-prone when adjacent regions touch, background texture interferes, or the mask is fragmented, producing boxes that include neighboring elements, split one element into several pieces, or have irregular boundaries, all of which harm subsequent cropping and recognition. A quadrilateral, with a fixed number of parameters and a strong shape prior, does not suffer from these failure modes.

Concretely, each element is parameterized by a ten-dimensional vector
\begin{equation*}
  \bm{b}_q = [c_x, c_y, \Delta x_1, \Delta y_1, \ldots, \Delta x_4, \Delta y_4],
\end{equation*}
where $(c_x, c_y)$ is the region center and the four offsets determine the corners $\bm{p}_k$. Deformable attention in the decoder still samples within the bounding rectangle of the quadrilateral. To train quadrilaterals end to end without a non-differentiable polygon-clipping operation, geometric overlap is measured with a differentiable Gaussian approximation~\cite{probiou}: each quadrilateral is treated as a 2D Gaussian $\mathcal{N}(\bm{\mu}, \bm{\Sigma})$ with
\begin{equation}
  \bm{\mu} = (c_x, c_y), \qquad \bm{\Sigma} = \frac{1}{4}\sum_{k=1}^{4} (\bm{p}_k - \bm{\mu})(\bm{p}_k - \bm{\mu})^{\top},
\end{equation}
and the overlap of two elements is computed from the Bhattacharyya distance $B_{ij}$ between their Gaussians as $\mathrm{IoU}^{g}_{ij} = 1 - \sqrt{1 - e^{-B_{ij}}}$.

To make quadrilaterals robust to geometric degradations in real captures, the training data augmentation (Phase~1 in \cref{sec:layout-train}) includes: rotation by $90^\circ$, $180^\circ$ or $270^\circ$ with probability 0.3 to cover landscape pages; skew of up to $45^\circ$ with probability 0.3, with angles biased toward small values while still covering a long tail of large angles; a random perspective transform with probability 0.3; replacing the filled-in background margins with natural images; and random cropping. All transforms are applied consistently to the quadrilateral annotations.

\subsubsection{Geometric Deformation Modeling}
\label{sec:deform}

A quadrilateral can tightly enclose a skewed or perspective-distorted region, but the content inside is still skewed or distorted. Photographed, screen-captured and handheld pages often combine rotation, shear and perspective, and feeding such crops straight to the recognizer creates a distribution shift that born-digital pages never show. \layout therefore adds a \emph{deformation head} that predicts page-level geometric deformation parameters, so that each region can be restored to its fronto-parallel form before recognition.

\paragraph{Parameterization.} We decompose the page-level rectifying transform into four geometrically meaningful components: a roll angle $r$, a shear angle $s$, and horizontal and vertical perspective (keystone) coefficients $k_x, k_y$. With the center $\bm{c}$ of the network input canvas as origin, the rectifying homography is
\begin{equation}
  \bm{H} = \bm{T}(\bm{c})\,\bm{U}(s)\,\bm{R}(r)\,\bm{P}(k_x, k_y)\,\bm{T}(-\bm{c}),
  \label{eq:homography}
\end{equation}
where $\bm{T}(\pm\bm{c})$ is a translation and $\bm{P}(k_x,k_y)$, $\bm{R}(r)$ and $\bm{U}(s)$ are the perspective, rotation and shear transforms. Because the network input is the page resized to a square, $\bm{H}$ must be mapped back to the pixel coordinates of the original image at inference time; when the rotation contains an odd number of $90^\circ$ turns, the width and height of the rectified page are swapped.

\paragraph{Head architecture.} The deformation head reads stride-16 encoder features and concatenates two channels of normalized coordinates, so that each location knows where it sits relative to the canvas center; this center is the reference point for roll, shear and perspective. The features pass through three dilated convolutions (dilation rates 1, 2 and 4) that enlarge the receptive field, letting the model read local geometric cues such as page edges and text-line slopes. Each location then outputs an attention weight and a full set of parameter predictions, which are aggregated into a page-level prediction by spatial-softmax weighting. The parameter prediction has 88 dimensions:
\begin{itemize}
  \item \emph{Roll}: a four-way quadrant classification ($0^\circ$, $90^\circ$, $180^\circ$, $270^\circ$) plus a residual angle within the quadrant in $[-45^\circ, 45^\circ]$; the final angle is $r = 90^\circ m + 45^\circ \hat{r}$, where $m\in\{0,1,2,3\}$ is the predicted quadrant and $\hat{r}\in[-1,1]$ the normalized residual, and the maximum quadrant probability also serves as the confidence of page rectification.
  \item \emph{Shear}: the normalized shear angle is regressed directly, $s = 45^\circ \hat{s}$ with $\hat{s}\in[-1,1]$.
  \item \emph{Perspective}: $k_x$ and $k_y$ are each discretized into 41 bins over $[-1.5, 1.5]$, and the expectation of the softmax distribution is used as the prediction.
\end{itemize}

The deformation head is trained separately after the rest of the model; see Phase~2 in \cref{sec:layout-train}.

\paragraph{Rectification policy at inference.} Page rectification is \emph{off by default}. When it is enabled and valid parameters are obtained, the system chooses a rectification mode per page to avoid unnecessary resampling under mild deformation:
\begin{enumerate}
  \item if the quadrant confidence is below 0.9, no rectification is applied, because a wrong $90^\circ$ rotation harms recognition far more than no rectification;
  \item the rotation is decomposed into a multiple of $90^\circ$ plus a residual, and the perspective coefficients are converted to edge tilt angles; if the absolute residual rotation, the absolute shear or an edge tilt reaches $2^\circ$, all regions share the page homography formed by the four predicted components and are resampled and cropped individually;
  \item otherwise, if the page has a rotation by a multiple of $90^\circ$, only a lossless right-angle rotation is applied;
  \item in all other cases the original crops are kept.
\end{enumerate}
The $2^\circ$ threshold is based on large-scale statistics: on pages without right-angle rotation, the median measured tilt of regions is only $0.3^\circ$--$0.5^\circ$, and rectification makes only 47.7\% of regions straighter, no better than chance; among pages whose measured tilt is $2^\circ$ or more, at least 87\% become straighter after rectification. Right-angle rotation, in contrast, is lossless, since it only rearranges the pixels of the crop. All page-level benchmark results in \cref{sec:eval} are obtained with rectification enabled; rectified examples are shown in \cref{app:layout}.

\subsubsection{\dro: Local--Global Dual-Relation Reading Order}
\label{sec:d2ro}

Reading order decides whether the parsed output makes sense as running text; a single misplaced block can derail information extraction, document question answering and downstream reasoning. Existing methods usually model reading order in a single, flat way. One family treats reading order as a global permutation and assigns each element a global index, which forces a complex page with several plausible readings into a single linear sequence. Another family, including PP-DocLayoutV3 (RT-DocLayout~\cite{rtdoclayout}), predicts a uniform global precedence relation for every pair of elements, which places ordering evidence at different scales on the same relational plane. Consider a multi-column newspaper: a reader proceeds within one article from the headline through paragraphs and captions, and only after finishing turns to another block according to the overall layout. The former depends on a few critical one-step transitions, the latter on the overall precedence between content paths. A single relation cannot distinguish ``continuity within a block'' from ``precedence between blocks'', and the many cross-region element pairs can overwhelm the critical local transitions, causing the reading flow to jump elsewhere before the current content is finished.

\layout therefore models reading order with \dro (Dual-Relation Reading Order), which describes the page hierarchically with two relations. Let $o_i$ be the annotated reading index of the $i$-th of the $N$ valid elements $v_i$. The two heads output score matrices that are trained to encode:
\begin{itemize}
  \item \emph{Direct successor relation} $\bm{P} \in \mathbb{R}^{N\times N}$, with target $P_{ij} > 0$ if and only if $o_j = o_i + 1$, capturing local one-step transitions and answering ``which element is read next'';
  \item \emph{Global precedence relation} $\bm{R}_{\mathrm{comp}} \in \mathbb{R}^{N\times N}$, with target $R_{\mathrm{comp},ij} > 0$ if and only if $o_i < o_j$, and $R_{\mathrm{comp},ij} = -R_{\mathrm{comp},ji}$, capturing the overall precedence between elements at any distance and providing evidence when local links are missing or ambiguous and when different paths must be ordered.
\end{itemize}
Both relations are derived from the same absolute indices and require no additional block-boundary annotation. Given shared element queries $\bm{h}_i, \bm{h}_j$, two bilinear heads with independent parameters compute $P_{ij} = f_{\mathrm{succ}}(\bm{h}_i, \bm{h}_j)$ and $R_{\mathrm{comp},ij} = f_{\mathrm{rel}}(\bm{h}_i, \bm{h}_j)$. The global head guarantees antisymmetry structurally by subtracting the two directional scores; the successor head keeps a general directed form and masks the diagonal.

\paragraph{Successor-to-relative reconciliation (S2R).} S2R injects the multi-step precedence information implied by the direct successor relation into the global relation scores. Gradients through the soft adjacency matrix are truncated during training, so the global relation loss does not propagate to the successor head through this path. The self-loop-free adjacency matrix and its row normalization are
\begin{equation}
  \bm{A} = \operatorname{stopgrad}\!\big(\sigma(\bm{P}) \odot (\bm{1} - \bm{I})\big), \qquad \hat{A}_{ij} = \frac{A_{ij}}{\max\big(1, \sum_t A_{it}\big)},
\end{equation}
where the lower bound of 1 on the denominator prevents weak connections from being amplified. With $K = 3$ and $\lambda = 0.5$, bounded-hop decayed reachability is accumulated as $\bm{S} = \sum_{k=1}^{K} \lambda^{k-1} \hat{\bm{A}}^{k}$, and the antisymmetric propagated relation is $\bm{R}_{\mathrm{prop}} = \bm{S} - \bm{S}^{\top}$. It is fused with the relation predicted directly by the global head through a gated residual:
\begin{equation}
  \bm{R} = a\,\bm{R}_{\mathrm{prop}} + \bm{R}_{\mathrm{comp}},
\end{equation}
where the coefficient of $\bm{R}_{\mathrm{comp}}$ is fixed to 1 and $a$ is a learnable scalar initialized to 0, so that $\bm{R} = \bm{R}_{\mathrm{comp}}$ at initialization and training adjusts the contribution of local propagation evidence to the global scores.

\paragraph{Local--global structural decoding.} Decoding follows the same division of labor as the two relations: confident successor edges link elements into locally continuous chains, and the global relation decides whatever the local evidence leaves open. At inference, non-self-loop successor edges with $\sigma(P_{ij}) > 0.5$ form a directed graph, and any cycle is broken by removing its lowest-confidence edge. Within each weakly connected component, Kahn's topological sort~\cite{kahn1962} is run; when several elements are ready at once (the zero-in-degree candidate set $Q$), the global relation selects the one most likely to precede the others,
\begin{equation}
  i^{*} = \arg\max_{i \in Q} \sum_{j \in Q,\, j \neq i} \sigma(R_{ij}).
\end{equation}
Components are ordered by the global relation as well: each element receives a predecessor vote $u_j = \sum_{i \neq j} \sigma(R_{ij})$, components are sorted by the mean vote of their elements in ascending order, and their internal sequences are concatenated into the full reading order $\pi$. \Cref{app:layout} compares the resulting reading order with that of PP-DocLayoutV3 on newspapers, multi-column headlines and photographed pages.

\subsubsection{Training}
\label{sec:layout-train}

\layout is trained in two consecutive phases (not to be confused with the two-stage inference framework of \cref{sec:framework}). Phase~1 trains the backbone, encoder, decoder, category and quadrilateral heads and \dro; Phase~2 freezes all of them and trains only the deformation head, so adding page-geometry estimation leaves the detection and reading-order outputs exactly as they were after Phase~1.

\paragraph{Phase~1: detection and reading order.} This phase trains everything except the deformation head. Hungarian matching with classification, quadrilateral-coordinate and geometric-overlap costs (weights 2, 5 and 2) establishes a one-to-one correspondence between predicted queries and annotated elements, from which the supervision targets $Y^{\mathrm{rel}}_{ij} = \mathbb{I}[o_i < o_j]$ and $Y^{\mathrm{succ}}_{ij} = \mathbb{I}[o_j = o_i + 1]$ are built. The total loss is
\begin{equation}
  \mathcal{L}_{\mathrm{phase1}} = \lambda_{\mathrm{cls}}\mathcal{L}_{\mathrm{cls}} + \lambda_{\mathrm{coord}}\mathcal{L}_{\mathrm{coord}} + \lambda_{\mathrm{geo}}\mathcal{L}_{\mathrm{geo}} + \lambda_{\mathrm{rel}}\mathcal{L}_{\mathrm{rel}} + \lambda_{\mathrm{succ}}\mathcal{L}_{\mathrm{succ}},
\end{equation}
where $\mathcal{L}_{\mathrm{cls}}$ is the varifocal classification loss~\cite{varifocalnet}, $\mathcal{L}_{\mathrm{coord}}$ is an L1 loss on the ten-dimensional quadrilateral parameters, $\mathcal{L}_{\mathrm{geo}}$ is the Gaussian-approximation overlap loss, $\mathcal{L}_{\mathrm{rel}}$ acts on the fused global relation $\bm{R}$ after S2R, and, because positive successor edges are sparse, $\mathcal{L}_{\mathrm{succ}}$ is a row-wise multi-label cross-entropy. The weights are $\lambda_{\mathrm{cls}} = 1$, $\lambda_{\mathrm{coord}} = 5$, $\lambda_{\mathrm{geo}} = 2$, $\lambda_{\mathrm{rel}} = 10$ and $\lambda_{\mathrm{succ}} = 3$. The same supervision is applied to the intermediate decoder layers, and DINO-style query denoising~\cite{dino} is used. Phase~1 is initialized from the pre-trained PP-DocLayout\_plus-L~\cite{ppdoclayout,paddleocr3} weights and trained for 200 epochs with AdamW (base learning rate $4\times10^{-4}$, weight decay $10^{-4}$, gradient-clipping threshold 0.1), with input size sampled randomly between 672 and 928; an exponential moving average (EMA) of the weights is maintained during training. Data augmentation for this phase is described in \cref{sec:quad}.

\paragraph{Phase~2: deformation head.} The deformation head is then trained on its own. The model is initialized from the Phase-1 weights; all other parameters are frozen, frozen BatchNorm layers stay in inference mode and are excluded from the EMA update, and gradients are also stopped at the input features of the deformation head. After Phase~2, all weights other than the deformation head are therefore identical to those of Phase~1, and layout detection and reading-order outputs are unaffected.

Real photographs rarely come with accurate deformation labels, so Phase~2 is supervised synthetically. After sampling rectification parameters $\bm{\theta}_{\mathrm{gt}}$ and the position and scale of the page, we use $\bm{H}(\bm{\theta}_{\mathrm{gt}})^{-1}$, centered on the square canvas, to map a clean page and its quadrilateral annotations into the deformed coordinate frame. The deformation head predicts $\bm{\theta}_{\mathrm{pred}}$ from the deformed image; $\bm{\theta}_{\mathrm{gt}}$ supervises the parameter prediction, and $\hat{\bm{H}} = \bm{H}(\bm{\theta}_{\mathrm{pred}})$ transforms the page and element quadrilaterals in the deformed frame to compute a rectangle constraint. Training samples are rotated by $90^\circ$, $180^\circ$ or $270^\circ$ with probability 0.3; the background around the page is replaced with text-free natural images with probability 0.9; and photographic degradations---illumination gradients, vignetting, shadows, white-balance shifts, blur, noise and JPEG compression---are added with probability 0.7. The Phase-2 objective combines parameter losses with the rectangle constraint:
\begin{equation}
  \mathcal{L}_{\mathrm{deform}} = \lambda_q \mathcal{L}_{\mathrm{quad}} + \lambda_a (\mathcal{L}_{\mathrm{roll}} + \mathcal{L}_{\mathrm{shear}}) + \lambda_p (\mathcal{L}_{k_x} + \mathcal{L}_{k_y}) + \lambda_{\mathrm{rect}} \mathcal{L}_{\mathrm{rect}},
\end{equation}
where $\mathcal{L}_{\mathrm{quad}}$ is the cross-entropy of the quadrant classification, $\mathcal{L}_{\mathrm{roll}}$ and $\mathcal{L}_{\mathrm{shear}}$ are L1 losses on the in-quadrant residual angle and the shear angle, and $\mathcal{L}_{k_x}$ and $\mathcal{L}_{k_y}$ are soft-label cross-entropies over the perspective bins. $\mathcal{L}_{\mathrm{rect}}$ is a rectangle constraint defined in the rectified space: after transformation by $\hat{\bm{H}}$, the true page quadrilateral and the layout-element quadrilaterals inside it should all become axis-aligned rectangles; at most 64 elements per page are used for this term. The parameter losses constrain each component on its own; the rectangle constraint measures what the components achieve together. We set $\lambda_q = 5$, $\lambda_a = \lambda_p = 0.1$ and $\lambda_{\mathrm{rect}} = 50$, and increase $\lambda_{\mathrm{rect}}$ linearly from 0 to its target value over the first 1{,}200 steps.

\section{Recognition Data and Training}
\label{sec:data}

\begin{figure*}[t]
  \centering
  \includegraphics[width=\linewidth]{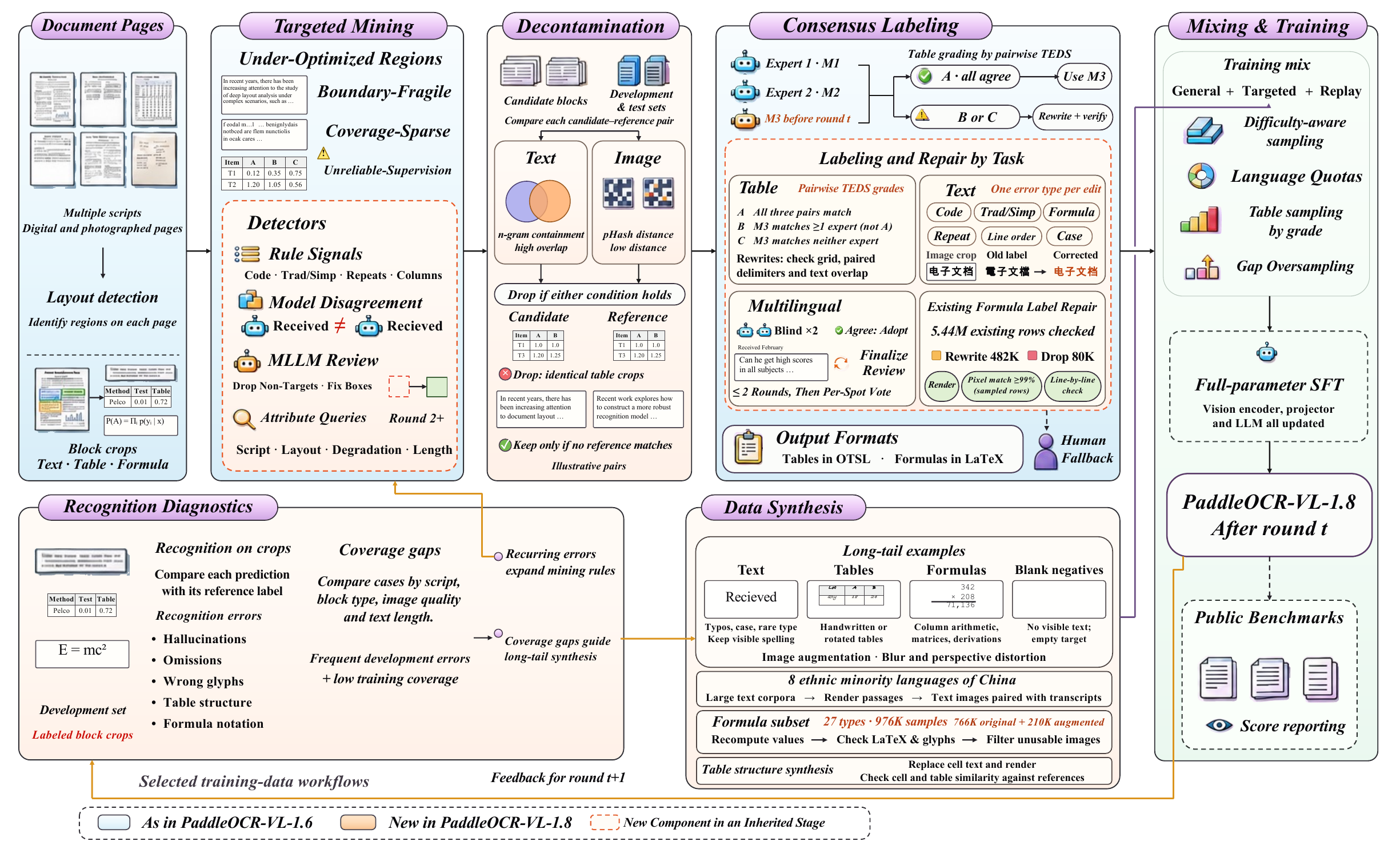}
  \caption{\textbf{Data construction for \vlm.} Candidate block crops are mined from layout-detected pages, decontaminated against development and test references, labeled and repaired per task, and mixed for full-parameter SFT. Block-level diagnostics on a labeled development set turn recurring errors into new mining rules and coverage gaps into synthesis specifications for the next round. Blue: stages inherited from PaddleOCR-VL-1.6; orange: new in PaddleOCR-VL-1.8; dashed red: new components inside inherited stages.}
  \label{fig:data}
\end{figure*}

The recognition model of \model is trained on document blocks: given a cropped region, it must faithfully transcribe the text inside, or output a structured representation of a table or formula. These tasks place different requirements on training labels. Spelling errors in the source image must be preserved verbatim; tables must recover the relations between cells; formulas must distinguish superscripts and subscripts that are close in position but different in meaning. We therefore organize data construction into four steps (candidate mining, near-duplicate filtering, task-specific labeling and repair, and targeted synthesis) and use block-level recognition diagnostics to decide which data to add in the next round (\cref{fig:data}).

\subsection{Mining Candidate Blocks and Filtering Near-Duplicates}

We first locate text, table and formula regions with layout detection and crop candidate blocks by region. Candidate selection focuses on three situations: blocks the model tends to misrecognize, blocks that existing training data cover poorly, and blocks whose existing labels may disagree with the image. Character and geometric rules retrieve samples with code, mixed Traditional and Simplified Chinese, repeated fragments and multi-column text; disagreement between the predictions of different models on the same block reveals problems that rules cannot describe in advance. For recalled candidates, we review region boundaries against the original image, discard non-target regions and fix crop boxes that truncate the target content or include text from neighboring blocks.

Before generating new labels, we check candidates for near-duplicates of evaluation reference samples on both the text and the image side. On the text side, strings are normalized and split into contiguous character $n$-grams, and we compute the fraction of the reference's $n$-grams that also appear in the candidate. This directional containment ratio catches evaluation snippets that are embedded in longer candidate blocks. On the image side, we compare the Hamming distance of perceptual hashes to catch similar blocks after resizing or slight imaging changes. A candidate is removed if its text containment with any reference reaches the filtering threshold, or if its image-hash distance falls below the corresponding threshold.

\subsection{Task-Specific Labeling and Label Repair}

\paragraph{Tables.} Two external recognition models, $M_1$ = MiniCPM-OCR~1.0~\cite{minicpmocr} and $M_2$ = MinerU2.5-Pro-2605~\cite{mineru25pro}, and the recognition model $M_3$ available before the current round each predict the same table, and pairwise TEDS~\cite{pubtabnet} determines whether their structures agree. If all three pairs reach the agreement threshold, the sample is graded A and $M_3$'s output is used. Otherwise the sample is graded B if $M_3$ agrees with at least one external model, and C if $M_3$ agrees with neither. For grades B and C, a labeling model rewrites the table against the original image, using the predictions as references; the rewrite is then checked for a valid grid structure, paired delimiters and overlap between cell text and the content in the image. Tables that pass are represented uniformly in OTSL~\cite{otsl}. The grade is kept with each sample for use in training-time sampling.

\paragraph{Text and multilingual transcription.} We decompose text repair into edit tasks that can be checked individually, each handling a single type of problem, such as Traditional/Simplified glyphs, letter case, abnormal repetition, or line order within a block. Each edit type has its own acceptance condition. For Traditional/Simplified repair, a character is replaced only when the glyph visible in the image disagrees with the old label, and the character count must be unchanged. For line-order repair, the occurrence count of every character is compared before and after reordering, so that reordering neither drops nor adds characters.

For multilingual text, two models independently view and transcribe the target region without seeing each other's output. When the two transcriptions agree, they are adopted directly. When they disagree, a finalizing model produces a revision against the image, the old label and the candidate transcriptions, and a reviewing model then checks it character by character against the image. Finalization and review run for at most two rounds. Remaining disputes are voted on only at the specific positions in question---for example, whether an accented character should be \emph{\'e} or \emph{\`e}---and positions on which the models still disagree are sent to human annotators. For blocks with neighboring text at their edges, the target region is highlighted and content outside the box is de-emphasized during labeling, reducing the chance of copying neighboring text into the label.

\paragraph{Existing formula labels.} Formula labels use \LaTeX. Repairs that preserve the meaning and layout of an expression, such as replacing incompatible environments or removing redundant line breaks, are applied with deterministic rules; entries with structural errors that cannot be reliably recovered are removed. We checked 5.44M existing formula labels, rewrote 482K and removed 80K. Rewritten entries are re-rendered, and for each rewrite type we sample entries and compare the renderings of old and new labels; the sampled pixel agreement exceeds 99\%. Finally, old and new files are aligned line by line to confirm that unmodified entries are unchanged and that each rewrite can be reproduced by its rule.

\subsection{Targeted Synthesis for Coverage Gaps}

Targeted synthesis fills in cases that are rare in the training set but common enough in practice to matter. Because the image and its label are generated together, the label reflects exactly what is visible; generation methods and quality checks differ by task.

For text, we deliberately construct spelling perturbations, case variations and rare typographic styles. For example, if the image renders the misspelling \emph{Recieved}, the transcription label also keeps \emph{Recieved}, training the model to distinguish faithful transcription from language correction. For regions with no visible text, we construct blank negatives with empty targets. On the image side, blur and perspective changes cover the appearance of the same content under different imaging conditions. For eight ethnic-minority languages of China, we select passages from large text corpora, render them as text images and use the passages directly as transcription labels, obtaining training samples in which image and text correspond one to one.

For tables, synthesis covers appearance variations such as handwriting and image degradation (illumination changes, blur, skew and warping), producing both clean and degraded renderings, and also supplements hard table structures. In structure synthesis, we keep the rows, columns and cell relations of a target table, replace the cell contents and re-render. Generated results are checked for similarity to reference samples at both the cell and the table level, so that replacing only a few words does not produce near-duplicates.

For formulas, we construct samples in 27 categories around vertical arithmetic, matrices and vectors, multi-line derivations, formulas containing Chinese or chemical expressions, and fine-grained mathematical symbols. Quality checks follow the structural difficulty: vertical arithmetic is recomputed step by step and checked for digit alignment, multi-line derivations are checked for line breaks and alignment at equals signs, and expressions with Chinese, accents or special symbols are checked for complete glyphs. After generation, we verify that the \LaTeX\ renders and filter images with missing glyphs, rendering failures or too small an effective height. The formula synthesis subset contains 976K samples: 766K original synthetic samples and 210K image-augmented samples.

\subsection{Training Mixture and Block-Level Diagnostics}

Each training round mixes general samples, targeted supplementary samples and replay samples. Sampling balances task and language coverage and adjusts the weight of samples of different difficulty according to the table agreement grades. Cases that recur in development diagnostics and are under-represented in the training set are oversampled, while replay samples maintain existing recognition capabilities. The mixture is used for full-parameter supervised fine-tuning in which the vision encoder, the projector and the language model are all updated.

\paragraph{Training configuration.} Training starts from PaddleOCR-VL-1.6. The data cover text recognition, table recognition, formula recognition, chart recognition, seal recognition and text spotting, across Chinese, English and other languages, ancient books, handwriting, low-quality scans, complex layouts and synthetic degradations. The data catalog holds about 38.74M samples; part of it is referenced repeatedly to set task proportions and oversample hard cases, giving about 46.40M training samples after expansion. We train for 3 epochs on 64 GPUs (8 nodes) with BF16 mixed precision, FlashAttention, DeepSpeed ZeRO-2 and gradient accumulation: a per-GPU batch size of 8 and 2 accumulation steps give a global batch size of 1{,}024, and the maximum input length is 16{,}384 tokens. The learning rate follows a cosine schedule from $2\times10^{-5}$ to $2\times10^{-6}$ with a 10\% warm-up.

After round $t$, we evaluate recognition on labeled document blocks of a development set. Diagnosis fixes the input crop and compares the prediction with the reference label of that crop, distinguishing extra generation (hallucination), omission, wrong glyphs, table-structure errors and formula-notation errors. These errors are then organized by script, block type, image quality and text length, and compared with the coverage of corresponding samples in the training set. Problems that recur and can be described by explicit attributes become new mining conditions; when the corresponding type is also rare in the training set, synthesis samples are designed accordingly. Diagnosis after round $t$ thus provides round $t+1$ with reusable retrieval conditions, synthesis specifications and sampling evidence. Public benchmarks are used only for score reporting and do not enter this loop.

\section{Evaluation}
\label{sec:eval}

\FloatBarrier
\subsection{Setup}
\label{sec:eval-setup}

\paragraph{Baselines.} We compare against two groups of systems. \emph{Specialized OCR and document-parsing models}: MiniCPM-OCR 1.0~\cite{minicpmocr}, OvisOCR3~\cite{ovisocr3}, Xiaomi-OCR-0~\cite{xiaomiocr0}, OXR-1.0~\cite{oxr}, TeleOCR~\cite{teleocr}, DeepSeek-OCR and DeepSeek-OCR~2~\cite{deepseekocr,deepseekocr2}, GLM-OCR~\cite{glmocr}, HunyuanOCR and HunyuanOCR-1.5~\cite{hunyuanocr,hunyuanocr15}, and MinerU2.5-Pro-2605~\cite{mineru25pro}. \emph{General-purpose multimodal models}: Gemini 4 Argon, GPT-6 Astra, GPT-6.1 Sol, Claude Opus 5 and Claude Opus 5.5, Qwen3.8-Max-0902, Kimi K3, GLM-5.3-Flash, DeepSeek-V4.1-Flash, MiniMax M3, MiniMax M3.1 Flash and Grok 4.6; CMLOCRBench additionally includes several models from its internal leaderboard. Official model identifiers are listed in \cref{tab:model-ids} (Appendix~\ref{app:ids}).

\paragraph{Result provenance.} For OmniDocBench v1.6, rows marked $\dagger$ are taken from the official leaderboard~\cite{omnidocbench16} and all other rows are evaluated locally with the same protocol; MinerU2.5-Pro on the leaderboard corresponds to MinerU2.5-Pro-2605-1.2B. PaddleOCR-VL-1.5/1.6 rows on OmniDocBench v1.6 are taken from the PaddleOCR-VL-1.6 report~\cite{paddleocrvl16} ($\P$), and on Real5-OmniDocBench from the official Real5 leaderboard~\cite{real5}. Except on CMLOCRBench (\cref{tab:cmlocr}), all in-house results use the recognition module of each PaddleOCR-VL version without independent layout detection. All baseline scores are reported as measured.

{\sloppy \paragraph{\model configuration.} Page-level benchmarks use the full system, \layout followed by \vlm. The in-house block, line and transcription benchmarks use the recognition model alone, as noted for each one. Page rectification (\cref{sec:deform}) is enabled in these runs. Chart and seal recognition are off, so chart and seal regions are kept as images. Decoding and the layout detection threshold follow the default settings of the released pipeline.\par}

\paragraph{Table conventions.} Bold and underline mark the best and second-best value in each column. Rankings are computed at the precision shown in the table (up to four decimals for edit distances); tied values receive the same mark. Within each group, rows are sorted by the main metric where a table has one.

\FloatBarrier
\subsection{Document Parsing on Public Benchmarks}
\label{sec:eval-parsing}

\FloatBarrier
\subsubsection{OmniDocBench v1.6}

OmniDocBench~\cite{omnidocbench} evaluates text, formulas, tables and reading order on pages from academic papers, textbooks, exam papers, financial reports, newspapers, magazines, books and slides. Version 1.6~\cite{omnidocbench16} contains 1{,}651 pages: it adds a 296-page hard subset and introduces multi-granularity adaptive matching (MGAM), which reduces the bias of fixed-granularity one-to-one matching. We follow the end-to-end protocol of the official v1.6\_full leaderboard. The Overall score is
\begin{equation}
  \text{Overall} = \tfrac{1}{3}\big[(1 - \text{Text Edit}) \times 100 + \text{Formula CDM} + \text{Table TEDS}\big],
\end{equation}
where text and reading order use normalized edit distance, formulas use CDM~\cite{cdm} and tables use TEDS~\cite{pubtabnet}; TEDS-S measures structure only.

\begin{table}[!ht]
  \centering
  \caption{\textbf{OmniDocBench v1.6} (end-to-end, v1.6\_full). $\dagger$: official leaderboard; $\P$: from the PaddleOCR-VL-1.6 report~\cite{paddleocrvl16}; other rows: local evaluation with the official protocol.}
  \label{tab:omnidocbench}
  \small
  \begin{adjustbox}{max width=\linewidth}\begin{tabular}{@{}l cccccc@{}}
    \toprule
    Model & Overall$\uparrow$ & Text Edit$\downarrow$ & Formula CDM$\uparrow$ & Table TEDS$\uparrow$ & Table TEDS-S$\uparrow$ & Read.\ Order Edit$\downarrow$ \\
    \midrule
    \grouprow{7}{\grpspec}
DeepSeek-OCR & 87.00 & 0.0859 & 86.04 & 83.53 & 86.87 & 0.1774 \\
HunyuanOCR$^{\dagger}$ & 89.95 & 0.088 & 87.68 & 91.01 & 93.23 & 0.171 \\
DeepSeek-OCR 2$^{\dagger}$ & 90.25 & 0.050 & 91.84 & 83.89 & 87.75 & 0.144 \\
GLM-OCR$^{\dagger}$ & 95.22 & 0.044 & 97.18 & 92.83 & 95.39 & 0.133 \\
HunyuanOCR-1.5 & 95.40 & 0.0341 & 94.53 & 95.07 & 96.28 & 0.1238 \\
MinerU2.5-Pro-2605$^{\dagger}$ & 95.75 & 0.036 & 97.45 & 93.42 & 95.92 & 0.120 \\
MiniCPM-OCR 1.0$^{\dagger}$ & 96.44 & 0.0316 & 98.08 & 94.40 & 96.60 & 0.1269 \\
OvisOCR3$^{\dagger}$ & 96.69 & \underline{0.0258} & 97.66 & 94.99 & 97.36 & \underline{0.1133} \\
Xiaomi-OCR-0 & 96.85 & 0.0313 & \textbf{98.43} & 95.26 & 97.35 & 0.1229 \\
TeleOCR$^{\dagger}$ & 96.91 & 0.0267 & 96.59 & \textbf{96.82} & 98.18 & 0.1184 \\
OXR-1.0$^{\dagger}$ & \underline{97.03} & \textbf{0.0244} & 96.93 & \underline{96.61} & \textbf{98.44} & 0.1216 \\
\midrule
\grouprow{7}{\grpgeneral}
DeepSeek-V4.1-Flash & 90.69 & 0.1063 & 93.86 & 88.83 & 92.67 & 0.1919 \\
MiniMax M3 & 91.89 & 0.0645 & 91.93 & 90.19 & 94.05 & 0.1489 \\
MiniMax M3.1 Flash & 92.17 & 0.0549 & 91.82 & 90.17 & 93.74 & 0.1493 \\
Grok 4.6 & 92.98 & 0.0462 & 92.85 & 90.70 & 93.75 & 0.1459 \\
Claude Opus 5 & 93.43 & 0.0504 & 94.49 & 90.83 & 94.21 & 0.1352 \\
GLM-5.3-Flash & 93.53 & 0.0483 & 95.04 & 90.38 & 94.15 & 0.1461 \\
Kimi K3 & 93.86 & 0.0464 & 96.69 & 89.51 & 92.72 & 0.1428 \\
GPT-6.1 Sol & 94.04 & 0.0506 & 95.03 & 92.16 & 95.48 & 0.1351 \\
GPT-6 Astra & 94.31 & 0.0475 & 95.10 & 92.58 & 95.78 & 0.1357 \\
Gemini 4 Argon & 94.49 & 0.0421 & 96.08 & 91.60 & 94.93 & 0.1507 \\
Claude Opus 5.5 & 94.64 & 0.0449 & 95.47 & 92.93 & 96.08 & 0.1345 \\
Qwen3.8-Max-0902 & 94.82 & 0.0394 & 95.69 & 92.71 & 95.60 & 0.1353 \\
\midrule
\grouprow{7}{\grppaddle}
PaddleOCR-VL-1.5$^{\P}$ & 94.93 & 0.038 & 96.89 & 91.67 & 94.37 & 0.130 \\
PaddleOCR-VL-1.6$^{\P}$ & 96.33 & 0.033 & 97.49 & 94.76 & 97.11 & 0.127 \\
\rowcolor{paddlebg}\textbf{PaddleOCR-VL-1.8} & \textbf{97.44} & \underline{0.0258} & \underline{98.35} & 96.56 & \underline{98.31} & \textbf{0.1131} \\
 
    \bottomrule
  \end{tabular}\end{adjustbox}
\end{table}

\Cref{tab:omnidocbench} shows that \model reaches an Overall score of 97.44, the highest among all compared systems and 1.11 points above PaddleOCR-VL-1.6. It is 2.6--3.0 points above the strongest general-purpose models (Qwen3.8-Max-0902 94.82, Claude Opus 5.5 94.64, Gemini 4 Argon 94.49). Its reading-order edit distance, 0.1131, is the lowest in the table (OvisOCR3 follows at 0.1133), which fits the reading-order modeling of \layout; text edit distance is 0.0258, formula CDM 98.35 and table TEDS/TEDS-S 96.56/98.31. Relative to PaddleOCR-VL-1.6, the largest gains are in tables (TEDS $+1.80$, TEDS-S $+1.20$) and reading order ($0.127 \rightarrow 0.113$).

\FloatBarrier
\subsubsection{Real5-OmniDocBench}

Real5-OmniDocBench~\cite{real5} physically reconstructs all 1{,}355 pages of OmniDocBench v1.5 under five conditions, giving 6{,}775 images in total: skew, warping, scanning, illumination change and screen photography. The scanning subset was captured with a document scanner at 1200\,dpi and the other four with handheld mobile phones. Each subset uses the OmniDocBench Overall score; \cref{tab:real5} reports the five subsets and their mean, and per-metric results for each subset are in Appendix~\ref{app:real5}.

\begin{table}[!ht]
  \centering
  \caption{\textbf{Real5-OmniDocBench}: Overall score per subset and mean over the five subsets. PaddleOCR-VL-1.5/1.6 results are from the official Real5 leaderboard.}
  \label{tab:real5}
  \small
  \begin{adjustbox}{max width=\linewidth}\begin{tabular}{@{}l cccccc@{}}
    \toprule
    Model & Mean$\uparrow$ & Skew & Warping & Scanning & Illumination & Screen photo. \\
    \midrule
    \grouprow{7}{\grpspec}
DeepSeek-OCR 2 & 73.08 & 62.02 & 65.97 & 89.74 & 76.00 & 71.67 \\
DeepSeek-OCR & 73.89 & 63.32 & 67.85 & 85.84 & 77.79 & 74.68 \\
TeleOCR & 86.09 & 73.49 & 83.07 & 93.27 & 91.17 & 89.46 \\
OXR-1.0 & 86.59 & 76.71 & 85.45 & 93.35 & 90.45 & 87.01 \\
HunyuanOCR & 87.92 & 86.89 & 87.15 & 89.71 & 88.30 & 87.52 \\
HunyuanOCR-1.5 & 88.59 & 87.29 & 87.79 & 90.11 & 89.32 & 88.46 \\
MinerU2.5-Pro-2605 & 88.95 & 80.79 & 88.46 & 92.32 & 91.56 & 91.62 \\
GLM-OCR & 91.88 & 89.55 & 91.62 & 92.89 & 92.85 & 92.48 \\
Xiaomi-OCR-0 & 92.78 & 91.69 & 92.81 & 93.78 & 92.79 & 92.82 \\
OvisOCR3 & 93.60 & \underline{93.34} & 92.85 & 94.11 & \underline{94.03} & 93.66 \\
MiniCPM-OCR 1.0 & \underline{93.73} & 93.28 & \underline{93.42} & 94.51 & 93.72 & \underline{93.74} \\
\midrule
\grouprow{7}{\grpgeneral}
DeepSeek-V4.1-Flash & 86.63 & 85.83 & 85.62 & 88.55 & 87.58 & 85.55 \\
MiniMax M3 & 87.15 & 85.71 & 85.65 & 89.48 & 87.20 & 87.71 \\
MiniMax M3.1 Flash & 88.10 & 86.81 & 86.77 & 90.06 & 88.40 & 88.46 \\
GPT-6.1 Sol & 89.22 & 89.43 & 88.86 & 90.49 & 88.89 & 88.42 \\
GPT-6 Astra & 89.56 & 89.75 & 89.12 & 90.74 & 89.36 & 88.84 \\
Gemini 4 Argon & 89.97 & 89.90 & 89.90 & 90.92 & 91.18 & 87.94 \\
GLM-5.3-Flash & 90.29 & 89.66 & 89.98 & 90.93 & 90.91 & 89.98 \\
Grok 4.6 & 90.29 & 89.56 & 90.48 & 91.12 & 90.24 & 90.05 \\
Claude Opus 5 & 90.99 & 90.88 & 90.73 & 91.94 & 91.06 & 90.36 \\
Kimi K3 & 91.23 & 90.51 & 91.39 & 91.68 & 91.55 & 91.02 \\
Qwen3.8-Max-0902 & 91.70 & 91.68 & 91.07 & 92.50 & 91.91 & 91.32 \\
Claude Opus 5.5 & 91.73 & 92.08 & 91.37 & 92.69 & 91.72 & 90.77 \\
\midrule
\grouprow{7}{\grppaddle}
PaddleOCR-VL-1.5 & 92.05 & 91.66 & 91.25 & 93.43 & 92.16 & 91.76 \\
PaddleOCR-VL-1.6 & 93.19 & 92.66 & 92.48 & \underline{94.74} & 93.28 & 92.78 \\
\rowcolor{paddlebg}\textbf{PaddleOCR-VL-1.8} & \textbf{94.67} & \textbf{94.78} & \textbf{94.58} & \textbf{95.08} & \textbf{94.38} & \textbf{94.53} \\
 
    \bottomrule
  \end{tabular}\end{adjustbox}
\end{table}

\model ranks first on every subset and on the mean (94.67), 1.48 points above PaddleOCR-VL-1.6 (93.19). Its scores vary by only 0.70 points across subsets (94.38--95.08), i.e., accuracy is nearly independent of the degradation type. On the skew and warping subsets, which the quadrilateral boxes and geometric modeling of \layout target, \model improves over PaddleOCR-VL-1.6 by 2.12 and 2.10 points. Tables benefit most (skew-subset TEDS 95.63 versus 91.04 for PaddleOCR-VL-1.6, and the lowest table edit distance on all five subsets; Appendix~\ref{app:real5}), while formula CDM stays between 92.09 and 93.31.

\FloatBarrier
\subsubsection{Wild-OmniDocBench}

Wild-OmniDocBench~\cite{wildomnidocbench} converts OmniDocBench into real captured document images that keep the original annotations and evaluation protocol; our evaluation uses 1{,}350 images.\footnote{Wild-OmniDocBench only contains images paired with OmniDocBench v1.5, so all models on this benchmark are evaluated with the OmniDocBench v1.5 protocol rather than the v1.6 protocol.} Images are collected in two ways: paper documents that are folded, bent or crumpled and then photographed under directional, uneven or low light; and electronic documents re-captured from screens, introducing moir\'e, reflections and brightness changes. Unlike Real5, which splits subsets by a single degradation type, one Wild-OmniDocBench page may combine several degradations.

\begin{table}[!ht]
  \centering
  \caption{\textbf{Wild-OmniDocBench.}}
  \label{tab:wild}
  \small
  \setlength{\tabcolsep}{4.5pt}
  \begin{adjustbox}{max width=\linewidth}\begin{tabular}{@{}l ccccccc@{}}
    \toprule
    & & & Formula & \multicolumn{3}{c}{Table} & \\
    \cmidrule(lr){4-4}\cmidrule(lr){5-7}
    Model & Overall$\uparrow$ & Text Edit$\downarrow$ & CDM$\uparrow$ & TEDS$\uparrow$ & TEDS-S$\uparrow$ & Edit$\downarrow$ & Read.\ Order Edit$\downarrow$ \\
    \midrule
    \grouprow{8}{\grpspec}
DeepSeek-OCR & 70.97 & 0.2609 & 74.79 & 64.21 & 70.30 & 0.3060 & 0.1931 \\
DeepSeek-OCR 2 & 71.76 & 0.2417 & 75.62 & 63.83 & 69.32 & 0.3107 & 0.1855 \\
OXR-1.0 & 79.43 & 0.1571 & 79.48 & 74.52 & 79.66 & 0.2264 & 0.1474 \\
HunyuanOCR & 82.53 & 0.1474 & 84.40 & 77.94 & 82.20 & 0.1946 & 0.1382 \\
HunyuanOCR-1.5 & 83.82 & 0.1240 & 85.92 & 77.94 & 82.06 & 0.1815 & 0.1116 \\
GLM-OCR & 84.41 & 0.1601 & 83.46 & 85.79 & 90.74 & 0.1164 & 0.1615 \\
MinerU2.5-Pro-2605 & 84.62 & 0.1343 & 82.01 & 85.27 & 90.63 & 0.1179 & 0.1262 \\
Xiaomi-OCR-0 & 85.38 & 0.1277 & 82.17 & 86.74 & 91.47 & 0.1095 & 0.1315 \\
TeleOCR & 88.20 & 0.1070 & 86.38 & 88.93 & 93.30 & 0.0898 & \underline{0.0718} \\
MiniCPM-OCR 1.0 & 89.82 & 0.0909 & 89.28 & 89.28 & 93.75 & 0.0846 & 0.0917 \\
OvisOCR3 & \underline{90.19} & 0.0927 & 89.30 & \underline{90.53} & \underline{94.56} & \underline{0.0767} & 0.0855 \\
\midrule
\grouprow{8}{\grpgeneral}
MiniMax M3 & 81.98 & 0.1747 & 83.60 & 79.81 & 87.92 & 0.1661 & 0.1329 \\
MiniMax M3.1 Flash & 83.56 & 0.1540 & 84.06 & 82.02 & 89.77 & 0.1381 & 0.1182 \\
DeepSeek-V4.1-Flash & 84.46 & 0.1504 & 85.53 & 82.89 & 90.18 & 0.1312 & 0.1383 \\
GPT-6.1 Sol & 86.40 & 0.1425 & 85.91 & 87.54 & 93.74 & 0.1068 & 0.1018 \\
Kimi K3 & 86.58 & 0.1016 & 86.73 & 83.18 & 88.24 & 0.1474 & 0.1064 \\
GLM-5.3-Flash & 86.88 & 0.1255 & 88.09 & 85.11 & 91.02 & 0.1437 & 0.1082 \\
GPT-6 Astra & 87.03 & 0.1353 & 85.94 & 88.69 & 94.37 & 0.1019 & 0.0989 \\
Grok 4.6 & 87.69 & 0.0941 & 86.98 & 85.50 & 90.48 & 0.1185 & 0.0875 \\
Claude Opus 5 & 89.28 & 0.1100 & \textbf{90.31} & 88.53 & 92.92 & 0.1032 & 0.0922 \\
Claude Opus 5.5 & 89.46 & 0.1034 & 88.84 & 89.89 & 94.08 & 0.0888 & 0.0881 \\
Gemini 4 Argon & 89.69 & \underline{0.0850} & 87.81 & 89.75 & 94.31 & 0.0926 & 0.0777 \\
Qwen3.8-Max-0902 & 89.73 & 0.0949 & 89.53 & 89.15 & 93.79 & 0.0888 & 0.0837 \\
\midrule
\grouprow{8}{\grppaddle}
PaddleOCR-VL-1.6 & 84.83 & 0.1294 & 82.47 & 84.96 & 90.22 & 0.1196 & 0.1345 \\
\rowcolor{paddlebg}\textbf{PaddleOCR-VL-1.8} & \textbf{91.18} & \textbf{0.0833} & \underline{89.80} & \textbf{92.08} & \textbf{95.53} & \textbf{0.0637} & \textbf{0.0635} \\
 
    \bottomrule
  \end{tabular}\end{adjustbox}
\end{table}

On this harder, mixed-degradation benchmark (\cref{tab:wild}), \model obtains 91.18 Overall, the highest among the compared systems. The advantage comes mainly from structure: table TEDS (92.08) and reading-order edit distance (0.0635) are both the best in the table. Relative to PaddleOCR-VL-1.6, Overall improves by 6.35 points and the reading-order edit distance drops from 0.1345 to 0.0635.

\FloatBarrier
\subsubsection{MDPBench}

MDPBench~\cite{mdpbench} evaluates multilingual document parsing on 3{,}400 images covering 17 languages. It contains 850 born-digital pages, each paired with three photographs (two indoor, one outdoor) taken under paper deformation, viewpoint change, illumination change and screen glare. Languages are grouped into the benchmark's Latin (9) and non-Latin (8) script groups. Text and reading order are scored as $100\times(1-\text{NED})$, formulas with CDM and tables with TEDS; metrics are first aggregated within a page and then averaged over pages, excluding headers, footers, page numbers and footnotes. All models are scored with the official MDPBench evaluation protocol, on 2{,}810 images.

\begin{table}[!ht]
  \centering
  \caption{\textbf{MDPBench} (2{,}810 images). Overall is reported on all images and separately on digital and photographed pages; element scores are on all images. Per-language results are in \cref{tab:mdpbench-lang,tab:mdpbench-lang-latin}.}
  \label{tab:mdpbench}
  \small
  \setlength{\tabcolsep}{4.2pt}
  \begin{adjustbox}{max width=\linewidth}\begin{tabular}{@{}l ccc cccc cc@{}}
    \toprule
    & \multicolumn{3}{c}{Overall$\uparrow$} & & & & & \multicolumn{2}{c}{Script group$\uparrow$} \\
    \cmidrule(lr){2-4}\cmidrule(lr){9-10}
    Model & All & Digital & Photo & Text$\uparrow$ & Formula$\uparrow$ & Table$\uparrow$ & Read.\ Order$\uparrow$ & Latin & Non-Latin \\
    \midrule
    \grouprow{10}{\grpspec}
DeepSeek-OCR 2 & 53.80 & 82.06 & 43.22 & 51.61 & 55.80 & 40.06 & 64.52 & 57.73 & 48.86 \\
DeepSeek-OCR & 54.52 & 79.83 & 45.03 & 53.20 & 63.04 & 37.82 & 65.00 & 55.95 & 52.17 \\
TeleOCR & 58.28 & 72.38 & 52.96 & 57.03 & 73.56 & 60.02 & 75.15 & 73.36 & 37.49 \\
OXR-1.0 & 59.95 & 75.43 & 54.09 & 57.69 & 70.35 & 57.45 & 68.04 & 71.71 & 43.32 \\
GLM-OCR & 68.61 & 78.81 & 64.78 & 68.84 & 72.21 & 62.95 & 69.78 & 79.79 & 52.71 \\
HunyuanOCR-1.5 & 70.07 & 80.25 & 66.26 & 71.15 & 74.54 & 47.76 & 74.50 & 73.47 & 65.70 \\
HunyuanOCR & 70.12 & 80.79 & 66.09 & 70.59 & 64.83 & 55.89 & 72.09 & 73.65 & 66.48 \\
MinerU2.5-Pro-2605 & 73.18 & 89.91 & 66.90 & 72.19 & 72.64 & 71.27 & 73.50 & 77.11 & 67.83 \\
Xiaomi-OCR-0 & 73.58 & 86.39 & 68.74 & 73.54 & 72.29 & 65.67 & 74.25 & 80.30 & 64.09 \\
MiniCPM-OCR 1.0 & 78.07 & 88.84 & 74.01 & 78.99 & 72.80 & 66.66 & 75.30 & 82.48 & 72.40 \\
OvisOCR3 & \underline{88.78} & 92.77 & \underline{87.27} & \underline{90.47} & 88.37 & 77.34 & \underline{88.42} & 89.26 & \underline{89.19} \\
\midrule
\grouprow{10}{\grpgeneral}
GLM-5.3-Flash & 36.50 & 49.73 & 31.54 & 36.77 & 39.77 & 19.85 & 37.11 & 50.34 & 18.11 \\
DeepSeek-V4.1-Flash & 68.48 & 79.60 & 64.32 & 67.89 & 83.52 & 57.84 & 73.34 & 72.70 & 62.62 \\
MiniMax M3 & 68.75 & 82.09 & 63.76 & 68.33 & 81.28 & 62.37 & 75.68 & 76.56 & 58.72 \\
MiniMax M3.1 Flash & 74.37 & 87.05 & 69.60 & 73.86 & 82.59 & 71.56 & 79.15 & 80.51 & 66.93 \\
Kimi K3 & 79.18 & 85.45 & 76.83 & 80.55 & 89.90 & 61.97 & 79.68 & 82.25 & 75.12 \\
Grok 4.6 & 81.72 & 87.19 & 79.68 & 83.01 & 85.77 & 68.05 & 82.92 & 84.58 & 77.89 \\
Claude Opus 5 & 85.32 & 90.89 & 83.22 & 85.97 & 88.56 & 78.31 & 85.65 & 88.65 & 81.73 \\
Qwen3.8-Max-0902 & 85.43 & 91.72 & 83.07 & 86.31 & 89.76 & 76.92 & 86.38 & 88.35 & 81.93 \\
Gemini 4 Argon & 85.64 & 88.84 & 84.44 & 86.51 & 84.76 & 74.59 & 84.02 & 83.42 & 88.62 \\
GPT-6.1 Sol & 85.93 & 91.72 & 83.75 & 86.90 & \underline{91.12} & 78.03 & 86.85 & 87.66 & 84.40 \\
GPT-6 Astra & 86.92 & 92.26 & 84.92 & 87.79 & \textbf{91.30} & \underline{78.87} & 87.65 & 88.06 & 86.10 \\
Claude Opus 5.5 & 88.56 & \underline{92.81} & 86.97 & 89.69 & 90.76 & \textbf{79.33} & 87.87 & \underline{90.11} & 87.09 \\
\midrule
\grouprow{10}{\grppaddle}
PaddleOCR-VL-1.6 & 80.60 & 88.90 & 77.46 & 82.56 & 77.18 & 64.73 & 77.39 & 82.97 & 77.72 \\
\rowcolor{paddlebg}\textbf{PaddleOCR-VL-1.8} & \textbf{91.02} & \textbf{93.51} & \textbf{90.08} & \textbf{92.99} & 87.20 & 78.70 & \textbf{89.55} & \textbf{90.93} & \textbf{91.80} \\
 
    \bottomrule
  \end{tabular}\end{adjustbox}
\end{table}

\model achieves 91.02 Overall on MDPBench (\cref{tab:mdpbench}), the highest among the compared systems, and leads both script groups (Latin 90.93, non-Latin 91.80). First, the drop from digital to photographed pages is small ($93.51 \rightarrow 90.08$, $-3.43$), so multilingual robustness carries over to captured documents. Second, the improvement over PaddleOCR-VL-1.6 is concentrated in non-Latin scripts ($77.72 \rightarrow 91.80$), with large gains on Simplified Chinese ($87.59 \rightarrow 95.03$), Arabic ($76.26 \rightarrow 94.20$), Hindi ($70.82 \rightarrow 94.32$) and Thai ($69.94 \rightarrow 88.72$). Element-level scores are 92.99 for text, 87.20 for formulas, 78.70 for tables and 89.55 for reading order; per-language results are in \cref{tab:mdpbench-lang,tab:mdpbench-lang-latin}.

\FloatBarrier
\subsubsection{CHAOS-Bench}

The benchmarks above reward outputs that match the reference, but they cannot tell whether a model read a word or guessed it from context. CHAOS-Bench~\cite{hunyuanocr15} (Character-level Hallucination Assessment for OCR, Seeing-is-believing), released with HunyuanOCR-1.5, probes exactly this. Its 500 academic-paper pages contain 1{,}025 subtle character-level edits (homoglyphs, visually similar characters and confusable punctuation), so a faithful model must transcribe what is printed even when it is a non-word. Models transcribe each full page (official full-page protocol). \emph{Faithful accuracy} is the share of edited positions reproduced exactly as printed; \emph{hallucination rate} is the share replaced by something else, typically the ``correct'' word; \emph{missing rate} is the share omitted altogether; the three sum to 100\%. \emph{Pass} is the share of pages with no error at any edited position.

\begin{table}[!ht]
  \centering
  \caption{\textbf{CHAOS-Bench} (500 pages, 1{,}025 character-level edits, full-page protocol). Each model's best run under this protocol is reported. Gemini 4 Argon is omitted because its runs contain provider failures (pages with no output). The PaddleOCR-VL-1.6 row uses the PaddleOCR-VL-1.6 recognition model with PP-DocLayoutV4.}
  \label{tab:chaos}
  \small
  \begin{tabular}{@{}l cccc@{}}
    \toprule
    Model & Faithful Acc.$\uparrow$ & Hallucination$\downarrow$ & Missing$\downarrow$ & Pass$\uparrow$ \\
    \midrule
    \grouprow{5}{\grpgeneral}
MiniMax M3.1 Flash & 2.15 & 92.98 & 4.88 & 0.20 \\
MiniMax M3 & 2.24 & 92.88 & 4.88 & 0.20 \\
GPT-6.1 Sol & 2.83 & 93.76 & \underline{3.41} & 0.40 \\
DeepSeek-V4.1-Flash & 3.41 & 91.90 & 4.68 & 0.40 \\
GPT-6 Astra & 3.61 & 92.88 & 3.51 & 0.80 \\
Qwen3.8-Max-0902 & 4.78 & 91.32 & 3.90 & 1.40 \\
GLM-5.3-Flash & 4.98 & 90.05 & 4.98 & 1.40 \\
Kimi K3 & 7.71 & 88.98 & \textbf{3.32} & 2.40 \\
Grok 4.6 & 14.54 & 80.78 & 4.68 & 3.80 \\
Claude Opus 5 & 30.83 & 64.00 & 5.17 & \underline{16.40} \\
Claude Opus 5.5 & \textbf{42.24} & \textbf{53.95} & 3.80 & \textbf{27.40} \\
\midrule
\grouprow{5}{\grpspec}
OvisOCR3 & 5.56 & 88.78 & 5.66 & 1.00 \\
DeepSeek-OCR & 9.85 & 83.22 & 6.93 & 2.20 \\
HunyuanOCR & 12.68 & 79.41 & 7.90 & 3.00 \\
GLM-OCR & 13.46 & 78.34 & 8.20 & 4.40 \\
DeepSeek-OCR 2 & 13.66 & 78.63 & 7.71 & 2.60 \\
MinerU2.5-Pro-2605 & 13.85 & 81.56 & 4.59 & 3.60 \\
HunyuanOCR-1.5 & 16.29 & 75.51 & 8.20 & 5.40 \\
Xiaomi-OCR-0 & 17.85 & 77.07 & 5.07 & 5.60 \\
TeleOCR & 23.12 & 71.51 & 5.37 & 6.20 \\
OXR-1.0 & 26.73 & 66.73 & 6.54 & 10.20 \\
MiniCPM-OCR 1.0 & 30.83 & 63.71 & 5.46 & 12.20 \\
\midrule
\grouprow{5}{\grppaddle}
PaddleOCR-VL-1.6 & 10.73 & 83.71 & 5.56 & 1.40 \\
\rowcolor{paddlebg}\textbf{PaddleOCR-VL-1.8} & \underline{31.41} & \underline{63.32} & 5.27 & 12.60 \\
 
    \bottomrule
  \end{tabular}
\end{table}

Absolute scores are low across the board, since the edits are visually tiny and language priors pull models toward the expected spelling. \model reaches a faithful accuracy of 31.41, the highest among specialized OCR models and second overall behind Claude Opus 5.5 (42.24); nine of the eleven general-purpose models fall below 15, with hallucination rates of 81--94\%. Compared with PaddleOCR-VL-1.6 under the same layout model, faithful accuracy roughly triples (10.73 $\rightarrow$ 31.41), the hallucination rate drops by 20 points (83.71 $\rightarrow$ 63.32), and the share of error-free pages rises from 1.40\% to 12.60\%. This is the behavior the faithful-transcription synthesis of \cref{sec:data} is designed to produce: when the image shows a misspelling, the training label keeps it.

\FloatBarrier
\subsection{Core Sub-Capabilities on In-House Benchmarks}
\label{sec:eval-core}

We further evaluate five capabilities on in-house test sets (\cref{tab:core}; detailed tables in Appendix~\ref{app:core}) and ethnic-minority-language OCR on our CMLOCRBench (\cref{tab:cmlocr}).

\begin{itemize}
  \item \textbf{Table recognition}: 1{,}258 hard-case images with structure annotations, covering 20 table types across languages, border styles and document types, including tables with formulas, merged cells, handwriting and low-quality scans; metrics are TEDS and TEDS-S.
  \item \textbf{Ancient Chinese books}: 713 scanned or photocopied pages of block-printed books, mainly vertical Traditional Chinese read right to left; pages are often two-leaf spreads with block centers, fishtail marks, ear tabs, carver information and double-line small-character commentary, and the text includes variant characters, rare characters and CJK extension characters, with uneven ink, touching strokes, bleed-through or watermarks. We report character accuracy, mean edit distance, reading-order NED and rare-character accuracy.
  \item \textbf{Rare Chinese characters}: 16{,}502 rendered text images measuring recognition of low-frequency characters. The main metric is $1-\mathrm{CER}$; we also report character accuracy and mean edit distance (edits per image). The two accuracy notions are not interchangeable: for models that produce runaway outputs they differ greatly (e.g., OXR-1.0 has 19.09 character accuracy but 571 edits per image on average, so its $1-\mathrm{CER}$ is only 1.79).
  \item \textbf{Text-line recognition}: 49{,}629 cropped text-line images without layout detection, covering 12 categories including Chinese and English handwriting, Japanese, easily confused characters, special symbols and artistic fonts; we report character accuracy and mean edit distance.
  \item \textbf{Text detection}: the localization of text regions, measured with precision, recall and Hmean. The test set covers 11 scene types (1{,}340 images); we report the 9 scene types other than Traditional Chinese and curved/deformed pages, and all models are scored on the same 1{,}103 images. \model uses its text-spotting prompt without the independent layout model. Models without native text-localization output obtain low scores on this task by construction.
\end{itemize}

\begin{table}[!ht]
  \centering
  \caption{\textbf{Core sub-capabilities on in-house benchmarks.} Table: TEDS / TEDS-S on 1{,}258 hard tables. Ancient: character accuracy on 713 ancient-book pages. Rare: $1-\mathrm{CER}$ on 16{,}502 rare-character images. Text line: character accuracy on 49{,}629 lines. Detection: Hmean over 9 scene types. ``--'': not evaluated.}
  \label{tab:core}
  \small
  \begin{adjustbox}{max width=\linewidth}\begin{tabular}{@{}l cc c c c c@{}}
    \toprule
    & \multicolumn{2}{c}{Table} & Ancient & Rare chars & Text line & Detection \\
    \cmidrule(lr){2-3}
    Model & TEDS$\uparrow$ & TEDS-S$\uparrow$ & Acc.$\uparrow$ & $1-$CER$\uparrow$ & Acc.$\uparrow$ & Hmean$\uparrow$ \\
    \midrule
    \grouprow{7}{\grpspec}
MiniCPM-OCR 1.0 & 91.43 & \underline{95.04} & 81.26 & 10.53 & 67.36 & 12.73 \\
OvisOCR3 & 87.08 & 90.74 & 87.56 & 18.84 & 62.48 & 15.87 \\
Xiaomi-OCR-0 & 90.68 & 94.44 & 20.52 & 21.11 & 62.58 & 13.05 \\
OXR-1.0 & 87.95 & 92.48 & 65.25 & 1.79 & 72.43 & 15.53 \\
TeleOCR & 87.61 & 92.54 & 26.77 & 2.91 & 62.53 & 20.88 \\
DeepSeek-OCR & 73.96 & 79.36 & 32.90 & 0.66 & 41.97 & 65.27 \\
GLM-OCR & 88.18 & 92.76 & 85.10 & \underline{48.29} & 75.19 & 10.39 \\
HunyuanOCR-1.5 & 81.53 & 87.05 & 91.20 & 19.05 & 75.21 & 66.38 \\
HunyuanOCR & 82.41 & 87.85 & 91.08 & 19.31 & 76.68 & 57.97 \\
DeepSeek-OCR 2 & 73.56 & 78.86 & 25.73 & 0.36 & 32.61 & 11.46 \\
MinerU2.5-Pro-2605 & 90.17 & 94.32 & 80.30 & 13.15 & 73.84 & 21.04 \\
\midrule
\grouprow{7}{\grpgeneral}
Claude Opus 5 & 88.92 & 93.28 & 79.52 & 20.58 & 64.60 & 29.23 \\
Claude Opus 5.5 & 90.33 & 94.11 & 89.65 & 16.58 & 74.53 & 54.62 \\
GPT-6 Astra & 90.44 & 94.18 & 87.17 & 14.47 & 65.07 & 87.58 \\
GPT-6.1 Sol & 90.32 & 94.13 & 84.97 & 13.32 & 62.16 & 86.70 \\
Kimi K3 & 87.61 & 91.90 & 87.41 & 42.02 & 72.49 & 48.94 \\
MiniMax M3 & 83.42 & 88.21 & 70.46 & 5.76 & 51.55 & 15.67 \\
DeepSeek-V4.1-Flash & 87.43 & 92.11 & 84.30 & 12.16 & 63.19 & 13.48 \\
GLM-5.3-Flash & 88.77 & 92.64 & 86.53 & -- & 72.50 & 10.92 \\
Qwen3.8-Max-0902 & 90.99 & 94.96 & 89.37 & -- & 78.21 & 59.33 \\
Grok 4.6 & 88.72 & 92.78 & 88.68 & 18.52 & 45.01 & 10.50 \\
MiniMax M3.1 Flash & 86.04 & 90.96 & 76.43 & -- & 53.84 & -- \\
Gemini 4 Argon & 90.68 & 94.52 & 90.86 & 17.90 & 79.30 & 67.92 \\
\midrule
\grouprow{7}{\grppaddle}
PaddleOCR-VL-1.6 & \underline{91.78} & 94.74 & \underline{91.35} & 47.92 & \underline{80.00} & \underline{89.24} \\
\rowcolor{paddlebg}\textbf{PaddleOCR-VL-1.8} & \textbf{93.06} & \textbf{95.93} & \textbf{92.27} & \textbf{98.91} & \textbf{86.43} & \textbf{90.94} \\
 
    \bottomrule
  \end{tabular}\end{adjustbox}
\end{table}

\paragraph{Results.} \model ranks first on all five headline metrics in \cref{tab:core}. On \emph{tables}, it reaches 93.06 TEDS and 95.93 TEDS-S (PaddleOCR-VL-1.6: 91.78 / 94.74). On \emph{ancient books}, character accuracy is 92.27 and the reading-order NED is 0.0623, the lowest among all systems (best non-PaddleOCR system: OvisOCR3, 0.1279), as vertical right-to-left spreads remain hard for most models; rare-character accuracy inside ancient books improves from 75.57 to 77.88 (\cref{tab:ancient}). On \emph{text lines}, accuracy is 86.43 versus 80.00 for PaddleOCR-VL-1.6, with the largest gains on ancient text ($+18.82$), Japanese ($+11.05$) and pinyin ($+9.65$) (\cref{tab:textline,tab:textline-b}). On \emph{text detection}, Hmean is 90.94 (precision 95.25, recall 87.00), up from 89.24.

The largest change is on \emph{rare characters}: $1-\mathrm{CER}$ rises from 47.92 (PaddleOCR-VL-1.6) to 98.91, with an average of about one edit per image (1.01); the next-best system reaches 48.29. This set is in-house and measures exactly the low-frequency characters that the data pipeline of \cref{sec:data} targets; the decontamination step removes training candidates that are near-duplicates of evaluation references.

\begin{table}[!ht]
  \centering
  \caption{\textbf{CMLOCRBench}: $1-\mathrm{CER}$ on target-script grapheme clusters for eight ethnic-minority languages of China (higher is better); Avg is the macro average. Baseline scores are from the benchmark's internal leaderboard; \model is evaluated with the same protocol.}
  \label{tab:cmlocr}
  \small
  \setlength{\tabcolsep}{4.5pt}
  \begin{adjustbox}{max width=\linewidth}\begin{tabular}{@{}l ccccccccc@{}}
    \toprule
    Model & Avg$\uparrow$ & Tibetan & Mongolian & Uyghur & Kazakh & Yi & Korean & Zhuang & Bai \\
    \midrule
    \grouprow{10}{\grpgeneral}
GPT-6 Luna & 0.382 & 0.138 & 0.007 & 0.256 & 0.280 & 0.000 & 0.621 & 0.856 & 0.902 \\
MiniMax M3 & 0.468 & 0.206 & 0.001 & 0.446 & 0.423 & 0.001 & 0.730 & 0.953 & 0.988 \\
GLM-5.3-Flash & 0.537 & 0.275 & 0.091 & 0.626 & 0.555 & 0.024 & 0.774 & 0.959 & 0.992 \\
GPT-6 Sol & 0.565 & 0.330 & 0.068 & 0.686 & 0.605 & 0.000 & 0.890 & 0.959 & 0.981 \\
Qwen3.8-27B & 0.626 & 0.668 & 0.027 & 0.765 & 0.706 & 0.000 & 0.894 & 0.958 & 0.986 \\
DeepSeek-V4.1-Flash & 0.636 & 0.695 & 0.071 & 0.822 & 0.662 & 0.009 & 0.884 & 0.956 & 0.988 \\
Qwen3.8-Flash & 0.659 & 0.737 & 0.064 & 0.837 & 0.751 & 0.002 & 0.924 & 0.965 & \underline{0.993} \\
GPT-6 Astra & 0.675 & 0.616 & \underline{0.175} & 0.897 & 0.773 & 0.029 & 0.948 & \underline{0.972} & 0.991 \\
Qwen3.8-Max & 0.677 & 0.772 & 0.106 & 0.876 & 0.771 & 0.002 & 0.927 & 0.970 & 0.992 \\
Kimi K3 & 0.678 & 0.722 & 0.102 & 0.873 & 0.790 & 0.027 & 0.951 & 0.967 & 0.989 \\
Doubao-Seed-2.1-Turbo & 0.694 & 0.793 & 0.104 & 0.906 & \underline{0.823} & 0.010 & 0.955 & 0.971 & 0.992 \\
Doubao-Seed-2.1-Pro & 0.698 & 0.826 & 0.094 & 0.910 & 0.815 & 0.015 & \underline{0.958} & 0.971 & \textbf{0.995} \\
Gemini 4 Argon & 0.702 & \underline{0.856} & 0.118 & \underline{0.917} & \textbf{0.825} & \underline{0.047} & 0.933 & 0.965 & 0.959 \\
Claude Opus 5.5 & \underline{0.703} & 0.797 & 0.155 & \textbf{0.918} & 0.816 & 0.007 & \textbf{0.962} & \textbf{0.975} & 0.992 \\
\midrule
\grouprow{10}{\grppaddle}
PaddleOCR-VL-1.6 & 0.582 & 0.832 & 0.000 & 0.580 & 0.443 & 0.000 & 0.914 & 0.923 & 0.963 \\
\rowcolor{paddlebg}\textbf{PaddleOCR-VL-1.8} & \textbf{0.868} & \textbf{0.916} & \textbf{0.661} & 0.890 & 0.801 & \textbf{0.809} & 0.933 & 0.949 & 0.982 \\
 
    \bottomrule
  \end{tabular}\end{adjustbox}
\end{table}

\FloatBarrier
\paragraph{Ethnic-minority languages.} CMLOCRBench is our in-house full-page OCR benchmark for ethnic-minority languages, which we plan to open-source in the future, with 2{,}088 pages covering Zhuang, Uyghur, Yi (Liangshan Standard Yi), Bai, Korean, Mongolian, Kazakh and Tibetan, which span six scripts and three writing directions. It contains 1{,}872 real and 216 synthetic pages from books, textbooks, newspapers, exam papers, signboards and phone screenshots, each with a human-verified full-page transcription; 662 pages contain both a minority script and Chinese characters. To measure recognition of the target script, text is NFC-normalized, whitespace, Chinese characters and punctuation are removed, and the normalized edit distance (capped at 1) is computed over extended grapheme clusters of the target script; we report $1-\mathrm{CER}$ on the 2{,}061 pages whose reference contains at least 10 target grapheme clusters.

\model reaches a macro average of 0.868 (\cref{tab:cmlocr}), compared with 0.703 for the strongest baseline and 0.582 for PaddleOCR-VL-1.6. The gain comes mainly from Mongolian and Yi, where the strongest baselines reach only 0.175 and 0.047 while \model reaches 0.661 and 0.809, and from Tibetan (0.916). Beyond target-script CER, the eight-language macro averages of \model are a full-page $1-\mathrm{NED}$ of 0.856, a Chinese CER of 0.125, a missing-target-script rate of 2.7\%, an imitation rate (long output with target CER $\geq 0.8$) of 0.8\% and a degeneration rate of 0.6\%, with no failed runs. The corresponding numbers for PaddleOCR-VL-1.6 (PP-DocLayoutV3 layout, official 0.9B weights, otherwise identical settings) are 0.632, 0.196, 26.8\%, 4.1\% and 1.7\%. Its zero scores on Mongolian and Yi are not call failures: most pages produce output (193/229 and 281/284), but the target script is missing on all of them, being transcribed as Arabic/Persian letters (Mongolian) or as Latin letters mixed with Chinese and Hangul (Yi). On these two languages, \model gains mainly by producing the correct script at all, consistent with the minority-language synthesis described in \cref{sec:data}.

\FloatBarrier
\subsection{Qualitative Comparison}

Appendices~\ref{app:layout}--\ref{app:cases} give visual examples for the three parts of the system. \Cref{app:layout} compares PP-DocLayoutV3 and \layout on page rectification, layout detection and reading order; \cref{app:postproc} shows cross-page table merging, heading hierarchy recovery and paragraph continuation; \cref{app:cases} presents 44 side-by-side comparisons with other systems on text lines and word forms, handwriting, multilingual passages, Chinese ethnic-minority languages (Tibetan, Liangshan Standard Yi and Mongolian), historical layouts, code, formulas, forms and registers, and numerical tables. Two failure patterns of competing systems recur. The first is \emph{unfaithful transcription}: models silently correct deliberate misspellings, normalize code indentation or substitute visually similar characters, the same tendency that CHAOS-Bench measures. The second is \emph{degeneration}: on unfamiliar scripts or ornamental regions, models output a different script, an unrelated sentence, or the same token repeated thousands of times. On blank or ornamental regions, \model returns an empty output, which reflects the blank-negative and faithful-transcription synthesis of \cref{sec:data}. These cases illustrate typical behavior and are not a substitute for the quantitative results above.

\section{Inference Efficiency and Document-Level Post-Processing}
\label{sec:system}

\FloatBarrier
\subsection{Inference Bottlenecks and Optimizations}

In batch and high-concurrency settings, document parsing involves several heterogeneous stages: layout analysis, region cropping and preprocessing, region recognition by the vision-language model, and result assembly. In deployment, end-to-end throughput is limited by four system bottlenecks: (1)~layout analysis and region recognition run serially, a single page yields many small crops, and long-tail complex regions (long formulas, dense tables) can block subsequent pages; (2)~the vision encoder runs image by image with per-layer synchronization, leaving the GPU under-utilized; (3)~under high concurrency, request parsing, image preprocessing and decoding steps compete for compute; (4)~when several instances share a GPU, KV-cache reservation and memory fragmentation inflate peak GPU memory. \model addresses them with five optimizations, none of which changes the recognition results:

\begin{itemize}
  \item \textbf{Multi-stage asynchronous pipeline with fine-grained concurrency.} Input preparation, layout analysis (\layout), region recognition (\vlm) and result back-filling form an asynchronous pipeline whose stages are decoupled by bounded queues, so layout detection of later pages overlaps with recognition of regions already submitted. Because \layout outputs quadrilaterals, categories and reading order directly, transferring pixel-level masks and polygon post-processing are no longer needed, reducing per-page layout time by about 52\% relative to PP-DocLayoutV3 on the same A100 GPU. On the service side, several parsing instances receive page requests in parallel, crop regions by their layout boxes and route each region to the recognition prompt for its category. The pipeline forms batches dynamically by accumulated region count, page count and waiting time, allows several page batches to wait for recognition concurrently so that slow regions do not block others, dispatches sub-groups within a batch under pixel budgets, and overlaps image encoding with request sending. Results are finally back-filled in original page order and reading order to assemble Markdown and structured JSON.
  \item \textbf{Batched multi-image visual encoding.} A page is typically split into a dozen to several dozen small crops. In the vLLM~\cite{vllm} backend, crops arriving in the same scheduling step are concatenated along the patch sequence and encoded in a single forward pass of the vision encoder; the maximum sequence length is kept on the CPU side to remove per-layer synchronization.
  \item \textbf{Fused visual rotary position embedding.} Sine and cosine tables are precomputed once per vision forward pass and reused across layers; a fused kernel computes the rotary embedding of queries and keys in FP32 and writes it back in place, removing tensor concatenation, repeated trigonometric computation and redundant dtype conversions.
  \item \textbf{Multiple front ends, CUDA Graphs and prefill scheduling.} Two HTTP front-end processes share CPU-side request parsing and image preprocessing on top of a single inference engine; CUDA Graphs reduce kernel-launch overhead of decoding steps; and an interval prefill admission policy admits and batches the prefill of newly arrived regions every 8 scheduling steps while in-flight requests keep decoding, balancing visual batching efficiency against decoding throughput.
  \item \textbf{GPU memory co-optimization.} When parsing instances and the VLM backend share a GPU, we tighten the vLLM KV-cache budget and the per-step maximum batched-token budget, adjust the inference batch size of the layout model, and use an expandable virtual-memory allocator to eliminate fragmentation, which substantially lowers peak GPU memory without changing end-to-end throughput.
\end{itemize}

\FloatBarrier
\subsection{End-to-End Throughput}
\label{sec:speed}

\paragraph{Setup.} All measurements use a single NVIDIA A100 80\,GB GPU on OmniDocBench v1.6 (1{,}651 pages). Inputs are pre-rendered page images; timing covers image reading, request transfer, model inference, post-processing assembly and result output, and excludes PDF rendering, service start-up and warm-up. PaddleOCR-VL-1.8 uses vLLM 0.33.0; the other vLLM-based systems use the vLLM version recommended in their official repositories. Server-side prefix caching and multimodal preprocessing caching are disabled for all backends. Client concurrency is set to 16, 100 and 160. Models that support service-style invocation receive concurrent page-level requests; for models that provide only an official SDK or a two-stage script (GLM-OCR, MiniCPM-OCR 1.0, Xiaomi-OCR-0), the concurrency parameter is the number of region-recognition workers. Page throughput is the number of completed pages divided by total end-to-end time.

\begin{table}[!ht]
  \centering
  \caption{\textbf{End-to-end inference on OmniDocBench v1.6} (1{,}651 pages, single A100 80\,GB). Each cell gives total time (s) / throughput (pages/s). Concurrency is page-level unless marked \emph{region}.}
  \label{tab:speed}
  \footnotesize
  \setlength{\tabcolsep}{4pt}
  \begin{adjustbox}{max width=\linewidth}\begin{tabular}{@{}llc rrr@{}}
    \toprule
    Model & Backend & Conc. & \multicolumn{1}{c}{16} & \multicolumn{1}{c}{100} & \multicolumn{1}{c}{160} \\
    \midrule
        HunyuanOCR-1.5 (standard decoding) & vLLM & page & 2{,}291.8 / 0.72 & 2{,}010.5 / 0.82 & 2{,}011.4 / 0.82 \\
    HunyuanOCR-1.5 (DFlash) & vLLM (DFlash) & page & 2{,}230.6 / 0.74 & 2{,}314.3 / 0.71 & 2{,}071.9 / 0.80 \\
    TeleOCR & vLLM AsyncEngine & page & 1{,}934.0 / 0.85 & 1{,}870.2 / 0.88 & 2{,}046.4 / 0.81 \\
    OXR-1.0 & D-FINE + vLLM & page & 1{,}734.7 / 0.95 & 1{,}726.5 / 0.96 & 1{,}726.8 / 0.96 \\
    MinerU2.5-Pro-2605 (advanced) & mineru-kit + vLLM & page & 1{,}105.1 / 1.49 & 983.4 / 1.68 & 979.0 / 1.69 \\
    MinerU2.5-Pro-2605 (standard) & mineru-kit + vLLM & page & 967.8 / 1.71 & 925.9 / 1.78 & 932.5 / 1.77 \\
    MiniCPM-OCR 1.0 & official SDK + vLLM (DSpark) & region & 1{,}047.9 / 1.58 & 874.7 / 1.89 & 869.8 / 1.90 \\
    Xiaomi-OCR-0 & PP-DocLayoutV3 + vLLM & region & 1{,}312.2 / 1.26 & 765.7 / 2.16 & 718.6 / 2.30 \\
    DeepSeek-OCR 2 & vLLM & page & 1{,}114.2 / 1.48 & 692.1 / 2.38 & 658.7 / 2.51 \\
    OvisOCR3 & vLLM & page & 751.5 / \underline{2.20} & 572.0 / \underline{2.88} & 597.9 / 2.76 \\
    GLM-OCR & official SDK + vLLM (MTP) & region & 923.6 / 1.79 & 606.7 / 2.72 & 596.3 / \underline{2.77} \\
    \midrule
    \rowcolor{paddlebg}\textbf{PaddleOCR-VL-1.8} & Triton + vLLM & page & \textbf{512.7 / 3.22} & \textbf{427.0 / 3.87} & \textbf{380.3 / 4.34} \\
 
    \bottomrule
  \end{tabular}\end{adjustbox}
\end{table}

\paragraph{Results.} \Cref{tab:speed} shows that \model has the highest throughput at all three concurrency levels: 3.22, 3.87 and 4.34 pages/s at concurrency 16, 100 and 160. Relative to the next-best system the lead is $1.46\times$ at concurrency 16 (OvisOCR3, 2.20 pages/s), $1.34\times$ at concurrency 100 (OvisOCR3, 2.88 pages/s) and $1.57\times$ at concurrency 160, where the closest systems are GLM-OCR (2.77 pages/s, region-level concurrency) and OvisOCR3 (2.76 pages/s). Already at low concurrency the asynchronous pipeline hides layout latency behind recognition, and the gap widens further at concurrency 160. Several systems saturate or even slow down beyond concurrency 100 (e.g., OvisOCR3, TeleOCR), whereas \model keeps scaling. Taken together with \cref{sec:eval}, \model is ahead of every timed system on both accuracy and speed (\cref{fig:teaser}, bottom).

\FloatBarrier
\subsection{Document-Level Post-Processing}
\label{sec:postproc}

Layout analysis and region recognition in \model both operate on single pages. For long documents of dozens or hundreds of pages, page-level parsing lacks cross-page visual and semantic context, and naively concatenating page results produces structural errors: headings judged in isolation on each page do not form a consistent hierarchy, and bilingual headings or cover-page report titles are attached to the wrong parent; tables continued across pages are split into several tables with duplicated headers, and sparse tables, grid tables and plain-text tables suffer column misalignment; paragraphs broken across columns or pages are not joined, while naive position-based joining wrongly merges independent paragraphs, question stems with options, or sidebar footnotes; headers, footers and decorative images leak into the body; and the final output often has missing formula delimiters, misinterpreted currency symbols and broken option line breaks.

\model therefore adds a five-stage document-level post-processing framework. It takes the per-page parsing results and the original page images as input and reconstructs the whole document without modifying the single-page recognition model:
\begin{enumerate}
  \item \textbf{Multi-feature measurement and global heading hierarchy recovery.} Visual typesetting features of layout elements---glyph height, ink density, indentation and position relative to the text block---are extracted in parallel from grayscale and binarized page images and combined with numbering syntax and table-of-contents page anchors. Several lightweight tree models perform heading-candidate classification, depth classification, parent prediction, subtree-span estimation and relation-graph construction, and joint decoding recovers the global heading tree, including the attachment of bilingual headings and cover-page report titles.
  \item \textbf{Cross-page table merging and structure repair.} Table segments on adjacent pages are organized into a cross-page relation graph; a random-forest classifier decides continuation relations, after which continued tables are merged and duplicated headers removed. For irregular tables, sparse columns are completed and grid and plain-text tables are restructured, while references to images embedded in cells are preserved.
  \item \textbf{Cross-column and cross-page text-flow reconstruction.} A paragraph-gating model decides whether adjacent text blocks should be joined, taking into account enumeration items, quotation closure, code-block boundaries and multi-column layout constraints, so that broken paragraphs are rejoined without merging independent paragraphs, question options or sidebar footnotes into the body.
  \item \textbf{Graphic-component consolidation and noise filtering.} A graphic-component model and sidebar-figure rules group related figure--text sub-regions and remove decorative noise images. When text or seal recognition inside figures is enabled, valid text is kept while background noise is filtered, and stale image references are cleaned up.
  \item \textbf{Unified rendering and final format repair.} The whole-document Markdown and per-page structured JSON are generated from the final structure, followed by deterministic repairs of formula delimiters, protection of ordinary currency symbols, splitting of option line breaks and removal of redundant image noise. The structured output keeps block-level coordinates, grouping information and image paths, for compatibility with downstream DOCX export and service APIs.
\end{enumerate}
All benchmarks in \cref{sec:eval} are evaluated page by page, so their scores do not depend on the cross-page stages of this module. Examples of each cross-page stage are given in \cref{app:postproc}.

\paragraph{Results.} We evaluate the module on MPDocBench~\cite{mpdocbench}, a multi-page parsing benchmark whose documents average 7.46 pages and which scores text and table recognition together with truncated-text and table merging, figure extraction, reading order and heading hierarchy. All schemes in \cref{tab:postproc} start from the same page-level output of \model. Simply concatenating pages scores 79.02; the PaddleOCR-VL-1.6 post-processing raises this to 82.23, and the new module to 87.80, a gain of 8.78 points over concatenation and 5.57 points over the previous version. It also scores 2.58 points above MinerU-Popo~\cite{minerupopo}, a 4B post-processing model, while running about $24\times$ faster (51.28 versus 1{,}230.20\,ms per page), because it relies only on lightweight tree models and deterministic rules. The added cost is negligible next to page-level parsing itself.

\begin{table}[!ht]
  \centering
  \caption{\textbf{Multi-page post-processing on MPDocBench.} All schemes take the same page-level output of \model as input. Time is the post-processing cost per page, excluding page-level parsing.}
  \label{tab:postproc}
  \small
  \begin{tabular}{@{}l cc@{}}
    \toprule
    Post-processing & Score$\uparrow$ & ms/page$\downarrow$ \\
    \midrule
    None (page concatenation) & 79.02 & 0.136 \\
    PaddleOCR-VL-1.6 post-processing & 82.23 & 0.515 \\
    MinerU-Popo~\cite{minerupopo} & \underline{85.22} & 1{,}230.20 \\
    \midrule
    \rowcolor{paddlebg}\textbf{New post-processing (ours)} & \textbf{87.80} & 51.28 \\
    \bottomrule
  \end{tabular}
\end{table}

\section{Conclusion}
\label{sec:conclusion}

We presented \model, a compact two-stage document parser built to remove the failure sources its predecessor left behind. \layout replaces mask-derived polygons with quadrilaterals, adds a separately trained deformation head for page-level rectification, and orders elements by combining local successor relations with global precedence relations. A rebuilt data pipeline, with decontaminated mining, task-specific consensus labeling and label repair, targeted synthesis and block-level diagnostics, carries recognition into the long tail of rare characters, ethnic-minority scripts and complex tables. Around the two models, an asynchronous serving pipeline and a lightweight document-level post-processing module make the system fast and let it reconstruct structure across the pages of long documents. \model obtains the highest Overall scores among the compared systems on OmniDocBench v1.6, Real5-OmniDocBench, MDPBench and Wild-OmniDocBench, ranks first on all of our in-house capability tests, and is the fastest system we timed. For document parsing, a 0.9B recognizer paired with a strong layout model remains competitive with general-purpose models many times its size.

\section*{Acknowledgments}
We would like to thank Professor Zhineng Chen and his research team from the Institute of Trustworthy Embodied AI, Fudan University, for their contributions to the development of PP-DocLayoutV4 and its core reading-order module, D\textsuperscript{2}RO.

\bibliographystyle{unsrtnat}
\bibliography{references}

\begin{thebibliography}{41}
\providecommand{\natexlab}[1]{#1}
\providecommand{\url}[1]{\texttt{#1}}
\expandafter\ifx\csname urlstyle\endcsname\relax
  \providecommand{\doi}[1]{doi: #1}\else
  \providecommand{\doi}{doi: \begingroup \urlstyle{rm}\Url}\fi

\bibitem[Lewis et~al.(2020)Lewis, Perez, Piktus, Petroni, Karpukhin, Goyal,
  K{\"u}ttler, Lewis, Yih, Rockt{\"a}schel, Riedel, and Kiela]{rag}
Patrick Lewis, Ethan Perez, Aleksandra Piktus, Fabio Petroni, Vladimir
  Karpukhin, Naman Goyal, Heinrich K{\"u}ttler, Mike Lewis, Wen-tau Yih, Tim
  Rockt{\"a}schel, Sebastian Riedel, and Douwe Kiela.
\newblock Retrieval-augmented generation for knowledge-intensive {NLP} tasks.
\newblock In \emph{NeurIPS}, 2020.

\bibitem[Cui et~al.(2025{\natexlab{a}})Cui, Sun, Liang, Gao, Zhang, Liu, Wang,
  Zhou, Liu, Lin, Zhang, Zhang, Zheng, Zhang, Zhang, Liu, Yu, and
  Ma]{paddleocrvl}
Cheng Cui, Ting Sun, Suyin Liang, Tingquan Gao, Zelun Zhang, Jiaxuan Liu,
  Xueqing Wang, Changda Zhou, Hongen Liu, Manhui Lin, Yue Zhang, Yubo Zhang,
  Handong Zheng, Jing Zhang, Jun Zhang, Yi~Liu, Dianhai Yu, and Yanjun Ma.
\newblock {PaddleOCR-VL}: Boosting multilingual document parsing via a {0.9B}
  ultra-compact vision-language model.
\newblock \emph{arXiv preprint arXiv:2510.14528}, 2025{\natexlab{a}}.

\bibitem[Cui et~al.(2026{\natexlab{a}})Cui, Sun, Liang, Gao, Zhang, Liu, Wang,
  Zhou, Liu, Lin, Zhang, Zhang, Liu, Yu, and Ma]{paddleocrvl15}
Cheng Cui, Ting Sun, Suyin Liang, Tingquan Gao, Zelun Zhang, Jiaxuan Liu,
  Xueqing Wang, Changda Zhou, Hongen Liu, Manhui Lin, Yue Zhang, Yubo Zhang,
  Yi~Liu, Dianhai Yu, and Yanjun Ma.
\newblock {PaddleOCR-VL-1.5}: Towards a multi-task {0.9B} {VLM} for robust
  in-the-wild document parsing.
\newblock \emph{arXiv preprint arXiv:2601.21957}, 2026{\natexlab{a}}.

\bibitem[Cui et~al.(2026{\natexlab{b}})Cui, Gao, Wang, Zhou, Liu, Sun,
  et~al.]{rtdoclayout}
Cheng Cui, Tingquan Gao, Xueqing Wang, Changda Zhou, Hongen Liu, Ting Sun,
  et~al.
\newblock {RT-DocLayout}: Real-time end-to-end document layout analysis with
  reading order in the wild.
\newblock \emph{arXiv preprint arXiv:2606.23344}, 2026{\natexlab{b}}.

\bibitem[Zhou et~al.(2026{\natexlab{a}})Zhou, Gao, Wang, Gao, Cui, Tang, and
  Liu]{real5}
Changda Zhou, Ziyue Gao, Xueqing Wang, Tingquan Gao, Cheng Cui, Jun Tang, and
  Yi~Liu.
\newblock {Real5-OmniDocBench}: A full-scale physical reconstruction benchmark
  for robust document parsing in the wild.
\newblock \emph{arXiv preprint arXiv:2603.04205}, 2026{\natexlab{a}}.

\bibitem[Zhang et~al.(2026)Zhang, Liu, Liang, Zhang, Xiang, Liu, Sun, Lin,
  Zhang, Zhou, Gao, Cui, Liu, Yu, and Ma]{paddleocrvl16}
Zelun Zhang, Hongen Liu, Suyin Liang, Yubo Zhang, Yiqing Xiang, Jiaxuan Liu,
  Ting Sun, Manhui Lin, Yue Zhang, Changda Zhou, Tingquan Gao, Cheng Cui,
  Yi~Liu, Dianhai Yu, and Yanjun Ma.
\newblock {PaddleOCR-VL-1.6}: Expanding the frontier of document parsing with
  under-optimized region refinement and progressive post-training.
\newblock \emph{arXiv preprint arXiv:2606.03264}, 2026.

\bibitem[Wang et~al.(2026)Wang, He, Ouyang, Wu, Zhao, Chu, Qu, Jin, Zeng, Miao,
  Xu, et~al.]{mineru25pro}
Bin Wang, Tianyao He, Linke Ouyang, Fan Wu, Zhiyuan Zhao, Tao Chu, Yuan Qu,
  Zhenjiang Jin, Weijun Zeng, Ziyang Miao, Bo~Xu, et~al.
\newblock {MinerU2.5-Pro}: Pushing the limits of data-centric document parsing
  at scale.
\newblock \emph{arXiv preprint arXiv:2604.04771}, 2026.

\bibitem[Chen et~al.(2026)Chen, Du, Feng, Fu, Luan, Xu, Zhang, Li, Qu, and
  Tan]{xiaomiocr0}
Xin Chen, Anan Du, Feng Feng, Pei Fu, Jian Luan, Longwei Xu, Shaojie Zhang,
  Hang Li, Heng Qu, and Cheng Tan.
\newblock {Xiaomi-OCR-0} technical report.
\newblock \emph{arXiv preprint arXiv:2609.36136}, 2026.

\bibitem[Huang et~al.(2026)Huang, Huang, Ren, Wang, Li, Feng,
  et~al.]{infinityparser2}
Zuming Huang, Jun Huang, Kexuan Ren, Baode Wang, Weizhen Li, Jianming Feng,
  et~al.
\newblock {Infinity-Parser2} technical report.
\newblock \emph{arXiv preprint arXiv:2607.07836}, 2026.

\bibitem[Li et~al.(2026{\natexlab{a}})Li, Wan, Peng, Wang, Feng, Du,
  et~al.]{hunyuanocr15}
Gengluo Li, Xingyu Wan, Shangpin Peng, Weinong Wang, Hao Feng, Yongkun Du,
  et~al.
\newblock {HunyuanOCR-1.5}: Making lightweight {OCR} {VLMs} faster and better.
\newblock \emph{arXiv preprint arXiv:2607.04884}, 2026{\natexlab{a}}.

\bibitem[Xia et~al.(2026)Xia, Li, Chen, Huang, Wanyan, Shi, et~al.]{ovisocr3}
Yu~Xia, Yinglun Li, Yuhui Chen, Jinlong Huang, Yuyang Wanyan, Shengze Shi,
  et~al.
\newblock {OvisOCR3} technical report.
\newblock \emph{arXiv preprint arXiv:2610.33066}, 2026.

\bibitem[{GuangJian Team} et~al.(2026){GuangJian Team}, Huang, Zhang, Fu,
  Jiang, Qu, et~al.]{polyocr}
{GuangJian Team}, Kaili Huang, Yongshuo Zhang, Bingtao Fu, Changjiang Jiang,
  Chenfan Qu, et~al.
\newblock {PolyOCR-Venus}: Unified {OCR} foundation models for text-centric
  visual intelligence.
\newblock \emph{arXiv preprint arXiv:2609.37712}, 2026.

\bibitem[Cai et~al.(2026)Cai, Zou, Liu, Wang, Tang, Yang, Tong, Jiang, He, and
  Sun]{teleocr}
Peng Cai, Zhaofan Zou, Shifa Liu, Yikun Wang, Jiawei Tang, Kaicheng Yang, Meng
  Tong, MingKun Jiang, Zhongjiang He, and Hao Sun.
\newblock {TeleOCR}: Navigating document parsing across digital and
  camera-captured documents.
\newblock \emph{arXiv preprint arXiv:2608.12898}, 2026.

\bibitem[Liu et~al.(2026)Liu, Li, Zhang, Zhang, Liu, Song, et~al.]{monkeyocrv2}
Yuliang Liu, Zhang Li, Ziyang Zhang, Shuo Zhang, Qiang Liu, Jiajun Song, et~al.
\newblock {MonkeyOCRv2}: A visual-text foundation model for document {AI}.
\newblock \emph{arXiv preprint arXiv:2607.11562}, 2026.

\bibitem[Wei et~al.(2026{\natexlab{a}})Wei, Wu, Xie, Zhang, Du, Fu,
  et~al.]{unlimitedocr2}
Shu Wei, Jingjing Wu, Qunyi Xie, Lingshu Zhang, Xiangcheng Du, Yannian Fu,
  et~al.
\newblock {Unlimited OCR Works 2}.
\newblock \emph{arXiv preprint arXiv:2610.39308}, 2026{\natexlab{a}}.

\bibitem[Ouyang et~al.(2025)Ouyang, Qu, Zhou, Zhu, Zhang, Lin, Wang, Zhao,
  Jiang, Zhao, et~al.]{omnidocbench}
Linke Ouyang, Yuan Qu, Hongbin Zhou, Jiawei Zhu, Rui Zhang, Qunshu Lin, Bin
  Wang, Zhiyuan Zhao, Man Jiang, Xiaomeng Zhao, et~al.
\newblock {OmniDocBench}: Benchmarking diverse {PDF} document parsing with
  comprehensive annotations.
\newblock In \emph{CVPR}, 2025.

\bibitem[{OpenDataLab}(2026)]{omnidocbench16}
{OpenDataLab}.
\newblock {OmniDocBench} 1.6.
\newblock \url{https://github.com/opendatalab/OmniDocBench}, 2026.

\bibitem[Li et~al.(2026{\natexlab{b}})Li, Lyu, Zhang, Shen, Wu, Wan, Zeng, Hu,
  Ma, and Zhou]{wildomnidocbench}
Gengluo Li, Pengyuan Lyu, Chengquan Zhang, Huawen Shen, Liang Wu, Xingyu Wan,
  Gangyan Zeng, Han Hu, Can Ma, and Yu~Zhou.
\newblock Towards real-world document parsing via realistic scene synthesis and
  document-aware training.
\newblock \emph{arXiv preprint arXiv:2603.23885}, 2026{\natexlab{b}}.

\bibitem[Li et~al.(2026{\natexlab{c}})Li, Lin, Liu, Zhang, Zhang, Guo, Song,
  Zhang, Bai, and Liu]{mdpbench}
Zhang Li, Zhibo Lin, Qiang Liu, Ziyang Zhang, Shuo Zhang, Zidun Guo, Jiajun
  Song, Jiarui Zhang, Xiang Bai, and Yuliang Liu.
\newblock {MDPBench}: A benchmark for multilingual document parsing in
  real-world scenarios.
\newblock \emph{arXiv preprint arXiv:2603.28130}, 2026{\natexlab{c}}.

\bibitem[Li et~al.(2026{\natexlab{d}})Li, Ma, Chen, Zhang, Su, Zhang, Yu, Liu,
  Lv, Li, et~al.]{puredocbench}
Zhiheng Li, Zongyang Ma, Jiaxian Chen, Jianing Zhang, Zhaolong Su, Yutong
  Zhang, Zhiyin Yu, Ruiqi Liu, Xiaolei Lv, Bo~Li, et~al.
\newblock How far is document parsing from solved? {PureDocBench}: A
  source-traceable benchmark across clean, degraded, and real-world settings.
\newblock \emph{arXiv preprint arXiv:2605.07492}, 2026{\natexlab{d}}.

\bibitem[Dehghani et~al.(2023)Dehghani, Mustafa, Djolonga, Heek, Minderer,
  Caron, et~al.]{navit}
Mostafa Dehghani, Basil Mustafa, Josip Djolonga, Jonathan Heek, Matthias
  Minderer, Mathilde Caron, et~al.
\newblock Patch n' pack: {NaViT}, a vision transformer for any aspect ratio and
  resolution.
\newblock In \emph{NeurIPS}, 2023.

\bibitem[{Baidu ERNIE Team}(2025)]{ernie45}
{Baidu ERNIE Team}.
\newblock {ERNIE} 4.5 technical report.
\newblock
  \url{https://ernie.baidu.com/blog/publication/ERNIE_Technical_Report.pdf},
  2025.

\bibitem[Lysak et~al.(2023)Lysak, Nassar, Livathinos, Auer, and Staar]{otsl}
Maksym Lysak, Ahmed Nassar, Nikolaos Livathinos, Christoph Auer, and Peter
  Staar.
\newblock Optimized table tokenization for table structure recognition.
\newblock In \emph{ICDAR}, 2023.

\bibitem[Zhao et~al.(2024)Zhao, Lv, Xu, Wei, Wang, Dang, Liu, and Chen]{rtdetr}
Yian Zhao, Wenyu Lv, Shangliang Xu, Jinman Wei, Guanzhong Wang, Qingqing Dang,
  Yi~Liu, and Jie Chen.
\newblock {DETRs} beat {YOLOs} on real-time object detection.
\newblock In \emph{CVPR}, 2024.

\bibitem[Llerena et~al.(2024)Llerena, Zeni, Kristen, and Jung]{probiou}
Jeffri~M. Llerena, Luis~Felipe Zeni, Lucas~N. Kristen, and Claudio Jung.
\newblock Gaussian bounding boxes and probabilistic intersection-over-union for
  object detection.
\newblock \emph{IEEE Transactions on Image Processing}, 33:\penalty0 671--681,
  2024.

\bibitem[Kahn(1962)]{kahn1962}
A.~B. Kahn.
\newblock Topological sorting of large networks.
\newblock \emph{Communications of the ACM}, 5\penalty0 (11):\penalty0 558--562,
  1962.

\bibitem[Zhang et~al.(2021)Zhang, Wang, Dayoub, and
  S{\"u}nderhauf]{varifocalnet}
Haoyang Zhang, Ying Wang, Feras Dayoub, and Niko S{\"u}nderhauf.
\newblock {VarifocalNet}: An {IoU}-aware dense object detector.
\newblock In \emph{CVPR}, 2021.

\bibitem[Zhang et~al.(2023)Zhang, Li, Liu, Zhang, Su, Zhu, Ni, and Shum]{dino}
Hao Zhang, Feng Li, Shilong Liu, Lei Zhang, Hang Su, Jun Zhu, Lionel~M. Ni, and
  Heung-Yeung Shum.
\newblock {DINO}: {DETR} with improved denoising anchor boxes for end-to-end
  object detection.
\newblock In \emph{ICLR}, 2023.

\bibitem[Sun et~al.(2025)Sun, Cui, Du, and Liu]{ppdoclayout}
Ting Sun, Cheng Cui, Yuning Du, and Yi~Liu.
\newblock {PP-DocLayout}: A unified document layout detection model to
  accelerate large-scale data construction.
\newblock \emph{arXiv preprint arXiv:2503.17213}, 2025.

\bibitem[Cui et~al.(2025{\natexlab{b}})Cui, Sun, Lin, Gao, Zhang, Liu, Wang,
  Zhang, Zhou, Liu, et~al.]{paddleocr3}
Cheng Cui, Ting Sun, Manhui Lin, Tingquan Gao, Yubo Zhang, Jiaxuan Liu, Xueqing
  Wang, Zelun Zhang, Changda Zhou, Hongen Liu, et~al.
\newblock {PaddleOCR} 3.0 technical report.
\newblock \emph{arXiv preprint arXiv:2507.05595}, 2025{\natexlab{b}}.

\bibitem[{OpenBMB}(2026)]{minicpmocr}
{OpenBMB}.
\newblock {MiniCPM-OCR} 1.0.
\newblock \url{https://huggingface.co/openbmb/MiniCPM-OCR-1.0}, 2026.

\bibitem[Zhong et~al.(2020)Zhong, ShafieiBavani, and Jimeno~Yepes]{pubtabnet}
Xu~Zhong, Elaheh ShafieiBavani, and Antonio Jimeno~Yepes.
\newblock Image-based table recognition: Data, model, and evaluation.
\newblock In \emph{ECCV}, 2020.

\bibitem[{SoMark}(2026)]{oxr}
{SoMark}.
\newblock {OXR-1.0}.
\newblock \url{https://huggingface.co/SoMarkAI/OXR-1.0}, 2026.

\bibitem[Wei et~al.(2025)Wei, Sun, and Li]{deepseekocr}
Haoran Wei, Yaofeng Sun, and Yukun Li.
\newblock {DeepSeek-OCR}: Contexts optical compression.
\newblock \emph{arXiv preprint arXiv:2510.18234}, 2025.

\bibitem[Wei et~al.(2026{\natexlab{b}})Wei, Sun, and Li]{deepseekocr2}
Haoran Wei, Yaofeng Sun, and Yukun Li.
\newblock {DeepSeek-OCR} 2: Visual causal flow.
\newblock \emph{arXiv preprint arXiv:2601.20552}, 2026{\natexlab{b}}.

\bibitem[Duan et~al.(2026)Duan, Xue, Wang, Su, Liu, Yang, Gan, Wang, Wang, Yan,
  et~al.]{glmocr}
Shuaiqi Duan, Yadong Xue, Weihan Wang, Zhe Su, Huan Liu, Sheng Yang, Guobing
  Gan, Guo Wang, Zihan Wang, Shengdong Yan, et~al.
\newblock {GLM-OCR} technical report.
\newblock \emph{arXiv preprint arXiv:2603.10910}, 2026.

\bibitem[{Hunyuan Vision Team} et~al.(2025){Hunyuan Vision Team}, Lyu, Wan, Li,
  et~al.]{hunyuanocr}
{Hunyuan Vision Team}, Pengyuan Lyu, Xingyu Wan, Gengluo Li, et~al.
\newblock {HunyuanOCR} technical report.
\newblock \emph{arXiv preprint arXiv:2511.19575}, 2025.

\bibitem[Wang et~al.(2025)Wang, Wu, Ouyang, Gu, Zhang, Xia, Shi, Zhang, and
  He]{cdm}
Bin Wang, Fan Wu, Linke Ouyang, Zhuangcheng Gu, Rui Zhang, Renqiu Xia, Botian
  Shi, Bo~Zhang, and Conghui He.
\newblock Image over text: Transforming formula recognition evaluation with
  character detection matching.
\newblock In \emph{CVPR}, 2025.

\bibitem[Kwon et~al.(2023)Kwon, Li, Zhuang, Sheng, Zheng, Yu, Gonzalez, Zhang,
  and Stoica]{vllm}
Woosuk Kwon, Zhuohan Li, Siyuan Zhuang, Ying Sheng, Lianmin Zheng, Cody~Hao Yu,
  Joseph~E. Gonzalez, Hao Zhang, and Ion Stoica.
\newblock Efficient memory management for large language model serving with
  {PagedAttention}.
\newblock In \emph{SOSP}, 2023.

\bibitem[Zhou et~al.(2026{\natexlab{b}})Zhou, Xing, Chen, Xu, Zheng, Gao, Yang,
  Bai, et~al.]{mpdocbench}
Bangbang Zhou, Hangdi Xing, Yifan Chen, Jianjun Xu, Qi~Zheng, Feiyu Gao, Zhibo
  Yang, Shuai Bai, et~al.
\newblock {MPDocBench-Parse}: Benchmarking practical multi-page document
  parsing.
\newblock \emph{arXiv preprint arXiv:2605.22100}, 2026{\natexlab{b}}.

\bibitem[Xu et~al.(2026)Xu, Miao, Zhou, Lin, Tang, Zhao, Wu, Tan,
  et~al.]{minerupopo}
Bangrui Xu, Ziyang Miao, Xuanhe Zhou, Yiming Lin, Zirui Tang, Xiaomeng Zhao,
  Fan Wu, Cheng Tan, et~al.
\newblock {MinerU-Popo}: Universal post-processing model for structured
  document parsing.
\newblock \emph{arXiv preprint arXiv:2605.24973}, 2026.

\end{thebibliography}

\clearpage
\appendix
\crefalias{section}{appendix}
\addtocontents{toc}{\protect\setcounter{tocdepth}{1}}%
\titleformat{\section}{\large\bfseries\headingfont}{Appendix~\thesection.}{0.5em}{#1}[]
\addtocontents{toc}{\protect\renewcommand{\protect\cftsecpresnum}{Appendix~}\protect\setlength{\protect\cftsecnumwidth}{6.4em}}
\section{Model Identifiers}
\label{app:ids}

\begin{table}[h]
  \centering
  \caption{\textbf{Evaluated models and their official identifiers} (model ID, repository or release name).}
  \label{tab:model-ids}
  \footnotesize\renewcommand{\arraystretch}{0.82}
  \begin{adjustbox}{max width=\linewidth}\begin{tabular}{@{}ll@{}}
    \toprule
    Name in this report & Official identifier \\
    \midrule
    Claude Opus 5 & \texttt{claude-opus-5} \\
Claude Opus 5.5 & \texttt{claude-opus-5-5} \\
DeepSeek-OCR & \texttt{deepseek-ai/DeepSeek-OCR} \\
DeepSeek-OCR 2 & \texttt{deepseek-ai/DeepSeek-OCR-2} \\
DeepSeek-V4.1-Flash & \texttt{deepseek-ai/DeepSeek-V4.1-Flash} \\
Doubao-Seed-2.1-Pro & \texttt{doubao-seed-2-1-pro-260628} \\
Doubao-Seed-2.1-Turbo & \texttt{doubao-seed-2-1-turbo-260628} \\
Gemini 4 Argon & \texttt{gemini-4-argon} \\
GLM-5.3-Flash & \texttt{zai-org/GLM-5.3-Flash} \\
GLM-OCR & \texttt{zai-org/GLM-OCR} \\
GPT-6 Astra & \texttt{gpt-6-astra} \\
GPT-6 Luna & \texttt{gpt-6-luna} \\
GPT-6 Sol & \texttt{gpt-6-sol} \\
GPT-6.1 Sol & \texttt{gpt-6.1-sol} \\
Grok 4.6 & \texttt{grok-4.6} \\
HunyuanOCR & \texttt{tencent/HunyuanOCR} \\
HunyuanOCR-1.5 & \texttt{tencent/HunyuanOCR} \\
Kimi K3 & \texttt{kimi-k3} \\
MinerU-Popo & \texttt{MinerU-Popo} \\
MinerU2.5-Pro-2605 & \texttt{opendatalab/MinerU2.5-Pro-2605-1.2B} \\
MiniCPM-OCR 1.0 & \texttt{openbmb/MiniCPM-OCR-1.0} \\
MiniMax M3 & \texttt{MiniMax-M3} \\
MiniMax M3.1 Flash & \texttt{MiniMax-M3.1-Flash} \\
OvisOCR3 & \texttt{ATH-MaaS/OvisOCR3} \\
OXR-1.0 & \texttt{SoMarkAI/OXR-1.0} \\
PaddleOCR-VL-1.5 & \texttt{PaddlePaddle/PaddleOCR-VL-1.5} \\
PaddleOCR-VL-1.6 & \texttt{PaddlePaddle/PaddleOCR-VL-1.6} \\
PaddleOCR-VL-1.8 & \texttt{PaddlePaddle/PaddleOCR-VL-1.8} \\
Qwen3.8-27B & \texttt{Qwen/Qwen3.8-27B} \\
Qwen3.8-Flash & \texttt{qwen3.8-flash} \\
Qwen3.8-Max & \texttt{qwen3.8-max} \\
Qwen3.8-Max-0902 & \texttt{qwen3.8-max-0902} \\
TeleOCR & \texttt{XingChen-AGI/TeleOCR} \\
Xiaomi-OCR-0 & \texttt{xiaomi-research/Xiaomi-OCR-0} \\
 
    \bottomrule
  \end{tabular}\end{adjustbox}
\end{table}

\section{Real5-OmniDocBench: Per-Subset Results}
\label{app:real5}

\Cref{tab:real5-skew,tab:real5-warping,tab:real5-scanning,tab:real5-illumination,tab:real5-screen} report all metrics for each Real5 subset. PaddleOCR-VL-1.5/1.6 rows are from the official leaderboard, which does not report Table TEDS-S or Table Edit (``--'').

\newcommand{\realfivehead}{%
    \toprule
    & & & Formula & \multicolumn{3}{c}{Table} & \\
    \cmidrule(lr){4-4}\cmidrule(lr){5-7}
    Model & Overall$\uparrow$ & Text Edit$\downarrow$ & CDM$\uparrow$ & TEDS$\uparrow$ & TEDS-S$\uparrow$ & Edit$\downarrow$ & Read.\ Order Edit$\downarrow$ \\
    \midrule}
\newcommand{\realfivetable}[3]{%
\begin{table}[H]
  \centering
  \caption{\textbf{Real5-OmniDocBench, #1 subset.}}
  \label{#3}
  \footnotesize\renewcommand{\arraystretch}{0.82}
  \setlength{\tabcolsep}{4.5pt}
  \begin{adjustbox}{max width=\linewidth}\begin{tabular}{@{}l ccccccc@{}}
    \realfivehead
    \input{tables/#2.tex} 
    \bottomrule
  \end{tabular}\end{adjustbox}
\end{table}}

\realfivetable{skew}{real5_skew}{tab:real5-skew}
\realfivetable{warping}{real5_warping}{tab:real5-warping}
\realfivetable{scanning}{real5_scanning}{tab:real5-scanning}
\realfivetable{illumination}{real5_illumination}{tab:real5-illumination}
\realfivetable{screen-photography}{real5_screen}{tab:real5-screen}

\clearpage
\section{MDPBench: Per-Language Results}
\label{app:mdpbench}

\begin{table}[H]
  \centering
  \caption{\textbf{MDPBench per-language Overall: non-Latin scripts.}}
  \label{tab:mdpbench-lang}
  \footnotesize\renewcommand{\arraystretch}{0.82}
  \begin{adjustbox}{max width=\linewidth}\begin{tabular}{@{}l *{8}{c}@{}}
    \toprule
    Model & ZH & ZH-CHT & JP & KO & AR & HI & TH & RU \\
    \midrule
    \grouprow{9}{\grpspec}
MiniCPM-OCR 1.0 & 87.52 & 77.87 & 72.51 & 71.39 & 67.55 & 73.56 & 71.39 & 62.86 \\
OvisOCR3 & \underline{92.64} & 81.52 & 79.42 & \textbf{94.04} & \underline{93.15} & 89.34 & \underline{86.37} & 89.37 \\
Xiaomi-OCR-0 & 86.16 & 79.25 & 69.14 & 50.27 & 59.28 & 71.88 & 48.45 & 63.47 \\
OXR-1.0 & 78.70 & 68.83 & 55.61 & 48.00 & 5.62 & 53.86 & 9.24 & 52.23 \\
TeleOCR & 80.00 & 65.74 & 61.29 & 60.72 & 1.23 & 5.78 & 11.35 & 42.10 \\
DeepSeek-OCR & 58.85 & 58.17 & 48.44 & 58.07 & 59.23 & 52.14 & 46.73 & 41.71 \\
GLM-OCR & 81.70 & 77.98 & 67.76 & 64.10 & 19.79 & 41.27 & 26.84 & 67.48 \\
HunyuanOCR-1.5 & 67.00 & 69.88 & 55.66 & 76.77 & 57.54 & 66.66 & 71.88 & 64.40 \\
HunyuanOCR & 68.81 & 64.00 & 55.84 & 75.88 & 68.47 & 73.53 & 61.42 & 61.44 \\
DeepSeek-OCR 2 & 61.04 & 53.55 & 46.69 & 31.14 & 60.80 & 57.76 & 45.72 & 38.90 \\
MinerU2.5-Pro-2605 & 84.92 & 74.68 & 63.60 & 65.91 & 58.54 & 74.41 & 62.92 & 64.53 \\
\midrule
\grouprow{9}{\grpgeneral}
Claude Opus 5 & 83.56 & 80.02 & 75.88 & 86.11 & 78.68 & 87.39 & 72.85 & 87.65 \\
Claude Opus 5.5 & 86.95 & 84.89 & 81.41 & 89.89 & 84.73 & 92.64 & 84.99 & 89.05 \\
GPT-6 Astra & 83.08 & 82.65 & 81.09 & 86.47 & 92.48 & 91.34 & 82.75 & 85.51 \\
GPT-6.1 Sol & 81.50 & 81.30 & 79.82 & 86.07 & 90.32 & 89.66 & 79.29 & 84.13 \\
Kimi K3 & 79.84 & 80.08 & 70.85 & 80.44 & 76.81 & 74.84 & 72.10 & 70.95 \\
MiniMax M3 & 66.54 & 68.56 & 64.36 & 47.70 & 47.40 & 64.05 & 60.11 & 60.90 \\
DeepSeek-V4.1-Flash & 66.90 & 71.56 & 59.56 & 63.60 & 62.01 & 64.10 & 61.24 & 60.90 \\
GLM-5.3-Flash & 33.56 & 39.70 & 30.78 & 23.22 & 4.34 & 5.75 & 1.86 & 27.29 \\
Qwen3.8-Max-0902 & 86.29 & 83.66 & 74.23 & 82.25 & 82.59 & 87.53 & 79.76 & 80.82 \\
Grok 4.6 & 77.81 & 82.93 & 75.38 & 78.73 & 81.07 & 77.13 & 78.58 & 76.54 \\
MiniMax M3.1 Flash & 73.16 & 70.82 & 65.93 & 67.31 & 54.32 & 72.93 & 62.36 & 72.46 \\
Gemini 4 Argon & 89.27 & \underline{85.21} & \underline{82.01} & 88.17 & 92.41 & \underline{93.20} & 84.43 & \textbf{90.84} \\
\midrule
\grouprow{9}{\grppaddle}
PaddleOCR-VL-1.6 & 87.59 & 79.14 & 73.21 & 89.19 & 76.26 & 70.82 & 69.94 & 77.06 \\
\rowcolor{paddlebg}\textbf{PaddleOCR-VL-1.8} & \textbf{95.03} & \textbf{86.44} & \textbf{86.33} & \underline{93.95} & \textbf{94.20} & \textbf{94.32} & \textbf{88.72} & \underline{90.06} \\
 
    \bottomrule
  \end{tabular}\end{adjustbox}
\end{table}

\begin{table}[H]
  \centering
  \caption{\textbf{MDPBench per-language Overall: Latin scripts.}}
  \label{tab:mdpbench-lang-latin}
  \footnotesize\renewcommand{\arraystretch}{0.82}
  \begin{adjustbox}{max width=\linewidth}\begin{tabular}{@{}l *{9}{c}@{}}
    \toprule
    Model & EN & VI & ID & DE & FR & ES & IT & PT & NL \\
    \midrule
    \grouprow{10}{\grpspec}
MiniCPM-OCR 1.0 & 87.68 & 76.25 & 84.62 & 87.55 & 79.45 & 76.86 & 86.98 & 79.06 & 83.90 \\
OvisOCR3 & 92.12 & 90.54 & 88.63 & 90.17 & 78.82 & \textbf{85.81} & \textbf{94.43} & 91.72 & \underline{91.09} \\
Xiaomi-OCR-0 & 86.31 & 69.60 & 83.72 & 83.78 & 75.13 & 76.79 & 83.52 & 79.76 & 84.14 \\
OXR-1.0 & 83.07 & 56.12 & 77.68 & 73.42 & 62.21 & 64.90 & 81.09 & 76.53 & 70.33 \\
TeleOCR & 82.86 & 57.57 & 78.33 & 79.56 & 70.68 & 67.03 & 81.26 & 75.33 & 67.62 \\
DeepSeek-OCR & 56.22 & 62.45 & 58.96 & 54.69 & 44.30 & 45.24 & 68.26 & 58.26 & 55.14 \\
GLM-OCR & 84.47 & 71.20 & 80.45 & 82.30 & 76.68 & 78.45 & 84.24 & 78.03 & 82.28 \\
HunyuanOCR-1.5 & 70.91 & 80.25 & 72.47 & 71.72 & 67.01 & 65.39 & 81.52 & 81.31 & 70.67 \\
HunyuanOCR & 72.05 & 82.09 & 70.02 & 75.54 & 66.67 & 63.76 & 83.31 & 85.43 & 63.96 \\
DeepSeek-OCR 2 & 69.31 & 56.62 & 62.03 & 54.53 & 45.61 & 46.56 & 70.31 & 59.66 & 55.00 \\
MinerU2.5-Pro-2605 & 85.36 & 72.69 & 81.62 & 81.71 & 69.97 & 68.78 & 82.40 & 76.26 & 75.21 \\
\midrule
\grouprow{10}{\grpgeneral}
Claude Opus 5 & 92.65 & 90.55 & 91.28 & \underline{91.95} & 79.52 & 82.43 & 90.98 & 92.77 & 85.71 \\
Claude Opus 5.5 & 92.73 & \underline{91.05} & \underline{91.92} & 91.69 & \underline{82.24} & 85.61 & \underline{93.66} & \textbf{94.20} & 87.87 \\
GPT-6 Astra & 91.83 & 89.42 & 91.74 & 89.10 & 79.11 & 80.22 & 92.99 & 91.95 & 86.15 \\
GPT-6.1 Sol & 91.81 & 89.94 & \textbf{92.27} & 88.27 & 78.29 & 77.42 & 93.11 & 92.18 & 85.68 \\
Kimi K3 & 81.93 & 81.10 & 80.01 & 84.11 & 75.15 & 82.86 & 88.12 & 85.99 & 80.94 \\
MiniMax M3 & 80.60 & 81.43 & 70.81 & 74.22 & 64.02 & 74.11 & 82.46 & 85.95 & 75.45 \\
DeepSeek-V4.1-Flash & 73.52 & 84.15 & 72.42 & 69.86 & 61.93 & 66.78 & 74.50 & 82.14 & 69.03 \\
GLM-5.3-Flash & 50.85 & 53.26 & 51.17 & 32.01 & 43.97 & 50.86 & 58.89 & 60.99 & 51.05 \\
Qwen3.8-Max-0902 & \underline{93.15} & \textbf{91.15} & 88.81 & 89.69 & 75.78 & 85.08 & 93.00 & 92.57 & 85.91 \\
Grok 4.6 & 79.58 & 88.87 & 84.49 & 88.40 & 73.26 & 83.74 & 90.14 & 90.71 & 82.02 \\
MiniMax M3.1 Flash & 87.43 & 86.47 & 73.89 & 78.33 & 67.94 & 75.91 & 87.33 & 88.78 & 78.48 \\
Gemini 4 Argon & 83.71 & 84.62 & 85.04 & 90.75 & 81.49 & 74.87 & 78.60 & 84.34 & 87.34 \\
\midrule
\grouprow{10}{\grppaddle}
PaddleOCR-VL-1.6 & 85.67 & 82.35 & 83.83 & 86.50 & 79.46 & 76.85 & 86.99 & 82.61 & 82.46 \\
\rowcolor{paddlebg}\textbf{PaddleOCR-VL-1.8} & \textbf{95.18} & 88.15 & 90.93 & \textbf{93.55} & \textbf{86.03} & \underline{85.67} & 93.29 & \underline{92.92} & \textbf{92.60} \\
 
    \bottomrule
  \end{tabular}\end{adjustbox}
\end{table}

\clearpage
\section{In-House Benchmarks: Detailed Results}
\label{app:core}

\begin{table}[H]
  \centering
  \begin{minipage}[t]{0.48\linewidth}
  \centering
  \caption{\textbf{Hard table recognition} (1{,}258 images).}
  \label{tab:inhouse-table}
  \footnotesize\renewcommand{\arraystretch}{0.82}
  \begin{adjustbox}{max width=\linewidth}\begin{tabular}{@{}lcc@{}}
    \toprule
    Model & TEDS$\uparrow$ & TEDS-S$\uparrow$ \\
    \midrule
    \grouprow{3}{\grpspec}
DeepSeek-OCR 2 & 73.56 & 78.86 \\
DeepSeek-OCR & 73.96 & 79.36 \\
HunyuanOCR-1.5 & 81.53 & 87.05 \\
HunyuanOCR & 82.41 & 87.85 \\
OvisOCR3 & 87.08 & 90.74 \\
TeleOCR & 87.61 & 92.54 \\
OXR-1.0 & 87.95 & 92.48 \\
GLM-OCR & 88.18 & 92.76 \\
MinerU2.5-Pro-2605 & 90.17 & 94.32 \\
Xiaomi-OCR-0 & 90.68 & 94.44 \\
MiniCPM-OCR 1.0 & 91.43 & \underline{95.04} \\
\midrule
\grouprow{3}{\grpgeneral}
MiniMax M3 & 83.42 & 88.21 \\
MiniMax M3.1 Flash & 86.04 & 90.96 \\
DeepSeek-V4.1-Flash & 87.43 & 92.11 \\
Kimi K3 & 87.61 & 91.90 \\
Grok 4.6 & 88.72 & 92.78 \\
GLM-5.3-Flash & 88.77 & 92.64 \\
Claude Opus 5 & 88.92 & 93.28 \\
GPT-6.1 Sol & 90.32 & 94.13 \\
Claude Opus 5.5 & 90.33 & 94.11 \\
GPT-6 Astra & 90.44 & 94.18 \\
Gemini 4 Argon & 90.68 & 94.52 \\
Qwen3.8-Max-0902 & 90.99 & 94.96 \\
\midrule
\grouprow{3}{\grppaddle}
PaddleOCR-VL-1.6 & \underline{91.78} & 94.74 \\
\rowcolor{paddlebg}\textbf{PaddleOCR-VL-1.8} & \textbf{93.06} & \textbf{95.93} \\
 
    \bottomrule
  \end{tabular}\end{adjustbox}
  \end{minipage}\hfill
  \begin{minipage}[t]{0.48\linewidth}
  \centering
  \caption{\textbf{Rare Chinese characters} (16{,}502 rendered images). Edit: edits per image.}
  \label{tab:rare}
  \footnotesize\renewcommand{\arraystretch}{0.82}
  \setlength{\tabcolsep}{4pt}
  \begin{adjustbox}{max width=\linewidth}\begin{tabular}{@{}lccc@{}}
    \toprule
    Model & $1-$CER$\uparrow$ & Char Acc$\uparrow$ & Edit$\downarrow$ \\
    \midrule
    \grouprow{4}{\grpspec}
DeepSeek-OCR 2 & 0.36 & 9.61 & 1022.88 \\
DeepSeek-OCR & 0.66 & 13.04 & 886.18 \\
OXR-1.0 & 1.79 & 19.09 & 570.74 \\
TeleOCR & 2.91 & 15.61 & 156.13 \\
MiniCPM-OCR 1.0 & 10.53 & 17.50 & 87.77 \\
MinerU2.5-Pro-2605 & 13.15 & 20.33 & 85.49 \\
OvisOCR3 & 18.84 & 22.90 & 75.68 \\
HunyuanOCR-1.5 & 19.05 & 23.26 & 75.55 \\
HunyuanOCR & 19.31 & 25.71 & 93.81 \\
Xiaomi-OCR-0 & 21.11 & 23.80 & 73.37 \\
GLM-OCR & \underline{48.29} & 37.40 & \underline{50.99} \\
\midrule
\grouprow{4}{\grpgeneral}
MiniMax M3 & 5.76 & 14.51 & 152.28 \\
DeepSeek-V4.1-Flash & 12.16 & 18.50 & 83.55 \\
GPT-6.1 Sol & 13.32 & 18.67 & 80.71 \\
GPT-6 Astra & 14.47 & 19.90 & 79.50 \\
Claude Opus 5.5 & 16.58 & 22.49 & 93.80 \\
Gemini 4 Argon & 17.90 & 22.35 & 77.08 \\
Grok 4.6 & 18.52 & 21.97 & 80.50 \\
Claude Opus 5 & 20.58 & 23.09 & 77.11 \\
Kimi K3 & 42.02 & 37.89 & 66.48 \\
\midrule
\grouprow{4}{\grppaddle}
PaddleOCR-VL-1.6 & 47.92 & \underline{38.14} & 54.93 \\
\rowcolor{paddlebg}\textbf{PaddleOCR-VL-1.8} & \textbf{98.91} & \textbf{97.65} & \textbf{1.01} \\
 
    \bottomrule
  \end{tabular}\end{adjustbox}
  \end{minipage}
  \tabnote{GLM-5.3-Flash, Qwen3.8-Max-0902 and MiniMax M3.1 Flash have no run on the rare-character set.}
\end{table}

\begin{table}[H]
  \centering
  \caption{\textbf{Ancient Chinese books} (713 pages, full-page transcription).}
  \label{tab:ancient}
  \footnotesize\renewcommand{\arraystretch}{0.82}
  \begin{adjustbox}{max width=\linewidth}\begin{tabular}{@{}lcccc@{}}
    \toprule
    Model & Char Acc$\uparrow$ & Mean Edit$\downarrow$ & Read.\ Order NED$\downarrow$ & Rare-Char Acc$\uparrow$ \\
    \midrule
    \grouprow{5}{\grpspec}
Xiaomi-OCR-0 & 20.52 & 0.7948 & 0.8836 & 82.02 \\
DeepSeek-OCR 2 & 25.73 & 0.7427 & 0.6096 & 28.26 \\
TeleOCR & 26.77 & 0.7323 & 0.8621 & 58.19 \\
DeepSeek-OCR & 32.90 & 0.6710 & 0.4439 & 38.92 \\
OXR-1.0 & 65.25 & 0.3475 & 0.5354 & 53.38 \\
MinerU2.5-Pro-2605 & 80.30 & 0.1970 & 0.2891 & 55.88 \\
MiniCPM-OCR 1.0 & 81.26 & 0.1874 & 0.2159 & 45.15 \\
GLM-OCR & 85.10 & 0.1490 & 0.1665 & 62.69 \\
OvisOCR3 & 87.56 & 0.1244 & 0.1279 & 68.45 \\
HunyuanOCR & 91.08 & 0.0892 & 0.3157 & \textbf{87.41} \\
HunyuanOCR-1.5 & 91.20 & 0.0880 & 0.3285 & \underline{85.37} \\
\midrule
\grouprow{5}{\grpgeneral}
MiniMax M3 & 70.46 & 0.2954 & 0.3701 & 41.39 \\
MiniMax M3.1 Flash & 76.43 & 0.2357 & 0.5159 & 50.12 \\
Claude Opus 5 & 79.52 & 0.2048 & 0.2529 & 61.01 \\
DeepSeek-V4.1-Flash & 84.30 & 0.1570 & 0.2560 & 60.44 \\
GPT-6.1 Sol & 84.97 & 0.1503 & 0.5408 & 61.96 \\
GLM-5.3-Flash & 86.53 & 0.1347 & 0.3945 & 68.85 \\
GPT-6 Astra & 87.17 & 0.1283 & 0.5212 & 64.42 \\
Kimi K3 & 87.41 & 0.1259 & 0.1649 & 69.28 \\
Grok 4.6 & 88.68 & 0.1132 & 0.3102 & 65.23 \\
Qwen3.8-Max-0902 & 89.37 & 0.1063 & 0.3037 & 71.25 \\
Claude Opus 5.5 & 89.65 & 0.1035 & 0.4304 & 71.86 \\
Gemini 4 Argon & 90.86 & 0.0914 & 0.1675 & 68.35 \\
\midrule
\grouprow{5}{\grppaddle}
PaddleOCR-VL-1.6 & \underline{91.35} & \underline{0.0865} & \underline{0.0696} & 75.57 \\
\rowcolor{paddlebg}\textbf{PaddleOCR-VL-1.8} & \textbf{92.27} & \textbf{0.0773} & \textbf{0.0623} & 77.88 \\
 
    \bottomrule
  \end{tabular}\end{adjustbox}
\end{table}

\begin{table}[H]
  \centering
  \caption{\textbf{Text-line recognition, part 1} (49{,}629 lines): overall character accuracy, mean edit distance and accuracy on handwritten, printed and Traditional Chinese categories. Printed English is the mean of its subsets.}
  \label{tab:textline}
  \footnotesize\renewcommand{\arraystretch}{0.82}
  \begin{adjustbox}{max width=\linewidth}\begin{tabular}{@{}l *{7}{c}@{}}
    \toprule
    Model & Acc$\uparrow$ & Edit$\downarrow$ & Hand.\ ZH & Hand.\ EN & Print ZH & Print EN & Trad.\ ZH \\
    \midrule
    \grouprow{8}{\grpspec}
DeepSeek-OCR 2 & 32.61 & 0.6739 & 10.16 & 40.52 & 58.32 & 69.71 & 25.61 \\
DeepSeek-OCR & 41.97 & 0.5803 & 18.32 & 48.46 & 76.30 & 78.61 & 32.15 \\
OvisOCR3 & 62.48 & 0.3752 & 49.71 & 36.38 & 88.91 & 38.94 & 62.17 \\
TeleOCR & 62.53 & 0.3747 & 36.42 & 50.00 & 89.06 & 87.44 & 59.68 \\
Xiaomi-OCR-0 & 62.58 & 0.3742 & 39.33 & 62.99 & 83.83 & 77.18 & 72.68 \\
MiniCPM-OCR 1.0 & 67.36 & 0.3264 & 46.43 & 71.91 & 90.18 & 90.64 & 70.40 \\
OXR-1.0 & 72.43 & 0.2757 & 47.70 & 68.96 & 91.60 & 90.12 & 74.54 \\
MinerU2.5-Pro-2605 & 73.84 & 0.2616 & 44.26 & 67.98 & 91.62 & 91.39 & 79.83 \\
GLM-OCR & 75.19 & 0.2481 & 33.09 & 63.55 & 89.11 & 89.77 & 61.81 \\
HunyuanOCR-1.5 & 75.21 & 0.2479 & 54.63 & 58.22 & 91.51 & 86.12 & 64.64 \\
HunyuanOCR & 76.68 & 0.2332 & 55.11 & 60.18 & 92.30 & 87.19 & 67.88 \\
\midrule
\grouprow{8}{\grpgeneral}
Grok 4.6 & 45.01 & 0.5499 & 24.25 & 59.83 & 46.52 & 48.99 & 29.78 \\
MiniMax M3 & 51.55 & 0.4845 & 17.68 & 57.72 & 74.96 & 79.65 & 59.41 \\
MiniMax M3.1 Flash & 53.84 & 0.4616 & 22.34 & 60.25 & 76.52 & 83.38 & 59.59 \\
GPT-6.1 Sol & 62.16 & 0.3784 & 26.05 & 59.83 & 83.38 & 84.19 & 67.13 \\
DeepSeek-V4.1-Flash & 63.19 & 0.3681 & 37.80 & 65.31 & 86.17 & 85.78 & 62.71 \\
Claude Opus 5 & 64.60 & 0.3540 & 28.22 & 68.12 & 78.18 & 85.20 & 61.54 \\
GPT-6 Astra & 65.07 & 0.3493 & 30.39 & 62.15 & 83.34 & 84.19 & 66.92 \\
Kimi K3 & 72.49 & 0.2751 & 47.96 & 71.28 & 89.22 & 83.27 & 73.79 \\
GLM-5.3-Flash & 72.50 & 0.2750 & 34.57 & 69.45 & 87.95 & 90.36 & 65.03 \\
Claude Opus 5.5 & 74.53 & 0.2547 & 39.02 & \underline{74.23} & 87.75 & 91.40 & 74.54 \\
Qwen3.8-Max-0902 & 78.21 & 0.2179 & 54.16 & 72.61 & 90.87 & \underline{92.18} & \underline{80.55} \\
Gemini 4 Argon & 79.30 & 0.2070 & \underline{59.66} & 72.19 & \underline{92.64} & 89.22 & 79.68 \\
\midrule
\grouprow{8}{\grppaddle}
PaddleOCR-VL-1.6 & \underline{80.00} & \underline{0.2000} & 53.79 & 69.17 & 90.29 & 89.60 & 77.96 \\
\rowcolor{paddlebg}\textbf{PaddleOCR-VL-1.8} & \textbf{86.43} & \textbf{0.1357} & \textbf{61.36} & \textbf{74.30} & \textbf{92.91} & \textbf{92.41} & \textbf{85.29} \\
 
    \bottomrule
  \end{tabular}\end{adjustbox}
\end{table}

\begin{table}[H]
  \centering
  \caption{\textbf{Text-line recognition, part 2}: overall character accuracy and mean edit distance (as in \cref{tab:textline}), and accuracy on the remaining categories. General scenes is the mean of its subsets.}
  \label{tab:textline-b}
  \footnotesize\renewcommand{\arraystretch}{0.82}
  \begin{adjustbox}{max width=\linewidth}\begin{tabular}{@{}l *{9}{c}@{}}
    \toprule
    Model & Acc$\uparrow$ & Edit$\downarrow$ & Ancient & Japanese & Confusable & Symbols & General & Pinyin & Artistic \\
    \midrule
    \grouprow{10}{\grpspec}
DeepSeek-OCR 2 & 32.61 & 0.6739 & 0.28 & 18.08 & 31.19 & 27.38 & 37.65 & 15.85 & 29.97 \\
DeepSeek-OCR & 41.97 & 0.5803 & 0.37 & 24.06 & 40.78 & 34.32 & 49.39 & 24.78 & 35.58 \\
OvisOCR3 & 62.48 & 0.3752 & 8.71 & 51.42 & 53.44 & 52.06 & 73.26 & 61.24 & 42.87 \\
TeleOCR & 62.53 & 0.3747 & 6.18 & 48.08 & 50.24 & 43.44 & 73.93 & 58.36 & 51.52 \\
Xiaomi-OCR-0 & 62.58 & 0.3742 & 26.87 & 46.03 & 48.79 & 34.45 & 55.51 & 43.95 & 52.75 \\
MiniCPM-OCR 1.0 & 67.36 & 0.3264 & 25.37 & 56.36 & 54.29 & 40.23 & 81.96 & 70.46 & 65.43 \\
OXR-1.0 & 72.43 & 0.2757 & 21.44 & 50.42 & 53.40 & 39.20 & 83.43 & 66.71 & 63.41 \\
MinerU2.5-Pro-2605 & 73.84 & 0.2616 & 25.28 & 67.41 & 55.42 & 35.09 & 83.15 & 77.23 & 63.75 \\
GLM-OCR & 75.19 & 0.2481 & 30.62 & 59.08 & 51.01 & 39.59 & 84.78 & 58.50 & 66.22 \\
HunyuanOCR-1.5 & 75.21 & 0.2479 & 29.21 & 59.08 & 59.71 & 59.13 & 82.82 & 58.50 & 69.47 \\
HunyuanOCR & 76.68 & 0.2332 & 31.93 & 61.51 & 60.64 & 57.46 & 84.23 & 57.64 & \textbf{71.27} \\
\midrule
\grouprow{10}{\grpgeneral}
Grok 4.6 & 45.01 & 0.5499 & 15.82 & 30.21 & 34.63 & 35.09 & 41.74 & 21.04 & 38.27 \\
MiniMax M3 & 51.55 & 0.4845 & 3.09 & 45.48 & 51.82 & 59.13 & 61.36 & 46.11 & 49.83 \\
MiniMax M3.1 Flash & 53.84 & 0.4616 & 2.72 & 47.91 & 52.39 & 59.13 & 63.82 & 49.42 & 48.60 \\
GPT-6.1 Sol & 62.16 & 0.3784 & 11.61 & 63.14 & 55.34 & 59.51 & 72.24 & 58.07 & 54.21 \\
DeepSeek-V4.1-Flash & 63.19 & 0.3681 & 7.02 & 50.88 & 58.82 & 63.24 & 69.82 & 61.96 & 56.45 \\
Claude Opus 5 & 64.60 & 0.3540 & 9.64 & 59.33 & 52.55 & 55.66 & 67.57 & 61.53 & 57.80 \\
GPT-6 Astra & 65.07 & 0.3493 & 14.98 & 68.03 & 56.27 & 59.38 & 74.76 & 64.27 & 58.36 \\
Kimi K3 & 72.49 & 0.2751 & 24.34 & 60.54 & 56.84 & 52.96 & 76.78 & 60.81 & 62.29 \\
GLM-5.3-Flash & 72.50 & 0.2750 & 24.44 & 59.71 & 58.37 & \underline{65.04} & 83.25 & 70.46 & 65.66 \\
Claude Opus 5.5 & 74.53 & 0.2547 & 27.90 & 69.58 & 61.33 & 63.88 & 77.24 & 70.61 & 65.32 \\
Qwen3.8-Max-0902 & 78.21 & 0.2179 & 45.60 & 70.29 & \textbf{65.98} & \textbf{66.97} & \textbf{88.21} & \underline{83.29} & \underline{71.04} \\
Gemini 4 Argon & 79.30 & 0.2070 & 18.54 & 70.92 & \underline{62.38} & 54.24 & 82.29 & \textbf{83.43} & 69.92 \\
\midrule
\grouprow{10}{\grppaddle}
PaddleOCR-VL-1.6 & \underline{80.00} & \underline{0.2000} & \underline{50.56} & \underline{79.37} & 53.48 & 37.28 & 80.56 & 66.57 & 62.18 \\
\rowcolor{paddlebg}\textbf{PaddleOCR-VL-1.8} & \textbf{86.43} & \textbf{0.1357} & \textbf{69.38} & \textbf{90.42} & 59.59 & 41.90 & \underline{87.30} & 76.22 & 70.71 \\
 
    \bottomrule
  \end{tabular}\end{adjustbox}
\end{table}

\begin{table}[H]
  \centering
  \caption{\textbf{Text detection} (9 scene types): overall precision, recall and Hmean, and Hmean averaged over scenes.}
  \label{tab:det}
  \footnotesize\renewcommand{\arraystretch}{0.82}
  \begin{adjustbox}{max width=\linewidth}\begin{tabular}{@{}lcccc@{}}
    \toprule
    Model & Hmean$\uparrow$ & Precision$\uparrow$ & Recall$\uparrow$ & Scene-avg Hmean$\uparrow$ \\
    \midrule
    \grouprow{5}{\grpspec}
GLM-OCR & 10.39 & 47.30 & 5.84 & 14.22 \\
DeepSeek-OCR 2 & 11.46 & 48.30 & 6.50 & 15.36 \\
MiniCPM-OCR 1.0 & 12.73 & 50.53 & 7.28 & 16.55 \\
Xiaomi-OCR-0 & 13.05 & 51.49 & 7.47 & 16.85 \\
OXR-1.0 & 15.53 & 57.89 & 8.97 & 21.05 \\
OvisOCR3 & 15.87 & 20.26 & 13.04 & 21.97 \\
TeleOCR & 20.88 & 61.52 & 12.57 & 29.99 \\
MinerU2.5-Pro-2605 & 21.04 & 54.41 & 13.04 & 30.65 \\
HunyuanOCR & 57.97 & 62.95 & 53.72 & 62.80 \\
DeepSeek-OCR & 65.27 & 68.80 & 62.09 & 65.05 \\
HunyuanOCR-1.5 & 66.38 & 72.68 & 61.09 & 69.99 \\
\midrule
\grouprow{5}{\grpgeneral}
Grok 4.6 & 10.50 & 11.13 & 9.93 & 9.40 \\
GLM-5.3-Flash & 10.92 & 13.23 & 9.29 & 13.70 \\
DeepSeek-V4.1-Flash & 13.48 & 15.10 & 12.17 & 15.91 \\
MiniMax M3 & 15.67 & 16.39 & 15.01 & 18.66 \\
Claude Opus 5 & 29.23 & 30.99 & 27.66 & 32.58 \\
Kimi K3 & 48.94 & 51.78 & 46.39 & 42.77 \\
Claude Opus 5.5 & 54.62 & 57.33 & 52.15 & 51.44 \\
Qwen3.8-Max-0902 & 59.33 & 61.86 & 57.00 & 60.58 \\
Gemini 4 Argon & 67.92 & 71.82 & 64.42 & 67.96 \\
GPT-6.1 Sol & 86.70 & 89.61 & 83.96 & 85.39 \\
GPT-6 Astra & 87.58 & 90.55 & \underline{84.81} & 86.52 \\
\midrule
\grouprow{5}{\grppaddle}
PaddleOCR-VL-1.6 & \underline{89.24} & \underline{94.19} & 84.79 & \underline{87.72} \\
\rowcolor{paddlebg}\textbf{PaddleOCR-VL-1.8} & \textbf{90.94} & \textbf{95.25} & \textbf{87.00} & \textbf{89.45} \\
 
    \bottomrule
  \end{tabular}\end{adjustbox}
  \tabnote{Models without native text-localization output score low by construction. MiniMax M3.1 Flash has no run on the text-detection set.}
\end{table}

\begin{table}[H]
  \centering
  \caption{\textbf{Text detection: Hmean per scene type.}}
  \label{tab:det-scene}
  \footnotesize\renewcommand{\arraystretch}{0.82}
  \setlength{\tabcolsep}{4pt}
  \begin{adjustbox}{max width=\linewidth}\begin{tabular}{@{}l *{9}{c}@{}}
    \toprule
    Model & Common & Print ZH & Print EN & Hand.\ ZH & Hand.\ EN & Ancient & Japanese & Blur & Table \\
    \midrule
    \grouprow{10}{\grpspec}
MiniCPM-OCR 1.0 & 25.1 & 14.9 & 12.4 & 20.8 & 25.4 & 10.8 & 24.6 & 14.9 & 0.0 \\
OvisOCR3 & 40.5 & 17.9 & 14.0 & 30.8 & 27.9 & 12.8 & 35.1 & 16.0 & 2.8 \\
Xiaomi-OCR-0 & 25.9 & 15.3 & 12.9 & 20.9 & 25.8 & 10.8 & 24.8 & 15.3 & 0.0 \\
OXR-1.0 & 24.7 & 15.4 & 16.4 & 22.6 & 41.2 & 22.9 & 28.8 & 17.0 & 0.4 \\
TeleOCR & 46.5 & 16.7 & 18.6 & 32.5 & 43.3 & 44.6 & 49.1 & 18.4 & 0.2 \\
DeepSeek-OCR & 64.5 & 69.6 & 62.8 & 70.7 & 75.9 & 46.1 & 59.7 & 74.8 & 61.5 \\
GLM-OCR & 24.4 & 11.3 & 9.8 & 18.8 & 22.0 & 8.1 & 22.1 & 11.4 & 0.0 \\
HunyuanOCR-1.5 & 59.9 & 63.2 & 62.1 & 80.1 & 83.3 & 67.9 & 72.2 & 77.7 & 63.5 \\
HunyuanOCR & 48.7 & 47.9 & 60.7 & 77.0 & 80.9 & 68.6 & 62.5 & 64.8 & 54.1 \\
DeepSeek-OCR 2 & 24.5 & 11.8 & 11.7 & 23.0 & 29.8 & 2.4 & 21.4 & 12.8 & 0.9 \\
MinerU2.5-Pro-2605 & 41.9 & 16.2 & 17.2 & 33.2 & 49.2 & 48.3 & 47.9 & 17.6 & 4.2 \\
\midrule
\grouprow{10}{\grpgeneral}
Claude Opus 5 & 25.4 & 21.9 & 37.2 & 41.1 & 49.3 & 24.9 & 36.2 & 35.3 & 21.9 \\
Claude Opus 5.5 & 35.6 & 56.4 & 63.5 & 68.8 & 50.4 & 31.3 & 48.7 & 56.8 & 51.6 \\
GPT-6 Astra & 76.0 & 85.0 & 85.0 & \underline{87.1} & \textbf{93.2} & 79.2 & \textbf{90.6} & 87.4 & \textbf{95.2} \\
GPT-6.1 Sol & 74.2 & 83.1 & 85.0 & 82.3 & 92.8 & 76.2 & \underline{89.8} & \textbf{91.9} & 93.4 \\
Kimi K3 & 29.0 & 65.4 & 44.2 & 34.6 & 41.6 & 15.8 & 50.5 & 57.2 & 46.7 \\
MiniMax M3 & 17.2 & 14.0 & 19.7 & 28.8 & 27.5 & 14.0 & 22.2 & 16.1 & 8.5 \\
DeepSeek-V4.1-Flash & 10.5 & 10.2 & 19.3 & 20.5 & 28.5 & 13.7 & 17.5 & 16.4 & 6.5 \\
GLM-5.3-Flash & 7.3 & 9.7 & 13.0 & 18.6 & 27.1 & 17.7 & 14.7 & 11.4 & 3.9 \\
Qwen3.8-Max-0902 & 51.0 & 67.6 & 65.8 & 77.9 & 79.0 & 40.5 & 51.7 & 69.9 & 41.9 \\
Grok 4.6 & 2.5 & 10.5 & 17.2 & 11.4 & 10.6 & 2.7 & 8.8 & 15.2 & 5.7 \\
Gemini 4 Argon & 76.9 & 69.7 & 41.5 & 58.1 & 77.8 & 62.3 & 76.8 & 58.0 & 90.5 \\
\midrule
\grouprow{10}{\grppaddle}
PaddleOCR-VL-1.6 & \underline{79.4} & \underline{92.1} & \underline{86.2} & 84.4 & 92.7 & \underline{84.7} & 86.7 & \underline{91.7} & 91.7 \\
\rowcolor{paddlebg}\textbf{PaddleOCR-VL-1.8} & \textbf{80.3} & \textbf{92.5} & \textbf{88.7} & \textbf{90.7} & \underline{93.1} & \textbf{87.7} & 85.8 & 91.6 & \underline{94.6} \\
 
    \bottomrule
  \end{tabular}\end{adjustbox}
  \tabnote{MiniMax M3.1 Flash has no run on the text-detection set.}
\end{table}

\clearpage
\section{Visualizations of Layout Analysis}
\label{app:layout}

This section gives qualitative results of \layout. The first group shows input photographs next to the pages rectified with the orientation and deformation parameters it predicts (\cref{sec:deform}); the remaining groups compare PP-DocLayoutV3 and \layout on the same pages, first for region detection and then for reading order, which is drawn as arrows between regions in predicted sequence.

\subsection{Orientation and Perspective Rectification}
\begin{figure}[H]
  \centering
  \includegraphics[page=2,width=\linewidth,height=0.70\textheight,keepaspectratio,trim=0 44bp 0 0,clip]{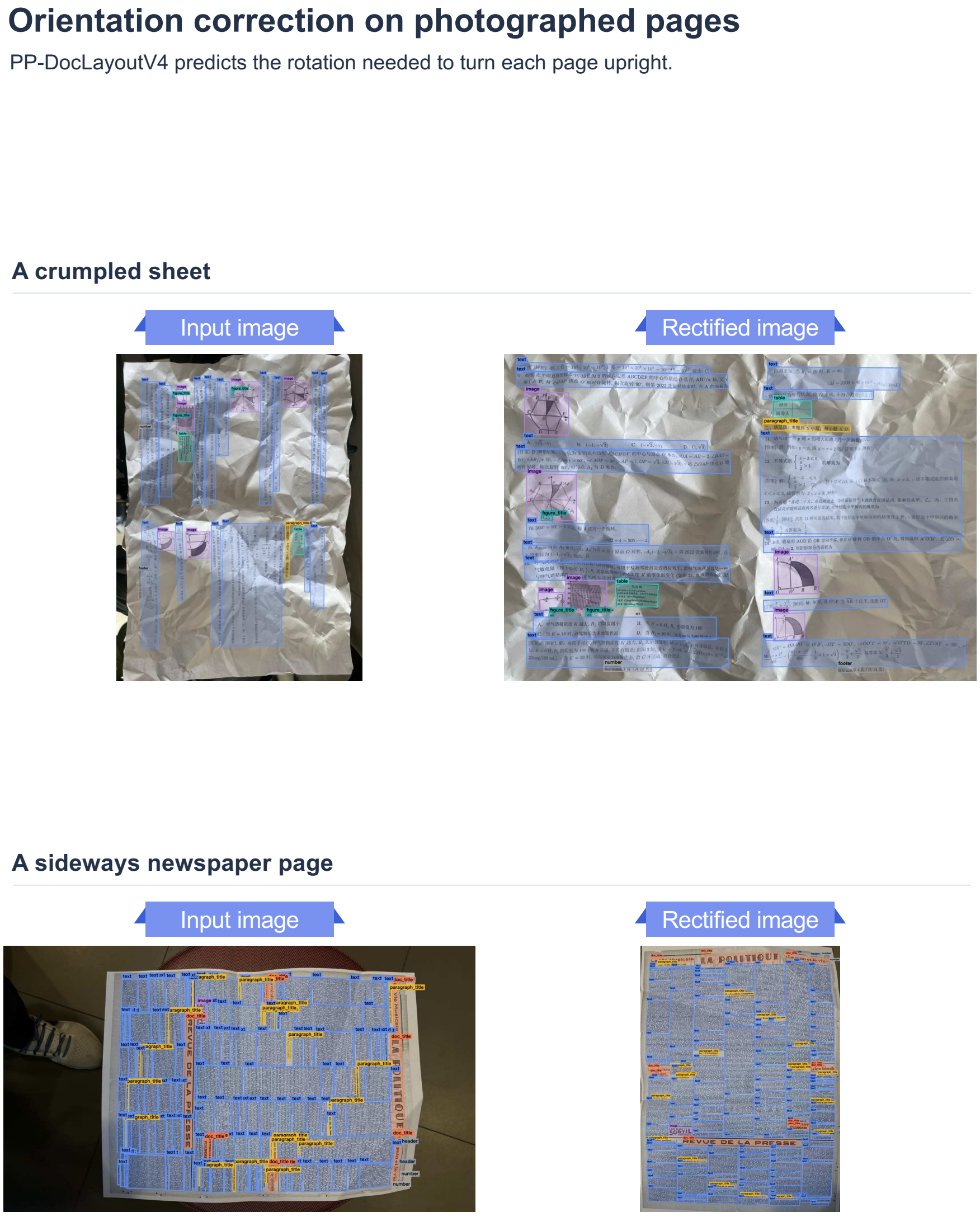}
  \caption{A crumpled sheet and a newspaper photographed on its side, before and after \layout predicts the rotation needed to bring each page upright; detected layout regions are overlaid on both images.}
\end{figure}
\clearpage
\begin{figure}[H]
  \centering
  \includegraphics[page=3,width=\linewidth,height=0.89\textheight,keepaspectratio,trim=0 44bp 0 0,clip]{figures/appendix_slides.pdf}
  \caption{Two handheld photographs, a page with English and Thai text lying diagonally in the frame and a Dutch newspaper page shot obliquely from above, rectified with the four parameters predicted by \layout.}
\end{figure}
\clearpage
\begin{figure}[H]
  \centering
  \includegraphics[page=4,width=\linewidth,height=0.89\textheight,keepaspectratio,trim=0 44bp 0 0,clip]{figures/appendix_slides.pdf}
  \caption{Perspective correction on three page types: tables on a sheet lifted off the desk, a two-column page lying on a shelf, and a page with six dense text blocks.}
\end{figure}
\clearpage
\subsection{Layout Detection: PP-DocLayoutV3 vs.\ PP-DocLayoutV4}
\begin{figure}[H]
  \centering
  \includegraphics[page=5,width=\linewidth,height=0.84\textheight,keepaspectratio,trim=0 44bp 0 0,clip]{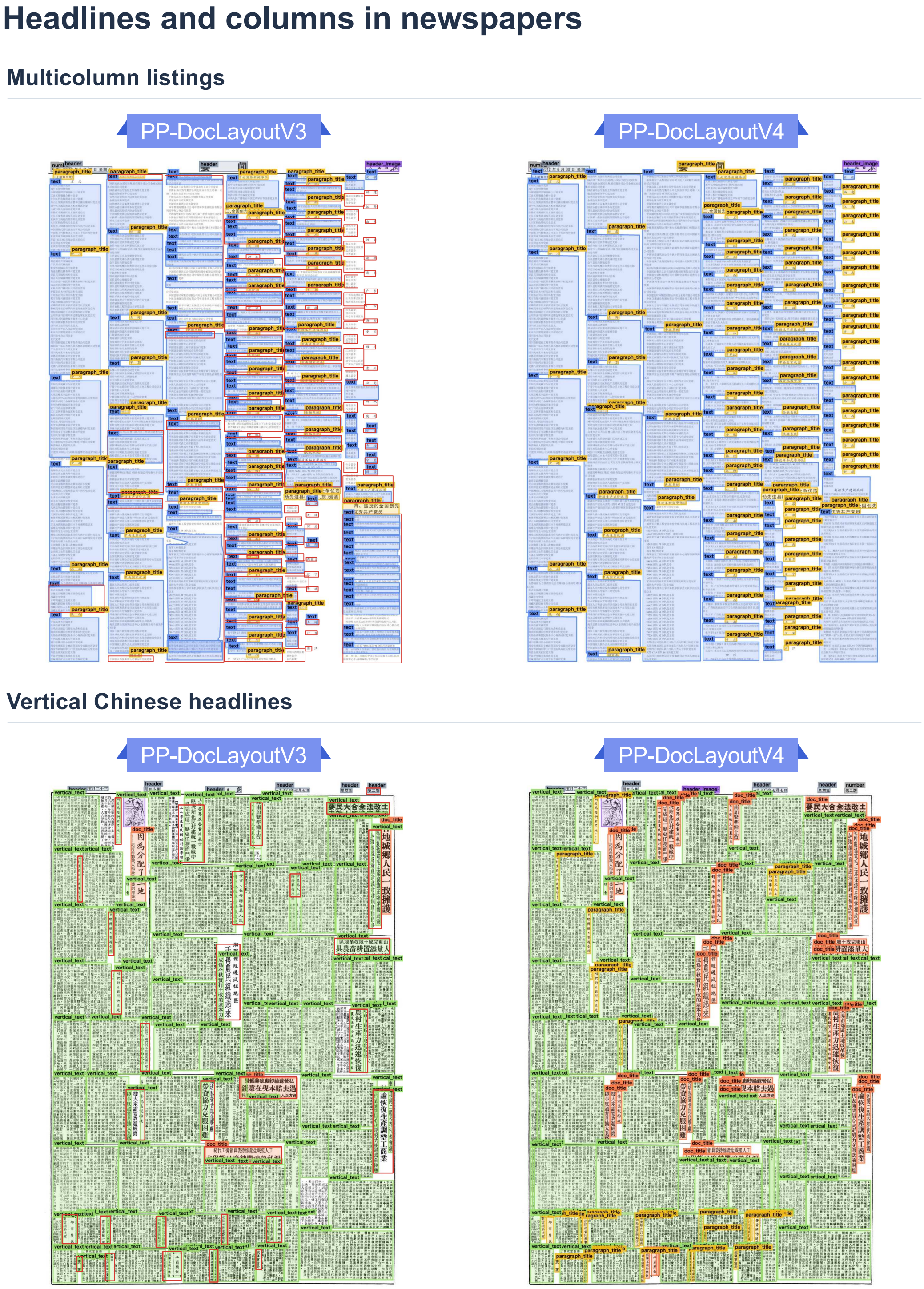}
  \caption{Layout detection on a multi-column listings page and on a Chinese newspaper with vertical headlines, predicted by PP-DocLayoutV3 (left) and \layout (right).}
\end{figure}
\clearpage
\begin{figure}[H]
  \centering
  \includegraphics[page=6,width=\linewidth,height=0.89\textheight,keepaspectratio,trim=0 44bp 0 0,clip]{figures/appendix_slides.pdf}
  \caption{Layout detection on a Chinese consumer-research slide with groups of small charts and on an Arabic-script paper with consecutive displayed equations, predicted by PP-DocLayoutV3 and \layout.}
\end{figure}
\clearpage
\subsection{Reading Order: PP-DocLayoutV3 vs.\ PP-DocLayoutV4}
\begin{figure}[H]
  \centering
  \includegraphics[page=7,width=\linewidth,height=0.84\textheight,keepaspectratio,trim=0 44bp 0 0,clip]{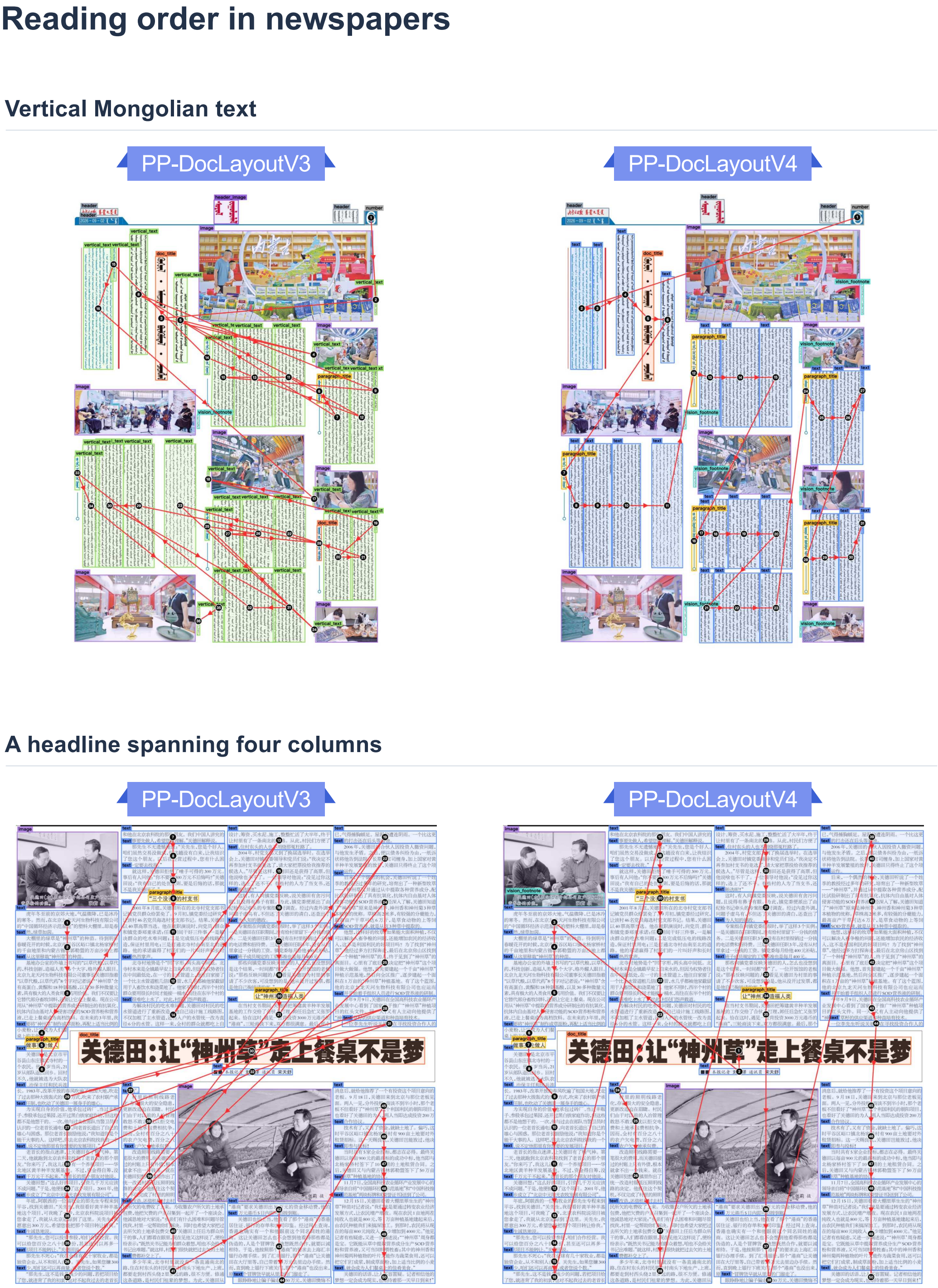}
  \caption{Reading order on a vertical Mongolian newspaper and on a Chinese newspaper page whose headline spans four columns, predicted by PP-DocLayoutV3 and \layout.}
\end{figure}
\clearpage
\begin{figure}[H]
  \centering
  \includegraphics[page=9,width=\linewidth,height=0.89\textheight,keepaspectratio,trim=0 44bp 0 0,clip]{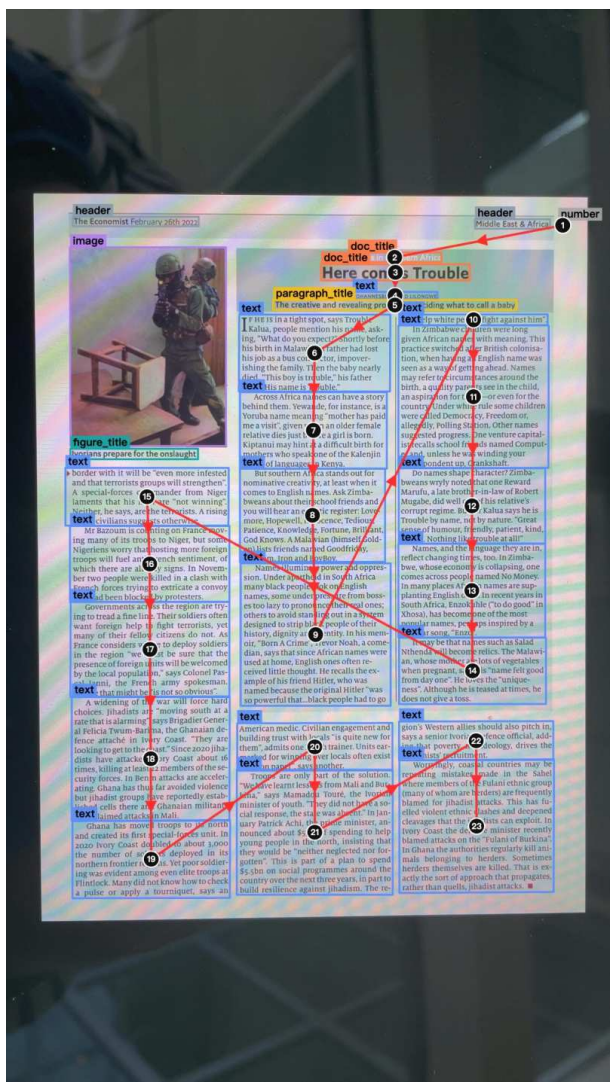}
  \caption{Reading order on a dense vertical-text newspaper and on a photographed English magazine page, predicted by PP-DocLayoutV3 and \layout.}
\end{figure}
\clearpage
\section{Visualizations of Document-Level Reconstruction}
\label{app:postproc}

This section shows the output of the cross-page post-processing module (\cref{sec:postproc}) on multi-page documents. Each example gives the original pages and the reconstructed result: tables merged across page breaks, a heading tree recovered from headings on different pages, or a paragraph rejoined across a page boundary. Long tables are abbreviated with ellipses, and margin labels give the source page of each row or heading.

\subsection{Cross-Page Table Merging}
\begin{figure}[H]
  \centering
  \includegraphics[page=10,width=\linewidth,height=0.70\textheight,keepaspectratio,trim=0 44bp 0 0,clip]{figures/appendix_slides.pdf}
  \caption{The five source pages (pp.~148--152) of an engineering work-breakdown index, in which one table of WBS numbers, baseline components and baseline documents runs across every page.}
\end{figure}
\clearpage
\begin{figure}[H]
  \centering
  \includegraphics[page=11,width=\linewidth,height=0.89\textheight,keepaspectratio,trim=0 44bp 0 0,clip]{figures/appendix_slides.pdf}
  \caption{The merged result for the same index: the five fragments form a single 142-row table under one header, with margin labels giving the source page of each excerpted row.}
\end{figure}
\clearpage
\begin{figure}[H]
  \centering
  \includegraphics[page=12,width=\linewidth,height=0.89\textheight,keepaspectratio,trim=0 44bp 0 0,clip]{figures/appendix_slides.pdf}
  \caption{A tyre load-rating table printed as six side-by-side column blocks over pp.~205--206 is merged into one 197-row table with a two-level header for single and twin tyres.}
\end{figure}
\clearpage
\begin{figure}[H]
  \centering
  \includegraphics[page=13,width=\linewidth,height=0.89\textheight,keepaspectratio,trim=0 44bp 0 0,clip]{figures/appendix_slides.pdf}
  \caption{A Chinese consolidated balance sheet spanning pp.~45--47 is merged into a 102-row table; the column header appears once, and section rows without values, such as the non-current assets label, are retained.}
\end{figure}
\clearpage
\begin{figure}[H]
  \centering
  \includegraphics[page=14,width=\linewidth,height=0.89\textheight,keepaspectratio,trim=0 44bp 0 0,clip]{figures/appendix_slides.pdf}
  \caption{A table of directors' work histories over pp.~28--30, where one director's entry is broken by a page boundary; the merged 19-row table keeps the continued text in that director's row.}
\end{figure}
\clearpage
\subsection{Heading Hierarchy Recovery}
\begin{figure}[H]
  \centering
  \includegraphics[page=15,width=\linewidth,height=0.84\textheight,keepaspectratio,trim=0 44bp 0 0,clip]{figures/appendix_slides.pdf}
  \caption{In a two-page programming-contest problem statement, the problem title is assigned H1 and the five section headings from both pages, from Implementation Details to Sample Grader, are assigned H2.}
\end{figure}
\clearpage
\begin{figure}[H]
  \centering
  \includegraphics[page=16,width=\linewidth,height=0.89\textheight,keepaspectratio,trim=0 44bp 0 0,clip]{figures/appendix_slides.pdf}
  \caption{Headings from a Chinese textbook chapter spanning pp.~49--52 are placed on three nested levels (H4--H6) that follow the printed numbering scheme across the page breaks.}
\end{figure}
\clearpage
\begin{figure}[H]
  \centering
  \includegraphics[page=17,width=\linewidth,height=0.89\textheight,keepaspectratio,trim=0 44bp 0 0,clip]{figures/appendix_slides.pdf}
  \caption{In the notes to a Chinese annual report, the chapter heading on p.~110 (H3) and the numbered items 63--68 on pp.~137--138 (H4) end up in one tree although many pages separate them.}
\end{figure}
\clearpage
\subsection{Cross-Page Paragraph Continuation}
\begin{figure}[H]
  \centering
  \includegraphics[page=18,width=\linewidth,height=0.84\textheight,keepaspectratio,trim=0 44bp 0 0,clip]{figures/appendix_slides.pdf}
  \caption{A Chinese sentence on chemically modified electrodes breaks at the bottom of p.~84 and resumes at the top of p.~85; the output rejoins it into one paragraph, with the joined span shown in bold.}
\end{figure}
\clearpage
\begin{figure}[H]
  \centering
  \includegraphics[page=19,width=\linewidth,height=0.89\textheight,keepaspectratio,trim=0 44bp 0 0,clip]{figures/appendix_slides.pdf}
  \caption{In a nineteenth-century arithmetic text, a sentence interrupted at the foot of p.~184 continues below the running head on p.~185; the output omits the running head and joins the two halves.}
\end{figure}
\clearpage
\section{Comparison with Other OCR Systems}
\label{app:cases}

This section compares \model with other OCR and general-purpose vision-language systems on the same inputs, grouped by content type. Each example shows the original image, the output of \model and the outputs of other systems; red boxes and short notes mark the errors. The examples were selected to illustrate recurring failure modes and are not a random sample.

\subsection{Text Lines and Word Forms}
\begin{figure}[H]
  \centering
  \includegraphics[page=20,width=\linewidth,height=0.70\textheight,keepaspectratio,trim=0 44bp 0 0,clip]{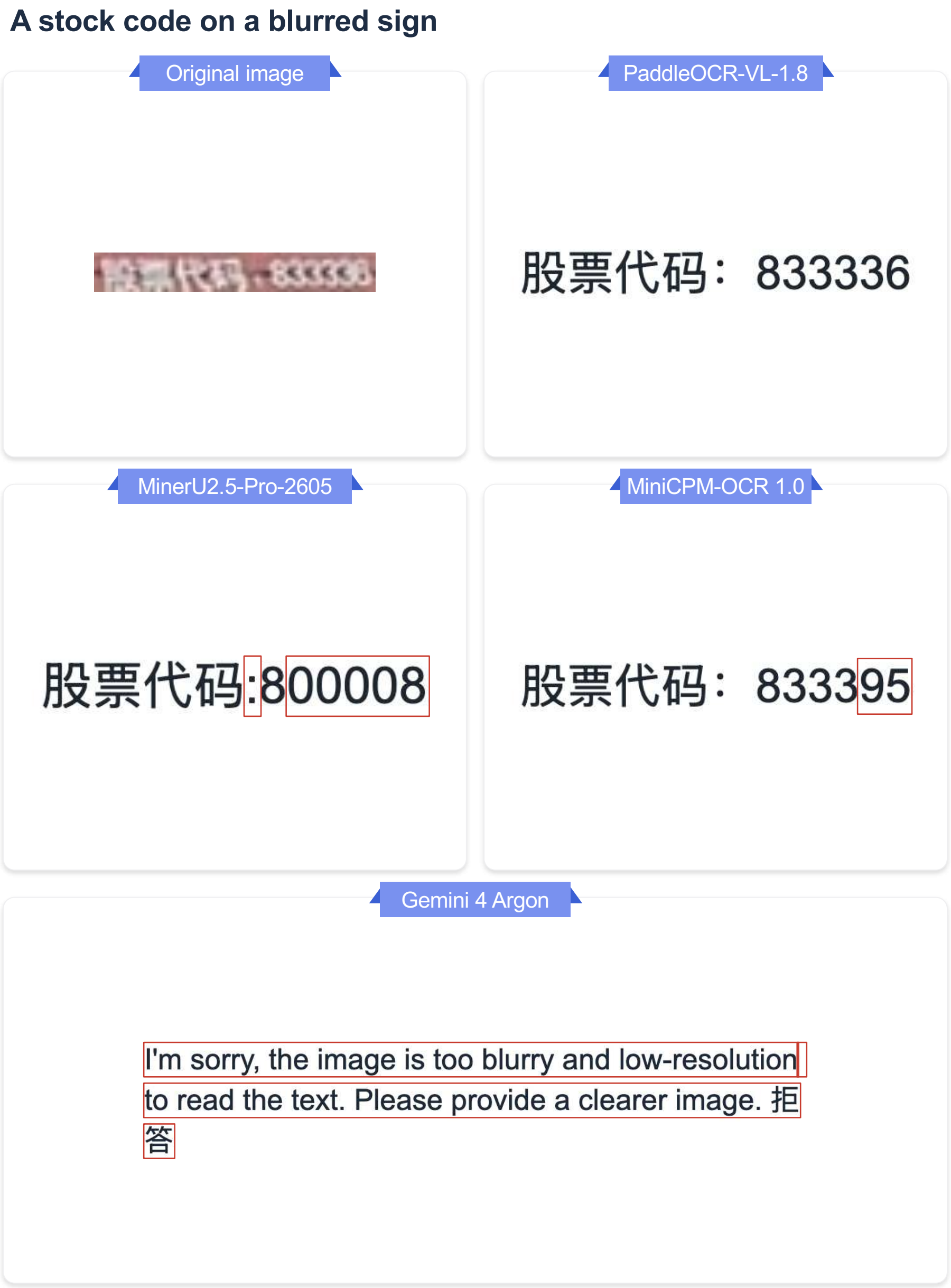}
  \caption{A blurred, low-resolution crop of a stock code. Systems shown: \model, MinerU2.5-Pro-2605, MiniCPM-OCR 1.0 and Gemini 4 Argon.}
\end{figure}
\clearpage
\begin{figure}[H]
  \centering
  \includegraphics[page=21,width=\linewidth,height=0.89\textheight,keepaspectratio,trim=0 44bp 0 0,clip]{figures/appendix_slides.pdf}
  \caption{Five place names, each containing a rare character. Systems shown: \model, Xiaomi-OCR-0, MinerU2.5-Pro-2605, MiniCPM-OCR 1.0, OXR-1.0, TeleOCR and HunyuanOCR-1.5.}
\end{figure}
\clearpage
\begin{figure}[H]
  \centering
  \includegraphics[page=22,width=\linewidth,height=0.89\textheight,keepaspectratio,trim=0 44bp 0 0,clip]{figures/appendix_slides.pdf}
  \caption{A handwritten line from clinical nursing notes. Systems shown: \model, GLM-OCR, GLM-5.3-Flash, Grok 4.6 and Qwen3.8-Flash-Next.}
\end{figure}
\clearpage
\begin{figure}[H]
  \centering
  \includegraphics[page=23,width=\linewidth,height=0.89\textheight,keepaspectratio,trim=0 44bp 0 0,clip]{figures/appendix_slides.pdf}
  \caption{A rotated line of Japanese text. Systems shown: \model, OXR-1.0 and GLM-5.3-Flash.}
\end{figure}
\clearpage
\begin{figure}[H]
  \centering
  \includegraphics[page=24,width=\linewidth,height=0.89\textheight,keepaspectratio,trim=0 44bp 0 0,clip]{figures/appendix_slides.pdf}
  \caption{An English paragraph containing deliberate misspellings such as ``Conslder'', ``imput'' and ``someome''. Systems shown: \model, OvisOCR3, Xiaomi-OCR-0, OXR-1.0 and MiniCPM-OCR 1.0.}
\end{figure}
\clearpage
\begin{figure}[H]
  \centering
  \includegraphics[page=25,width=\linewidth,height=0.89\textheight,keepaspectratio,trim=0 44bp 0 0,clip]{figures/appendix_slides.pdf}
  \caption{A second typeset paragraph with misspellings such as ``spcnding'', ``aiso'' and ``costty''. Systems shown: \model, HunyuanOCR-1.5, Xiaomi-OCR-0, OvisOCR3 and TeleOCR.}
\end{figure}
\clearpage
\begin{figure}[H]
  \centering
  \includegraphics[page=26,width=\linewidth,height=0.89\textheight,keepaspectratio,trim=0 44bp 0 0,clip]{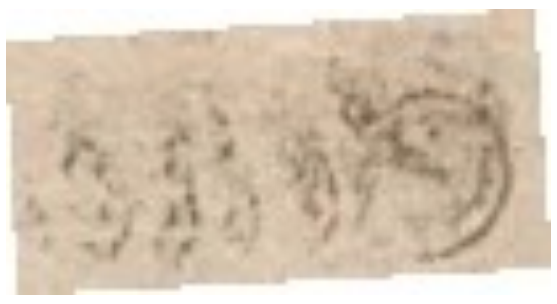}
  \caption{Three crops that contain no legible text: a faded line from a low-contrast scan, an ornamental divider and a smudged image fragment. Systems shown: \model, OvisOCR3, HunyuanOCR-1.5, TeleOCR and MiniCPM-OCR 1.0.}
\end{figure}
\clearpage
\subsection{Handwriting}
\begin{figure}[H]
  \centering
  \includegraphics[page=27,width=\linewidth,height=0.84\textheight,keepaspectratio,trim=0 44bp 0 0,clip]{figures/appendix_slides.pdf}
  \caption{A page of handwritten Chinese medical study notes in red and black ink. Systems shown: \model, MiniCPM-OCR 1.0 and TeleOCR.}
\end{figure}
\clearpage
\begin{figure}[H]
  \centering
  \includegraphics[page=28,width=\linewidth,height=0.89\textheight,keepaspectratio,trim=0 44bp 0 0,clip]{figures/appendix_slides.pdf}
  \caption{A handwritten copy of the Declaration of Independence. Systems shown: \model, MinerU2.5-Pro-2605, OXR-1.0 and Xiaomi-OCR-0.}
\end{figure}
\clearpage
\subsection{Multilingual Text}
\begin{figure}[H]
  \centering
  \includegraphics[page=29,width=\linewidth,height=0.84\textheight,keepaspectratio,trim=0 44bp 0 0,clip]{figures/appendix_slides.pdf}
  \caption{A photographed Vietnamese scientific paragraph. Systems shown: \model, Xiaomi-OCR-0 and OXR-1.0.}
\end{figure}
\clearpage
\begin{figure}[H]
  \centering
  \includegraphics[page=30,width=\linewidth,height=0.89\textheight,keepaspectratio,trim=0 44bp 0 0,clip]{figures/appendix_slides.pdf}
  \caption{A photographed Thai paragraph. Systems shown: \model, OXR-1.0 and Xiaomi-OCR-0.}
\end{figure}
\clearpage
\begin{figure}[H]
  \centering
  \includegraphics[page=31,width=\linewidth,height=0.89\textheight,keepaspectratio,trim=0 44bp 0 0,clip]{figures/appendix_slides.pdf}
  \caption{A four-line Hebrew paragraph. Systems shown: \model, MiniCPM-OCR 1.0, TeleOCR, OvisOCR3 and HunyuanOCR-1.5.}
\end{figure}
\clearpage
\subsection{Chinese Ethnic-Minority Languages}
\begin{figure}[H]
  \centering
  \includegraphics[page=32,width=\linewidth,height=0.84\textheight,keepaspectratio,trim=0 44bp 0 0,clip]{figures/appendix_slides.pdf}
  \caption{A printed Tibetan paragraph. Systems shown: \model, MiniCPM-OCR 1.0, OXR-1.0 and MinerU2.5-Pro-2605.}
\end{figure}
\clearpage
\begin{figure}[H]
  \centering
  \includegraphics[page=33,width=\linewidth,height=0.89\textheight,keepaspectratio,trim=0 44bp 0 0,clip]{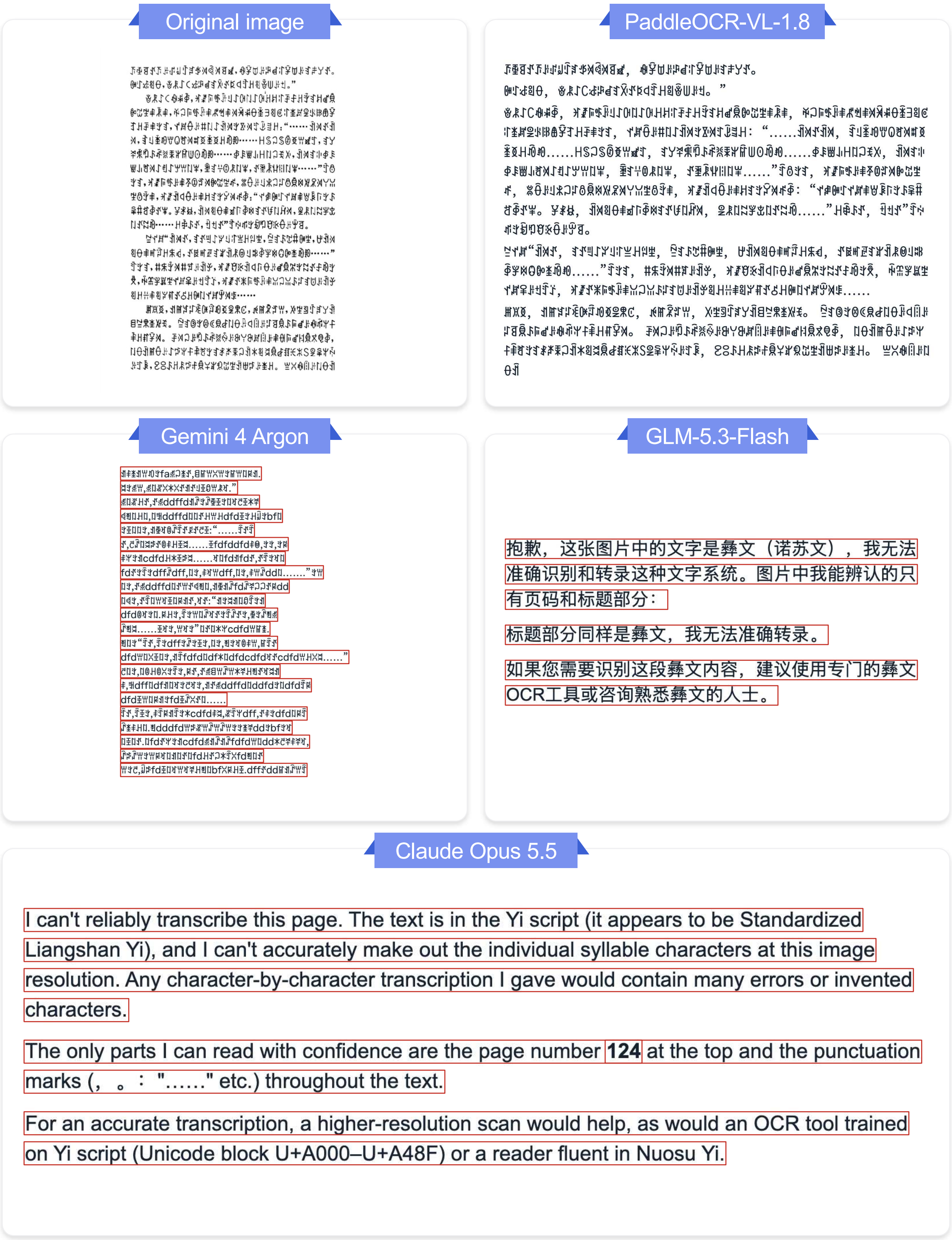}
  \caption{A full page of Liangshan Standard Yi prose. Systems shown: \model, Gemini 4 Argon, GLM-5.3-Flash and Claude Opus 5.5.}
\end{figure}
\clearpage
\begin{figure}[H]
  \centering
  \includegraphics[page=34,width=\linewidth,height=0.89\textheight,keepaspectratio,trim=0 44bp 0 0,clip]{figures/appendix_slides.pdf}
  \caption{Liangshan Standard Yi phrases with Chinese glosses and a footnote. Systems shown: \model, Claude Opus 5.5, GLM-5.3-Flash and Gemini 4 Argon.}
\end{figure}
\clearpage
\begin{figure}[H]
  \centering
  \includegraphics[page=35,width=\linewidth,height=0.89\textheight,keepaspectratio,trim=0 44bp 0 0,clip]{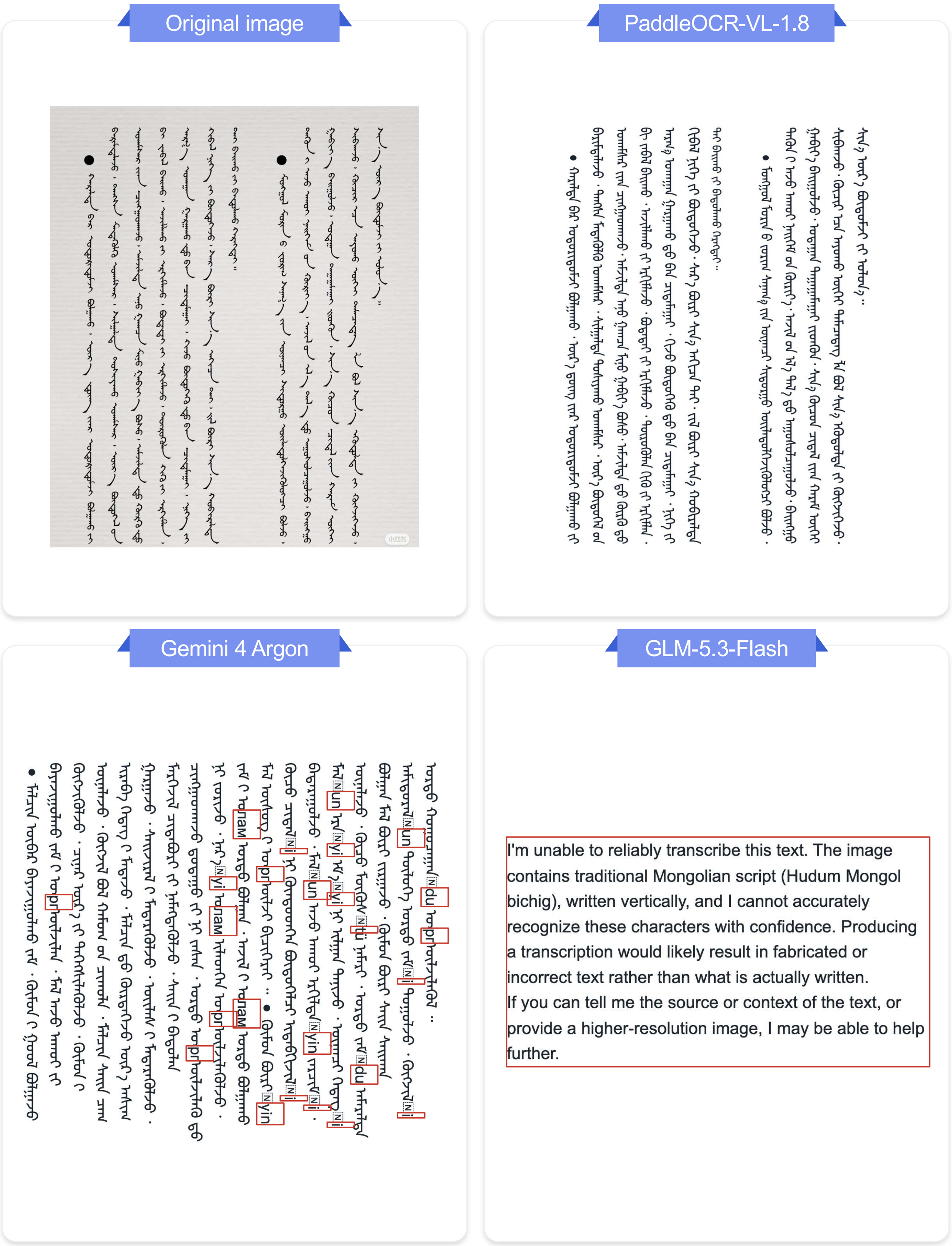}
  \caption{A page of vertical traditional Mongolian. Systems shown: \model, Gemini 4 Argon and GLM-5.3-Flash.}
\end{figure}
\clearpage
\begin{figure}[H]
  \centering
  \includegraphics[page=36,width=\linewidth,height=0.89\textheight,keepaspectratio,trim=0 44bp 0 0,clip]{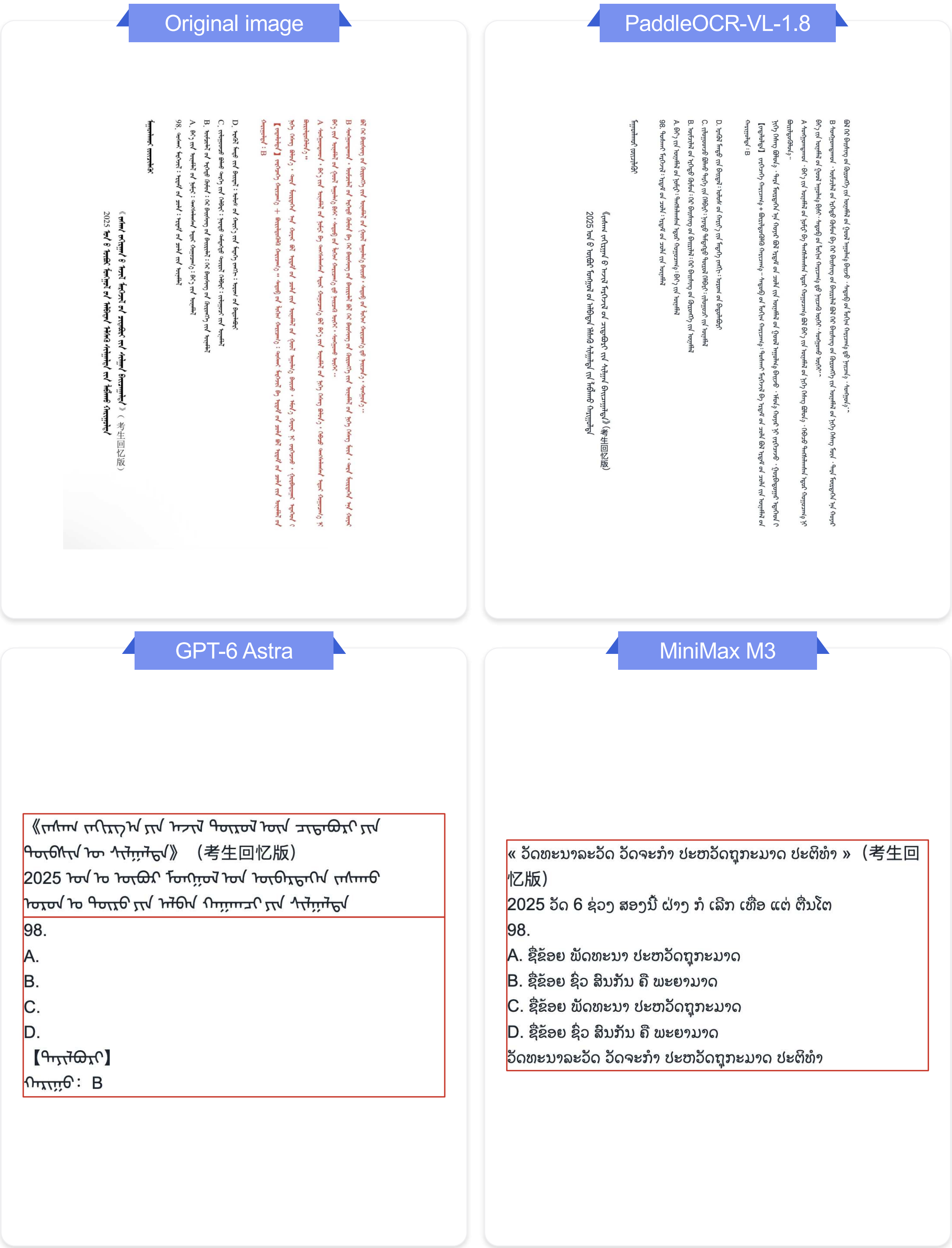}
  \caption{A vertically set Mongolian exam question with four options. Systems shown: \model, GPT-6 Astra and MiniMax M3.}
\end{figure}
\clearpage
\subsection{Historical Documents}
\begin{figure}[H]
  \centering
  \includegraphics[page=37,width=\linewidth,height=0.84\textheight,keepaspectratio,trim=0 44bp 0 0,clip]{figures/appendix_slides.pdf}
  \caption{An Armenian table of contents from an aged print. Systems shown: \model, OvisOCR3, OXR-1.0, HunyuanOCR-1.5 and MiniCPM-OCR 1.0.}
\end{figure}
\clearpage
\begin{figure}[H]
  \centering
  \includegraphics[page=38,width=\linewidth,height=0.89\textheight,keepaspectratio,trim=0 44bp 0 0,clip]{figures/appendix_slides.pdf}
  \caption{A page of a historical character dictionary with numbered cross-references. Systems shown: \model, MiniCPM-OCR 1.0 and TeleOCR.}
\end{figure}
\clearpage
\begin{figure}[H]
  \centering
  \includegraphics[page=39,width=\linewidth,height=0.89\textheight,keepaspectratio,trim=0 44bp 0 0,clip]{figures/appendix_slides.pdf}
  \caption{A woodblock-printed spread of the \emph{Zhouyi} with main text and small double-column commentary. Systems shown: \model, OvisOCR3 and OXR-1.0.}
\end{figure}
\clearpage
\begin{figure}[H]
  \centering
  \includegraphics[page=40,width=\linewidth,height=0.89\textheight,keepaspectratio,trim=0 44bp 0 0,clip]{figures/appendix_slides.pdf}
  \caption{A spread from the \emph{Wuting wenbian} containing verse and a preface. Systems shown: \model, TeleOCR and OXR-1.0.}
\end{figure}
\clearpage
\subsection{Code and Notation}
\begin{figure}[H]
  \centering
  \includegraphics[page=41,width=\linewidth,height=0.84\textheight,keepaspectratio,trim=0 44bp 0 0,clip]{figures/appendix_slides.pdf}
  \caption{A three-line JavaScript snippet with line numbers. Systems shown: \model, MiniCPM-OCR 1.0, OvisOCR3, HunyuanOCR-1.5 and Xiaomi-OCR-0.}
\end{figure}
\clearpage
\begin{figure}[H]
  \centering
  \includegraphics[page=42,width=\linewidth,height=0.89\textheight,keepaspectratio,trim=0 44bp 0 0,clip]{figures/appendix_slides.pdf}
  \caption{A 50-line Python script captured from a dark-themed editor. Systems shown: \model, OXR-1.0 and TeleOCR.}
\end{figure}
\clearpage
\begin{figure}[H]
  \centering
  \includegraphics[page=43,width=\linewidth,height=0.89\textheight,keepaspectratio,trim=0 44bp 0 0,clip]{figures/appendix_slides.pdf}
  \caption{Deeply nested Python conditionals. Systems shown: \model, HunyuanOCR-1.5 and OvisOCR3.}
\end{figure}
\clearpage
\begin{figure}[H]
  \centering
  \includegraphics[page=44,width=\linewidth,height=0.89\textheight,keepaspectratio,trim=0 44bp 0 0,clip]{figures/appendix_slides.pdf}
  \caption{A scanned MATLAB listing with Chinese comments. Systems shown: \model, OvisOCR3 and TeleOCR.}
\end{figure}
\clearpage
\begin{figure}[H]
  \centering
  \includegraphics[page=45,width=\linewidth,height=0.89\textheight,keepaspectratio,trim=0 44bp 0 0,clip]{figures/appendix_slides.pdf}
  \caption{An algorithm block mixing pseudocode and mathematics. Systems shown: \model, OvisOCR3 and OXR-1.0.}
\end{figure}
\clearpage
\begin{figure}[H]
  \centering
  \includegraphics[page=46,width=\linewidth,height=0.89\textheight,keepaspectratio,trim=0 44bp 0 0,clip]{figures/appendix_slides.pdf}
  \caption{A song in numbered musical notation with ten lines of lyrics under the melody. Systems shown: \model, HunyuanOCR-1.5, TeleOCR, MiniCPM-OCR 1.0 and Xiaomi-OCR-0.}
\end{figure}
\clearpage
\subsection{Mathematical Formulas}
\begin{figure}[H]
  \centering
  \includegraphics[page=47,width=\linewidth,height=0.84\textheight,keepaspectratio,trim=0 44bp 0 0,clip]{figures/appendix_slides.pdf}
  \caption{A definition whose hypergeometric function $F_C$ has two stacked parameter rows. Systems shown: \model, MiniCPM-OCR 1.0, TeleOCR and OXR-1.0.}
\end{figure}
\clearpage
\begin{figure}[H]
  \centering
  \includegraphics[page=48,width=\linewidth,height=0.89\textheight,keepaspectratio,trim=0 44bp 0 0,clip]{figures/appendix_slides.pdf}
  \caption{A multi-line identity involving a hypergeometric series. Systems shown: \model, MiniCPM-OCR 1.0 and OvisOCR3.}
\end{figure}
\clearpage
\subsection{Forms and Registers}
\begin{figure}[H]
  \centering
  \includegraphics[page=49,width=\linewidth,height=0.84\textheight,keepaspectratio,trim=0 44bp 0 0,clip]{figures/appendix_slides.pdf}
  \caption{A photographed, crumpled Spanish registration form. Systems shown: \model, MiniCPM-OCR 1.0 and OvisOCR3.}
\end{figure}
\clearpage
\begin{figure}[H]
  \centering
  \includegraphics[page=50,width=\linewidth,height=0.89\textheight,keepaspectratio,trim=0 44bp 0 0,clip]{figures/appendix_slides.pdf}
  \caption{A Traditional Chinese worksheet table with printed quotations and handwritten answers. Systems shown: \model, OXR-1.0 and HunyuanOCR-1.5.}
\end{figure}
\clearpage
\begin{figure}[H]
  \centering
  \includegraphics[page=51,width=\linewidth,height=0.89\textheight,keepaspectratio,trim=0 44bp 0 0,clip]{figures/appendix_slides.pdf}
  \caption{A photographed Arabic--English table of study titles and findings. Systems shown: \model, OXR-1.0, Xiaomi-OCR-0, MinerU2.5-Pro-2605 and MiniCPM-OCR 1.0.}
\end{figure}
\clearpage
\begin{figure}[H]
  \centering
  \includegraphics[page=52,width=\linewidth,height=0.89\textheight,keepaspectratio,trim=0 44bp 0 0,clip]{figures/appendix_slides.pdf}
  \caption{A full equipment and personnel log made up of grouped sub-tables, including a five-column equipment table. Systems shown: \model, OvisOCR3, Xiaomi-OCR-0, MiniCPM-OCR 1.0 and TeleOCR.}
\end{figure}
\clearpage
\begin{figure}[H]
  \centering
  \includegraphics[page=53,width=\linewidth,height=0.89\textheight,keepaspectratio,trim=0 44bp 0 0,clip]{figures/appendix_slides.pdf}
  \caption{The management, personnel and time fields of the same log. Systems shown: \model, OvisOCR3 and Xiaomi-OCR-0.}
\end{figure}
\clearpage
\begin{figure}[H]
  \centering
  \includegraphics[page=54,width=\linewidth,height=0.89\textheight,keepaspectratio,trim=0 44bp 0 0,clip]{figures/appendix_slides.pdf}
  \caption{A page of a historical Chinese register in which most of the grid is empty and the entries are printed vertically along the bottom. Systems shown: \model, OvisOCR3 and HunyuanOCR-1.5.}
\end{figure}
\clearpage
\begin{figure}[H]
  \centering
  \includegraphics[page=55,width=\linewidth,height=0.89\textheight,keepaspectratio,trim=0 44bp 0 0,clip]{figures/appendix_slides.pdf}
  \caption{The name, native-place and post rows of a vertically printed register. Systems shown: \model, MiniCPM-OCR 1.0, OXR-1.0 and TeleOCR.}
\end{figure}
\clearpage
\begin{figure}[H]
  \centering
  \includegraphics[page=56,width=\linewidth,height=0.89\textheight,keepaspectratio,trim=0 44bp 0 0,clip]{figures/appendix_slides.pdf}
  \caption{The lower rows of the same register, with amounts, relatives, dates and a note. Systems shown: \model, MiniCPM-OCR 1.0, OXR-1.0 and TeleOCR.}
\end{figure}
\clearpage
\subsection{Numerical and Technical Tables}
\begin{figure}[H]
  \centering
  \includegraphics[page=57,width=\linewidth,height=0.84\textheight,keepaspectratio,trim=0 44bp 0 0,clip]{figures/appendix_slides.pdf}
  \caption{A gratuity-plan disclosure table whose first column holds Roman-numeral section numbers. Systems shown: \model, TeleOCR and HunyuanOCR-1.5.}
\end{figure}
\clearpage
\begin{figure}[H]
  \centering
  \includegraphics[page=58,width=\linewidth,height=0.89\textheight,keepaspectratio,trim=0 44bp 0 0,clip]{figures/appendix_slides.pdf}
  \caption{A historical table of Federal Reserve note costs with two stacked sub-tables. Systems shown: \model, MiniCPM-OCR 1.0 and HunyuanOCR-1.5.}
\end{figure}
\clearpage
\begin{figure}[H]
  \centering
  \includegraphics[page=59,width=\linewidth,height=0.89\textheight,keepaspectratio,trim=0 44bp 0 0,clip]{figures/appendix_slides.pdf}
  \caption{A wide Chinese bond-market table of yields, spreads and percentiles by rating and tenor. Systems shown: \model, Xiaomi-OCR-0 and OvisOCR3.}
\end{figure}
\clearpage
\begin{figure}[H]
  \centering
  \includegraphics[page=60,width=\linewidth,height=0.89\textheight,keepaspectratio,trim=0 44bp 0 0,clip]{figures/appendix_slides.pdf}
  \caption{A motor specification table in which each model spans several propeller rows. Systems shown: \model, HunyuanOCR-1.5 and OvisOCR3.}
\end{figure}
\clearpage
\begin{figure}[H]
  \centering
  \includegraphics[page=61,width=\linewidth,height=0.89\textheight,keepaspectratio,trim=0 44bp 0 0,clip]{figures/appendix_slides.pdf}
  \caption{A scanned keyway-dimension standard with a watermark and multi-level headers. Systems shown: \model, OvisOCR3 and OXR-1.0.}
\end{figure}
\clearpage
\begin{figure}[H]
  \centering
  \includegraphics[page=62,width=\linewidth,height=0.89\textheight,keepaspectratio,trim=0 44bp 0 0,clip]{figures/appendix_slides.pdf}
  \caption{The first half of a Chinese reservoir data sheet (location, planning indices, hydrology, flood routing). Systems shown: \model, OXR-1.0 and HunyuanOCR-1.5.}
\end{figure}
\clearpage
\begin{figure}[H]
  \centering
  \includegraphics[page=63,width=\linewidth,height=0.89\textheight,keepaspectratio,trim=0 44bp 0 0,clip]{figures/appendix_slides.pdf}
  \caption{The second half of the same sheet (main dam, spillway, outlet tunnel, benefits, instruments and geology). Systems shown: \model, OXR-1.0 and HunyuanOCR-1.5.}
\end{figure}

\end{document}